\documentclass{article} 

\usepackage{iclr2027_conference,times}

\usepackage{amsmath,amsfonts,bm}

\def\eqref#1{(\ref{#1})}

\def\1{\bm{1}}

\DeclareMathAlphabet{\mathsfit}{\encodingdefault}{\sfdefault}{m}{sl}
\SetMathAlphabet{\mathsfit}{bold}{\encodingdefault}{\sfdefault}{bx}{n}

\usepackage{hyperref}
\hypersetup{hypertexnames=false}
\usepackage{url}

\usepackage{amsmath}
\usepackage{amssymb}
\usepackage{amsthm}
\usepackage{graphicx}
\usepackage{booktabs}
\usepackage{multirow}
\usepackage{array}
\usepackage[table]{xcolor}
\definecolor{oursrow}{gray}{0.94}
\usepackage{algorithm}
\usepackage{algpseudocode}

\newtheorem{theorem}{Theorem}
\newtheorem{proposition}{Proposition}
\newtheorem{corollary}{Corollary}
\newtheorem{lemma}{Lemma}
\theoremstyle{definition}
\newtheorem{definition}{Definition}
\newtheorem{assumption}{Assumption}
\theoremstyle{remark}
\newtheorem{remark}{Remark}

\title{A Unified Random-Utility View of Heterogeneity in Direct Preference Optimization}

\author{Bo Zhang, Junfeng Chen, Pengbo Zhang\thanks{Project lead.}, Yue Liu\\
Amap, Alibaba Group}

\iclrfinalcopy 
\begin{document}

\setcounter{footnote}{1}
\maketitle

\begin{abstract}
Direct Preference Optimization (DPO) assumes a single comparison scale, although in practice some response pairs are easy to distinguish while others remain ambiguous at similar utility gaps. Recent DPO-like variants increasingly introduce pair-adaptive temperatures, margins, confidence signals, or latent structure to address heterogeneity, yet similar language is often used for methods that model different forms of heterogeneity at different stages of preference modeling. To disentangle these differences, we present a unified random-utility view of heterogeneity in DPO and use it to organize DPO-like methods into a branch-level taxonomy. This taxonomy isolates a statistically distinct DPO-side error-layer branch, comparison-specific observation-scale heterogeneity, in which homoscedastic DPO is semantically misspecified: to match correct preference probabilities, its score must absorb comparison-specific observation scale, converging to a scale-distorted target rather than the latent utility gap itself. Its minimal instantiation is Heteroscedastic Direct Preference Optimization (H-DPO), a heteroscedastic-logit generalization of DPO that preserves the standard utility-gap parameterization while introducing comparison-specific scale in the logit. Under restricted smooth families, the corresponding score-scale decomposition is locally identifiable up to global scaling from binary preference data. Synthetic experiments confirm the predicted score distortion, and real-world benchmarks support the comparison-scale formulation and its preference-discrimination benefits.
\end{abstract}

\section{Introduction}
\label{sec:intro}

Direct Preference Optimization (DPO)~\citep{rafailov2023direct} is a widely used method for preference-based post-training of large language models (LLMs)~\citep{azar2024general,ethayarajh2024kto,meng2024simpo}. Standard DPO assumes a single global comparison scale: once the latent preference gap between two responses is fixed, the sharpness of the observed binary preference is fixed as well. Real preference pairs, however, are often not equally clear-cut: some are nearly deterministic, while others remain ambiguous even for similar underlying preference gaps. Recent DPO-like methods increasingly introduce pair-adaptive temperatures, margins, confidence signals, semantic strengths, or latent user structure~\citep{houliston2024udpo,pokharel2025capo,imai2026mixdpo,wu2024betadpo,chidambaram2025ternary,son2024nsdpo}. But these methods need not model the same statistical object. Some modify latent utility, some enrich supervision, some model temporal variation, and many change only the training objective. As a result, similar language (such as uncertainty, confidence, preference strength, or dispersion) is often used for different forms of heterogeneity with different supervision requirements and different inferential consequences under binary pairwise data. By 2026, this has become a practical problem rather than a terminological one: the DPO literature contains many pair-adaptive variants, but they often modify different statistical objects. Without separating these branches first, it is unclear what is being modeled, what supervision is required, and what binary pairwise data can actually identify.

To disentangle these differences, we develop a unified random-utility view of heterogeneity in direct preference optimization and use it to distinguish utility-side, observation-scale, outcome-side, temporal, and loss-layer adaptations. Within this taxonomy, we isolate a DPO-side error-layer branch: \textbf{comparison-specific observation-scale heterogeneity}. In this branch, a shared latent utility system is observed through comparison-specific observation scales, so that the same utility gap can induce different preference sharpness across response pairs. Its key consequence is semantic rather than merely predictive: comparison-specific ambiguity changes what homoscedastic DPO learns. If the true process contains comparison-specific observation scale, then a homoscedastic DPO score can match observed preference probabilities only by absorbing that scale variation into the score itself. This is the paper’s central claim: comparison-specific observation scale changes not only how preferences should be fit, but also what quantity homoscedastic DPO learns.

As a minimal DPO-side instantiation of this branch, we study \textbf{Heteroscedastic Direct Preference Optimization (H-DPO)}, a heteroscedastic-logit generalization of DPO that preserves the standard utility-gap parameterization and relaxes only the homoscedastic comparison-scale assumption by introducing comparison-specific scale inside the logit. Throughout this paper H-DPO refers to this heteroscedastic model and not to the entropy-controlled H-DPO of \citet{omura2024entropy}. It is a minimal instantiation of this branch rather than another pair-adaptive objective. Our contribution is therefore not heteroscedastic logit per se, but its identification as a distinct DPO-side branch of comparison-specific observation-scale heterogeneity and its semantic consequence for DPO.

The contributions are: (i)~a \textbf{unified random-utility taxonomy} of DPO-like methods that distinguishes utility-side, observation-scale, outcome-side, temporal, and loss-layer heterogeneity; (ii)~isolation of a DPO-side error-layer branch, \textbf{comparison-specific observation-scale heterogeneity}, together with its minimal instantiation as \textbf{H-DPO}; (iii)~theoretical results showing that homoscedastic DPO is \textbf{semantically misspecified} for this branch, that positive loss-layer reweighting does not remove the distortion, that the heteroscedastic branch is \textbf{locally identifiable up to global scaling} under restricted smooth families, and that recovery of the latent gaps up to a common positive factor yields the \textbf{KL-regularized optimal policy} after global rescaling (Corollary~\ref{cor:policy_optimality}); and (iv)~empirical validation on synthetic and real-world benchmarks confirming the predicted score distortion, supporting the inside-logit comparison-scale mechanism, and showing that the learned scale exhibits interpretable comparison-specific behavior in real data.

\begin{figure*}[t]
    \centering
    \includegraphics[width=0.98\textwidth]{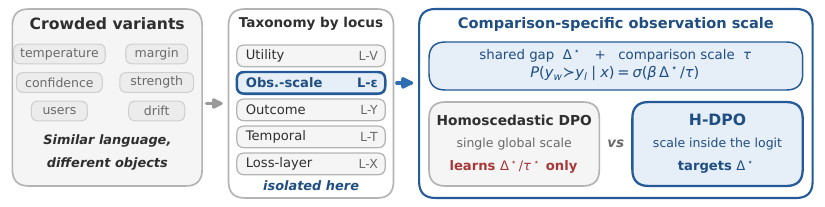}
    \caption{\textbf{A branch-level view of heterogeneity in DPO.}
Many DPO-like methods introduce pair-adaptive quantities under overlapping language, but these quantities can enter different parts of the preference pipeline. Our taxonomy separates utility-side, observation-scale, outcome-side, temporal, and loss-layer adaptations, and isolates a distinct DPO-side branch of comparison-specific observation-scale heterogeneity. In this branch, the same latent utility gap can induce different preference sharpness across pairs. As a result, homoscedastic DPO can match preference probabilities only by learning a scale-distorted score, whereas H-DPO models comparison-specific scale directly as part of the latent observation channel.
}
    \label{fig:overview}
\end{figure*}

\section{A Unified Random-Utility View of DPO}
\label{sec:unified_rum}

Figure~\ref{fig:overview} summarizes our branch-level view of heterogeneity in DPO. We place standard DPO in a common random-utility template, distinguish the \emph{source} of heterogeneity from the \emph{locus} at which it is modeled, and organize DPO-like methods into a taxonomy that isolates the comparison-specific observation-scale branch studied here.

\subsection{Preference Optimization as a Random-Utility Model}
\label{sec:rum_unified}

We begin with a common random-utility template. Let \(x\) denote a prompt and \(y\) a candidate response. A response is assigned latent utility
\begin{align}
U(x,y)=V(x,y)+\varepsilon(x,y),
\label{eq:general_rum_sec2}
\end{align}
where \(V(x,y)\) is a systematic utility component and \(\varepsilon(x,y)\) is a stochastic utility component. Given two responses \(y_1\) and \(y_2\), observed supervision is generated by comparing their latent utilities through an observation rule
\begin{align}
Y \sim \mathcal{O}\!\left(U(x,y_1),\,U(x,y_2)\right),
\label{eq:general_observation_sec2}
\end{align}
where \(Y\) may be a binary choice, a tie, a graded label, or a richer ranking signal depending on the form of \(\mathcal{O}\). This template provides a common language for DPO-like methods. Different methods may modify the systematic utility \(V\), the stochastic utility component \(\varepsilon\), the observation rule \(\mathcal O\), the stationarity of the process, or only the training objective. Standard DPO corresponds to the binary, homoscedastic branch of this template. It parameterizes the utility gap through policy-relative log-probability ratios against a reference policy and uses a single global comparison scale, yielding the Bradley--Terry / conditional-logit baseline used throughout the paper.

\subsection{Source and Locus of Heterogeneity}
\label{sec:heterogeneity_axes_sec2}

We distinguish two questions: \emph{why} preferences vary and \emph{where} the model encodes that variation. We call the first the \textbf{source} of heterogeneity and the second its \textbf{locus}. This distinction matters because similar informal terms (such as uncertainty, ambiguity, preference strength, or dispersion) need not refer to the same statistical object. For our purposes, relevant sources include user-level variation, comparison-specific ambiguity, enriched supervision, temporal drift, and heuristic adaptation.

Correspondingly, heterogeneity can enter at several loci: the \textbf{utility layer} (\textsc{L-V}, modifying \(V\)); the \textbf{error layer} (\textsc{L-\(\varepsilon\)}, modifying comparison noise or observation scale); the \textbf{outcome layer} (\textsc{L-Y}, modifying \(\mathcal O\)); the \textbf{temporal layer} (\textsc{L-T}, explicit non-stationarity); and the \textbf{loss layer} (\textsc{L-X}, pair-dependent temperatures, weights, or margins introduced only in the objective). Source and locus are not in one-to-one correspondence: similar preference probabilities can still reflect different latent structure, supervision requirements, and identifiability properties. The practically important distinction for this paper is between \textsc{L-\(\varepsilon\)} and \textsc{L-X}. A method belongs to the error layer when the comparison-specific quantity is modeled inside the \emph{conditional preference model} itself as part of the latent observation channel, thereby changing how latent utility differences are translated into observed preferences. By contrast, loss-layer methods introduce pair-adaptive quantities only as optimization surrogates or external controls. The distinction is therefore not merely whether a scalar appears inside the logit, but whether it is modeled as part of the latent observation channel.

\subsection{A Branch-Level Taxonomy of DPO-like Methods}
\label{sec:taxonomy}

Table~\ref{tab:taxonomy} summarizes this design space at the branch level: where heterogeneity enters, what supervision is required by construction, and what binary pairwise data typically support in that branch. It is a statistical map of the main neighboring families rather than an exhaustive survey. In particular, methods that look similarly pair-adaptive may differ sharply in whether they define latent generative structure, require richer labels, or are identifiable from binary comparisons.

\begin{table*}[t]
\centering
\normalsize
\setlength{\tabcolsep}{2.0pt}
\renewcommand{\arraystretch}{0.90}
\caption{Branch-level taxonomy. Identifiability entries summarize typical support from binary pairwise data, not per-method theorems.}
\label{tab:taxonomy}
\begin{tabular}{@{}>{\raggedright\arraybackslash}p{0.34\linewidth} >{\raggedright\arraybackslash}p{0.16\linewidth} >{\centering\arraybackslash}p{0.12\linewidth} >{\raggedright\arraybackslash}p{0.145\linewidth} >{\raggedright\arraybackslash}p{0.195\linewidth}@{}}
\toprule
\textbf{Method family} & \textbf{Source} & \textbf{Locus} & \textbf{Supervision} & \textbf{Identifiability} \\
\midrule
Homoscedastic DPO variants\newline\citep{rafailov2023direct,azar2024general,meng2024simpo,park2024rdpo} & none & none & binary pairs & yes, under standard normalization \\
\addlinespace[0.5pt]
Utility mixtures\newline\citep{imai2026mixdpo,chidambaram2025ternary} & user-level coefficients / latent types & \textsc{L-V} & binary + user IDs or ternary labels & partial; often not from binary alone \\
\addlinespace[0.5pt]
Outcome enrichment\newline\citep{liu2024btt,furuta2024gpo,kim2024mmpo} & ties / soft or graded labels & \textsc{L-Y} & ties / soft labels / ratings & identifiable with richer labels \\
\addlinespace[0.5pt]
Temporal heterogeneity\newline\citep{son2024nsdpo} & preference drift & \textsc{L-T} & binary + timestamps & conditional on temporal structure \\
\addlinespace[0.5pt]
Objective-/process-level adaptation\newline(\citealp{hong2024adaptive}; \citealp{wu2024betadpo}; \citealp{wu2025alphadpo}; \citealp{lee2025epsilondpo}; \citealp{he2026sp2dpo}; \citealp{rho2025madpo}) & pair/batch confidence, semantic strength, margin, or temperature & \textsc{L-X} & binary; some auxiliary signals & no latent structure by construction \\
\addlinespace[0.5pt]
Prompt-level dispersion / ranking-family formulations\newline\citep{chen2024mallowspo} & prompt-level dispersion & prompt-conditioned scaling & binary pairs & model-dependent \\
\addlinespace[0.5pt]
RM-side error-scale counterparts\newline\citep{liu2025uqhet,sun2025purm,fang2026variance} & annotator- or pair-dependent comparison scale & RM-side \textsc{L-\(\varepsilon\)} & binary + context or auxiliary structure & local / conditional under restrictions \\
\midrule
\textbf{Comparison-specific observation-scale heterogeneity (H-DPO)} & \textbf{comparison-specific ambiguity} & \textbf{\textsc{L-\(\varepsilon\)}} & \textbf{binary pairs only} & \textbf{locally identifiable under restrictions} \\
\bottomrule
\end{tabular}
\end{table*}

\subsection{A DPO-side Error-Layer Branch}
\label{sec:missing_branch}

The taxonomy highlights a statistically distinct DPO-side branch: \textbf{comparison-specific observation-scale heterogeneity}. It arises even when the score class is sufficiently flexible. The issue is not whether the score can fit the data, but what the score means when the true process contains comparison-specific observation scale and the fitted model assumes a homoscedastic observation channel. Our focus is the specific error-layer case in which comparison-specific observation scale is part of the conditional preference model itself under binary pairwise supervision. By construction, this branch requires neither richer labels nor user identities, but it does introduce a genuine confounding between utility magnitude and local observation scale. Section~\ref{sec:hdpo_method} instantiates this branch as Heteroscedastic Direct Preference Optimization (H-DPO).

\section{Heteroscedastic Logit RUM and Its Direct Optimization}
\label{sec:hdpo_method}

Under the random-utility view of Section~\ref{sec:unified_rum}, standard DPO corresponds to a homoscedastic conditional-logit comparison model. The DPO-side error-layer branch identified in Section~\ref{sec:missing_branch} is obtained by relaxing only this homoscedasticity assumption while keeping the DPO utility-gap parameterization unchanged. H-DPO should be read as the minimal DPO-side instantiation of comparison-specific observation-scale heterogeneity, rather than as a generic pair-adaptive objective.

\subsection{From Standard DPO to Heteroscedastic Direct Preference Optimization}
\label{sec:hdpo_objective_refined}

Consider a prompt \(x\) and two candidate responses \(y_w\) and \(y_l\), where \(y_w\) is observed as preferred to \(y_l\). Let \(V_\pi(x,y)\) denote the systematic utility of a response under policy \(\pi\). Under a homoscedastic conditional-logit model~\citep{bradley1952rank,mcfadden1974conditional,train2009discrete}, the pairwise preference probability takes the form
\begin{align}
P(y_w \succ y_l \mid x)
=
\sigma\!\left(
\bigl(V_\pi(x,y_w)-V_\pi(x,y_l)\bigr)/\tau
\right),
\label{eq:homoclogit_sec3}
\end{align}
where \(\tau>0\) is a single global observation scale.

Standard DPO~\citep{rafailov2023direct} instantiates this model by parameterizing the utility difference through policy-relative log-probability ratios against a reference policy \(\pi_{\mathrm{ref}}\). Define
\begin{align}
\Delta_\pi(x,y_w,y_l)
:=
\log\bigl(\pi(y_w\mid x)/\pi_{\mathrm{ref}}(y_w\mid x)\bigr)
-
\log\bigl(\pi(y_l\mid x)/\pi_{\mathrm{ref}}(y_l\mid x)\bigr).
\label{eq:dpo_delta_sec3_refined}
\end{align}
Then DPO models the observed preference probability as
\begin{align}
P(y_w \succ y_l \mid x)=\sigma\!\left(\beta\,\Delta_\pi(x,y_w,y_l)\right),
\end{align}
with global inverse temperature \(\beta>0\); this is the homoscedastic conditional-logit model of Eq.~\eqref{eq:homoclogit_sec3} with systematic utility \(V_\pi(x,y)=\beta\log\bigl(\pi(y\mid x)/\pi_{\mathrm{ref}}(y\mid x)\bigr)\) (the implicit reward) and global scale \(\tau=1\). We now relax only the single-scale assumption. At the binary-comparison level, we model the latent comparison-noise difference as logistic with a \textbf{comparison-specific observation scale} \(\tau(x,y_w,y_l)>0\); this is a reduced-form pairwise channel that need not arise from a common set of alternative-level utility shocks. The same latent utility gap can then induce different preference sharpness across comparisons. The resulting heteroscedastic model replaces the single global scale in Eq.~\eqref{eq:homoclogit_sec3} by a comparison-specific one, \(P(y_w \succ y_l \mid x)=\sigma\!\left(\bigl(V_\pi(x,y_w)-V_\pi(x,y_l)\bigr)/\tau(x,y_w,y_l)\right)\), leaving the utility-gap structure otherwise unchanged.
Without structural restrictions, binary preference data identify only the ratio \((V_\pi(x,y_w)-V_\pi(x,y_l))/\tau(x,y_w,y_l)\); formal identifiability is deferred to Section~\ref{sec:theory}.

Retaining the DPO utility-gap parameterization and relaxing only the homoscedastic observation-scale assumption yields
\begin{align}
P(y_w \succ y_l \mid x)
=
\sigma\!\left(
\beta\,\Delta_\pi(x,y_w,y_l)/\tau(x,y_w,y_l)
\right).
\label{eq:hdpo_prob_sec3_refined}
\end{align}
Given a preference dataset
\(
\mathcal{D}=\{(x_i,y^i_w,y^i_l)\}_{i=1}^N,
\)
the corresponding negative log-likelihood is \(\mathcal{L}_{\mathrm{H\text{-}DPO}}(\pi,\tau)=-\sum_{i=1}^{N}\log\sigma\!\left(\bigl(\beta\,\Delta_\pi(x_i,y^i_w,y^i_l)\bigr)/\tau(x_i,y^i_w,y^i_l)\right)\).

\begin{proposition}[DPO as the homoscedastic special case]
\label{prop:dpo_special_case_sec3_refined}
If \(\tau(x,y_w,y_l)\equiv c\) is constant almost surely for some \(c>0\), then H-DPO reduces to standard DPO up to a rescaling of the global inverse-temperature parameter: defining \(\beta'=\beta/c\) gives \(\sigma\!\left(\bigl(\beta\,\Delta_\pi(x,y_w,y_l)\bigr)/\tau(x,y_w,y_l)\right)=\sigma\!\left(\beta'\,\Delta_\pi(x,y_w,y_l)\right)\).
\end{proposition}

\subsection{Why H-DPO Occupies the Error Layer Rather Than the Loss Layer}
\label{sec:not_lx_sec3}

The key distinction is simple: a pair-dependent scalar plays a different role depending on whether it changes the latent observation channel itself or only reweights the optimization surrogate. Consider a representative loss-adaptive objective
\begin{align}
\mathcal{L}_{\mathrm{wDPO}}
=
-\sum_{i=1}^{N}
w_i \log \sigma(\beta\,\Delta_i),
\label{eq:weighted_dpo_sec3_refined}
\end{align}
where \(w_i>0\) is an externally assigned pair weight and \(\Delta_i:=\Delta_\pi(x_i,y^i_w,y^i_l)\). This leaves the conditional preference model unchanged: all comparisons are still generated by the same homoscedastic logistic channel, and only their contribution to the empirical loss is rescaled.

H-DPO instead introduces the pair-dependent scale inside the logit:
\begin{align}
\ell_i^{\mathrm{H\text{-}DPO}}
=
-\log \sigma\!\left(\beta\,\Delta_i/\tau_i\right),
\qquad
\tau_i:=\tau(x_i,y_w^i,y_l^i).
\end{align}
Two comparisons with the same score \(\Delta_i\) but different \(\tau_i\) therefore induce different preference probabilities, not merely different weights. The distinction is also visible in the score gradient:
\begin{align}
\frac{\partial \ell_i^{\mathrm{H\text{-}DPO}}}{\partial \Delta_i}
=
-\frac{\beta}{\tau_i}\sigma\!\left(-\beta\Delta_i/\tau_i\right),
\qquad
\frac{\partial \ell_i^{\mathrm{wDPO}}}{\partial \Delta_i}
=
-w_i\beta\,\sigma(-\beta\Delta_i).
\end{align}

Thus H-DPO changes the conditional preference model itself, whereas weighted DPO rescales only the empirical loss contribution. This difference is structural rather than cosmetic.

\begin{proposition}[Non-equivalence to score-independent loss reweighting]
\label{prop:non_equiv_loss_layer}
Unless \(\tau(x,y_w,y_l)\) is almost surely constant, the H-DPO per-comparison loss
\(
-\log \sigma(\beta\,\Delta/\tau)
\)
cannot be represented for all \(\Delta\) by any score-independent positive reweighting of the homoscedastic DPO loss
\(
w(x,y_w,y_l)\,[-\log \sigma(\beta\,\Delta)].
\)
Consequently, the two objectives induce different estimating equations and, in general, different population stationary points; the proof is given in Appendix~\ref{app:non_equiv_proof}.
\end{proposition}

Two recent pair-adaptive scaling methods sharpen this boundary.
Ada-DPO/APS~\citep{hong2024adaptive} also places a per-pair scale
\(\tau_i\) inside the sigmoid as a divisor, but \(\tau_i\) is a free
per-instance variable of a distributionally robust optimization (DRO)
relaxation rather than a learned observation-scale function: it is
optimized per training pair, does not generalize to unseen pairs, is
discarded after training, and its objective
\(-\tau_i\log\sigma(\Delta/\tau_i)+\rho\tau_i\) is a DRO surrogate
rather than the NLL of a heteroscedastic preference model.
MallowsPO~\citep{chen2024mallowspo} rescales the score gap inside its
link by a \emph{prompt-level} dispersion \(\phi(x)\) from a Mallows
ranking model; being a function of the prompt alone, it does not
represent the comparison-specific variation that defines our branch.
H-DPO differs from both: \(\tau_\phi(x,y_w,y_l)\) is a learned,
comparison-specific function that generalizes to unseen pairs, and its
per-pair likelihood term is the exact heteroscedastic Bradley--Terry
NLL. Proposition~\ref{prop:non_equiv_loss_layer} further separates the
error layer from loss-layer reweighting in general. The branch is also
distinct from \emph{utility-layer} heterogeneity, where different users
have different rewards~\citep{shirali2025heterogeneous}: we assume a
single shared reward, and the policy error arises purely from
comparison-specific observation scale.
Appendix~\ref{app:scaling_neighbors} gives a side-by-side comparison.

\subsection{Practical Parameterization of the Comparison Scale}
\label{sec:hdpo_param_refined}

The theory concerns the heteroscedastic-logit branch as a model class; the parameterization below is the practical instantiation used in experiments. A lightweight symmetric ambiguity head produces a comparison-specific local log-scale \(s_\phi(x,y_w,y_l)\), and \(b_\phi\in\mathbb{R}\) is a learnable global log-scale. The implemented divisor uses the minibatch-centered local log-scale \(\tilde s_\phi\) (a stabilization device; Appendix~\ref{app:hdpo_impl}), so \(\log \tau_\phi=b_\phi + \tilde s_\phi\) and \(\tau_\phi=\exp\!\bigl(b_\phi + \tilde s_\phi\bigr)\). Since only the ratio \(\beta\,\Delta/\tau\) is identified, we fix \(\beta\) to its standard DPO value and let the scale head absorb the global normalization.

With this parameterization, the training objective is
\begin{align}
\mathcal{L}_{\mathrm{train}}(\pi,\phi)
=
-\frac{1}{N}\sum_{i=1}^{N}
\log
\sigma\!\left(
\beta\,
\frac{\Delta_\pi(x_i,y_w^i,y_l^i)}
{\tau_i}
\right)
+
\lambda_\tau \frac{1}{N}\sum_{i=1}^{N} \tilde s_\phi(z_i)^2,
\label{eq:train_obj_sec3_final}
\end{align}
where \(\tau_i=\tau_\phi(x_i,y_w^i,y_l^i)\), \(z_i=(x_i,y_w^i,y_l^i)\), \(\tilde s_\phi\) is the minibatch-centered counterpart of the local log-scale \(s_\phi\), and \(\lambda_\tau>0\) is a small regularization coefficient. This regularizer is a practical stabilization device rather than part of the branch-level theory.

\section{Statistical Consequences of the Error-Layer Branch}
\label{sec:theory}

This section formalizes the branch-level theory for the DPO-side error-layer branch highlighted in Figure~\ref{fig:overview}. The central question is simple: if the true preference channel has comparison-specific observation scale, what quantity does a homoscedastic DPO score recover? Our claims concern restricted heteroscedastic-logit model classes rather than arbitrary neural parameterizations.

\subsection{Setup and Semantic Misspecification}
\label{sec:population_misspec_refined}

Let \(Z=(x,y_w,y_l)\) denote a random comparison triple from distribution \(\mathcal{P}\). Suppose the true preference-generation process belongs to the error-layer branch instantiated in Section~\ref{sec:hdpo_method}:
\begin{align}
p^\star(Z)
=
P^\star(y_w \succ y_l \mid Z)
=
\sigma\!\left(
\bigl(\beta\,\Delta^\star(Z)\bigr)/\tau^\star(Z)
\right),
\label{eq:true_hetero_sec4_clean}
\end{align}
where \(\Delta^\star(Z)\) is the branch-consistent latent utility gap of interest and \(\tau^\star(Z)>0\) is the true comparison-specific observation scale.

For any constant \(c>0\), the pairs \((\Delta^\star,\tau^\star)\) and \((c\Delta^\star,c\tau^\star)\) induce the same conditional preference probabilities. The decomposition is therefore identifiable only up to joint global scaling, and \(\beta\) is treated as fixed by the global normalization throughout this section.

We write \(p_\Delta(Z)=\sigma(\beta\,\Delta(Z))\) for the homoscedastic score model and \(p_{\Delta,\tau}(Z)=\sigma(\beta\,\Delta(Z)/\tau(Z))\) for the heteroscedastic one. Here ``semantic'' refers specifically to whether the learned score remains proportional to the latent utility gap of interest, not merely whether it predicts the correct binary preferences. This motivates the definition below.

\begin{definition}[Utility-faithful specification]
\label{def:utility_faithful_clean}
A homoscedastic score model \(p_\Delta(Z)=\sigma(\beta\,\Delta(Z))\) is \emph{utility-faithfully specified} for the true error-layer process \(p^\star(Z)\) if there exists a measurable score function \(\Delta(Z)\) such that:
\begin{enumerate}
    \item \(\Delta(Z)=c\,\Delta^\star(Z)\) almost surely for some constant \(c>0\), and
    \item \(p_\Delta(Z)=p^\star(Z)\) almost surely.
\end{enumerate}
\end{definition}

The proportionality requirement rules out weaker monotone equivalence; see Appendix~\ref{app:utility_faithful}.

\begin{theorem}[Semantic misspecification of the homoscedastic branch]
\label{thm:semantic_misspec_clean}
Suppose the true conditional preference probabilities satisfy Eq.~\eqref{eq:true_hetero_sec4_clean}, where \(\beta\) is part of the fixed global normalization, and assume that \(\tau^\star(Z)\) is not almost surely constant on \(\{Z:\Delta^\star(Z)\neq 0\}\). Then no homoscedastic score model \(p_\Delta(Z)=\sigma(\beta\,\Delta(Z))\) is utility-faithfully specified for \(p^\star(Z)\) in the sense of Definition~\ref{def:utility_faithful_clean}.
\end{theorem}

The proof is given in Appendix~\ref{app:sec4_proofs}. Theorem~\ref{thm:semantic_misspec_clean} is the central theoretical result of the paper. It is a semantic misspecification statement, not an expressivity impossibility result: a sufficiently flexible homoscedastic score may still fit observed preference probabilities, but generally only by losing utility-faithful semantics.

\begin{corollary}[Exact homoscedastic fitting recovers a distorted score]
\label{cor:distorted_clean}
Under the assumptions of Theorem~\ref{thm:semantic_misspec_clean}, if a measurable function \(\Delta(Z)\) satisfies \(\sigma(\beta\,\Delta(Z))=p^\star(Z)\) almost surely, then \(\Delta(Z)=\Delta^\star(Z)/\tau^\star(Z)\) almost surely.
\end{corollary}

Corollary~\ref{cor:distorted_clean} gives the operational meaning of the misspecification: because \(\beta\) is fixed by global normalization, a homoscedastic score can recover the correct probabilities only by encoding a scale-distorted score that combines utility magnitude and local observation scale. More generally, the same distortion characterizes the population minimizer of homoscedastic Bernoulli cross-entropy whenever the homoscedastic score class is rich enough to realize the probability-matching solution: the recovered score targets \(\Delta^\star/\tau^\star\), not \(\Delta^\star\) (Appendix~\ref{app:sec4_proofs}). Scale heterogeneity biasing homoscedastic-logit preference parameters is classical in discrete-choice econometrics~\citep{fiebig2010generalized,hess2017correlation}; our contribution is its consequence for DPO semantics, where the implicit reward is intended as a utility gap.

Moreover, positive loss-layer reweighting does not alter this homoscedastic population target: weighted homoscedastic objectives can change optimization dynamics and finite-sample behavior, but not the scale-distorted score recovered by the branch (Appendix~\ref{app:sec4_proofs}). Recovering utility-faithful semantics therefore requires changing the conditional preference model itself.

\subsection{Restricted Identifiability and Population Consistency}
\label{sec:identifiability_refined}

Because utility magnitude and comparison-specific observation scale enter the likelihood only through their ratio, binary preference data do not globally identify arbitrary pairs \((\Delta,\tau)\), which are determined only up to the global scaling invariance \((\Delta,\tau)\sim(c\Delta,c\tau)\) noted above. The relevant claim is therefore \emph{local} identifiability within a restricted smooth family, modulo this scaling: for a smooth family \((\Delta_\theta,\tau_\phi)\) with \(\tau_\phi>0\) and induced heteroscedastic logit field \(\eta_{\theta,\phi}=\beta\,\Delta_\theta/\tau_\phi\), two distinct local equivalence classes cannot induce the same field \(\eta_{\theta,\phi}\) near the true parameter. Under such restrictions, the error-layer branch is identifiable in principle from binary data, unlike branches such as user-type mixtures.

Under the true process in Eq.~\eqref{eq:true_hetero_sec4_clean}, the heteroscedastic-logit class \(p_{\Delta,\tau}(Z)=\sigma(\beta\,\Delta(Z)/\tau(Z))\) is well specified by construction. The following theorem gives the corresponding population-level consistency result at the level of conditional preference probabilities and, under local identifiability, at the level of the latent decomposition up to global scaling.

\begin{theorem}[Population risk consistency of the heteroscedastic branch]
\label{thm:fisher_clean}
Let \(p_{\theta,\phi}(Z)=\sigma\!\bigl(\bigl(\beta\,\Delta_\theta(Z)\bigr)/\tau_\phi(Z)\bigr)\) be a heteroscedastic-logit model class, and suppose the true conditional preference probability satisfies \(p^\star(Z)=p_{\theta^\star,\phi^\star}(Z)\) a.s.\ for some \((\theta^\star,\phi^\star)\). Define the population cross-entropy risk
\begin{align}
\mathcal R(\theta,\phi)
=
\mathbb E\Big[
- p^\star(Z)\log p_{\theta,\phi}(Z)
- (1-p^\star(Z))\log(1-p_{\theta,\phi}(Z))
\Big].
\label{eq:population_ce_sec4_clean}
\end{align}
Then every global minimizer \((\hat\theta,\hat\phi)\) of \(\mathcal R\) satisfies \(p_{\hat\theta,\hat\phi}(Z)=p^\star(Z)\) a.s. If, in addition, the family is locally identifiable up to global scaling at \((\theta^\star,\phi^\star)\), then every minimizer sufficiently close to \((\theta^\star,\phi^\star)\) belongs to the same local equivalence class as \((\theta^\star,\phi^\star)\) modulo global scaling.
\end{theorem}

Theorem~\ref{thm:fisher_clean} is a probability-level consistency statement under realizability, not a finite-sample or optimization guarantee for the full neural implementation; unrestricted neural scale parameterizations remain outside the scope of the present theory.

The consistency result also has a policy interpretation, which makes precise what objective the branch targets. Let \(u(x,y)\) be a response-level reward with \(\beta\,\Delta^\star(x,y_w,y_l)=u(x,y_w)-u(x,y_l)\) in Eq.~\eqref{eq:true_hetero_sec4_clean}, and write \(U(\pi)=\mathbb E_x\mathbb E_{y\sim\pi(\cdot\mid x)}[u(x,y)]\) and \(K(\pi)=\mathbb E_x\,\mathrm{KL}\bigl(\pi(\cdot\mid x)\,\Vert\,\pi_{\mathrm{ref}}(\cdot\mid x)\bigr)\) over the prompt marginal. For \(\lambda>0\) the maximizer of \(U(\pi)-\lambda K(\pi)\) is the Gibbs policy \(\pi_\lambda(\cdot\mid x)\propto\pi_{\mathrm{ref}}(\cdot\mid x)\exp\!\bigl(u(x,\cdot)/\lambda\bigr)\); fix an attainable budget \(K=K(\pi_{\beta_K})\) with \(0<\beta_K<\infty\), write \(\pi_K^\star=\pi_{\beta_K}\), and assume the normalizers and expectations below are finite.

\begin{corollary}[Population policy recovery and utility at matched KL]
\label{cor:policy_optimality}
Assume that for almost every prompt the comparisons with positive conditional probability form a connected graph on the reference support. Let \(\bar\pi_H\) be the policy at a global minimizer of \(\mathcal R\) in Eq.~\eqref{eq:population_ce_sec4_clean}. With the scale fixed at \(\tau^\star\), assume the policy class contains \(\pi_\beta\); with a learned scale, assume some parameter realizes \((\Delta^\star,\tau^\star)\), the family is locally identifiable up to global scaling there, and the minimizer lies in that neighborhood (Theorem~\ref{thm:fisher_clean}). Then \(\Delta_{\bar\pi_H}=c\,\Delta^\star\) almost surely for a single \(c>0\) (\(c=1\) for known scale), and rescaling \(\log(\bar\pi_H/\pi_{\mathrm{ref}})\) by one positive factor and renormalizing gives \(\pi_H=\pi_K^\star\) at budget \(K\). For any comparator policy \(\pi_D\) on the reference support with \(K(\pi_D)=K\),
\begin{align}
U(\pi_H)-U(\pi_D)
=
\beta_K\,\mathbb E_x\,\mathrm{KL}\bigl(\pi_D(\cdot\mid x)\,\Vert\,\pi_H(\cdot\mid x)\bigr)
\ \ge\ 0,
\label{eq:matched_kl_gain}
\end{align}
with equality if and only if \(\pi_D=\pi_H\) almost surely. In particular, if \(\pi_D\) is obtained by positively rescaling an exact homoscedastic DPO fit to budget \(K\), then \(\Delta_{\pi_D}\) is a positive multiple of \(\Delta^\star/\tau^\star\) (Corollary~\ref{cor:distorted_clean}), and the inequality is strict whenever \(\tau^\star\) is not almost surely constant on \(\{\Delta^\star\neq0\}\).
\end{corollary}

Corollary~\ref{cor:policy_optimality} concerns the population risk in Eq.~\eqref{eq:population_ce_sec4_clean}; training adds the log-scale penalty of Eq.~\eqref{eq:train_obj_sec3_final}. It does not assert that the neural scale head meets the local-identifiability condition of Section~\ref{sec:identifiability_refined}. Appendix~\ref{app:sec4_proofs} gives the proof and a counterexample showing that scale variation alone does not force a strict gain, so the exact-fit hypothesis is needed; Appendix~\ref{app:matched_kl} measures the utility of policies built from learned scores at a common KL budget.

\section{Experiments}
\label{sec:experiments}

We evaluate the predictions of the DPO-side error-layer branch through synthetic validation, real-world benchmarks, and mechanism ablations.

We train on UltraFeedback~\citep{cui2024ultrafeedback}, whose pairwise comparisons often involve partial instruction satisfaction, stylistic trade-offs, and closely matched responses, making it a natural setting for comparison-specific observation-scale heterogeneity. We evaluate \emph{preference discrimination} on RewardBench v1~\citep{lambert2024rewardbench} and v2~\citep{malik2025rewardbench2}, and \emph{open-ended generation quality} on AlpacaEval~2.0~\citep{dubois2024lengthcontrolled} and Arena-Hard~\citep{li2024arenahard}.

We compare H-DPO against three baseline groups aligned with the taxonomy of Section~\ref{sec:taxonomy}: (i) homoscedastic references, including DPO~\citep{rafailov2023direct}, IPO~\citep{azar2024general}, and SimPO~\citep{meng2024simpo}; (ii) neighboring loss-/process-layer (\textsc{L-X}) adaptations, including \(\beta\)-DPO~\citep{wu2024betadpo} and \(\varepsilon\)-DPO~\citep{lee2025epsilondpo}; and (iii) methods from other heterogeneity branches, including utility-layer (\textsc{L-V}) methods such as MixDPO~\citep{imai2026mixdpo} and EM-DPO~\citep{chidambaram2025ternary}, and the temporal-layer (\textsc{L-T}) method NS-DPO~\citep{son2024nsdpo}.

\begin{table*}[t]
\centering
\normalsize
\caption{Synthetic sweep (mean \(\pm\) std., five seeds). \(\rho_\Delta\): utility-gap recovery. \(G_{\mathrm{dist}}=\rho_{\Delta/\tau}-\rho_\Delta\): positive values favor the distorted \(\Delta^\star/\tau^\star\), negative the true \(\Delta^\star\), and zero indicates a tie. NLL: the three methods agree within \(0.001\) at every \(\alpha\), so a single value (H-DPO) is shown. \(\rho_{\log\tau}\): scale recovery (H-DPO only); at \(\alpha=0\) the true scale is constant, so it is undefined and reported as \(0.000\). W-DPO uses the true \(1/\tau^\star\) only as a loss weight. Bold = best \(\rho_\Delta\) per row (\(\alpha>0\)).}
\label{tab:synthetic_sweep}
\setlength{\tabcolsep}{2pt}
\renewcommand{\arraystretch}{0.9}
\begin{tabular*}{\textwidth}{@{}l@{\extracolsep{\fill}}cccccccc@{}}
\toprule
& \multicolumn{3}{c}{\(\boldsymbol{\rho_\Delta\uparrow}\)} & \multicolumn{3}{c}{\(\boldsymbol{G_{\mathrm{dist}}}\)} & & \\
\cmidrule(lr){2-4}\cmidrule(lr){5-7}
\(\boldsymbol{\alpha}\) & \textbf{DPO} & \textbf{H-DPO} & \textbf{W-DPO} & \textbf{DPO} & \textbf{H-DPO} & \textbf{W-DPO} & \textbf{NLL}\(\boldsymbol{\downarrow}\) & \(\boldsymbol{\rho_{\log\tau}}\) \\
\midrule
0.00 & .989\(\mathord{\pm}\).001 & .988\(\mathord{\pm}\).001 & .989\(\mathord{\pm}\).001 & .000\(\mathord{\pm}\).000 & .000\(\mathord{\pm}\).000 & .000\(\mathord{\pm}\).000 & 0.604 & .000 \\
0.25 & .966\(\mathord{\pm}\).002 & \textbf{.981}\(\boldsymbol{\pm}\)\textbf{.002} & .964\(\mathord{\pm}\).003 & \(\mathord{+}\).021\(\mathord{\pm}\).002 & \(\mathord{-}\).003\(\mathord{\pm}\).004 & \(\mathord{+}\).024\(\mathord{\pm}\).003 & 0.598 & .800 \\
0.50 & .908\(\mathord{\pm}\).008 & \textbf{.972}\(\boldsymbol{\pm}\)\textbf{.003} & .897\(\mathord{\pm}\).008 & \(\mathord{+}\).071\(\mathord{\pm}\).010 & \(\mathord{-}\).038\(\mathord{\pm}\).008 & \(\mathord{+}\).083\(\mathord{\pm}\).010 & 0.586 & .919 \\
0.75 & .840\(\mathord{\pm}\).012 & \textbf{.954}\(\boldsymbol{\pm}\)\textbf{.011} & .823\(\mathord{\pm}\).008 & \(\mathord{+}\).108\(\mathord{\pm}\).018 & \(\mathord{-}\).094\(\mathord{\pm}\).028 & \(\mathord{+}\).133\(\mathord{\pm}\).008 & 0.569 & .939 \\
1.00 & .776\(\mathord{\pm}\).014 & \textbf{.946}\(\boldsymbol{\pm}\)\textbf{.018} & .748\(\mathord{\pm}\).020 & \(\mathord{+}\).107\(\mathord{\pm}\).034 & \(\mathord{-}\).205\(\mathord{\pm}\).045 & \(\mathord{+}\).156\(\mathord{\pm}\).038 & 0.553 & .949 \\
\bottomrule
\end{tabular*}
\end{table*}

\subsection{Synthetic Validation of the Error-Layer Branch}
\label{sec:synthetic}

We generate binary preferences from the heteroscedastic-logit model with independent latent utility and scale blocks (\(z_i^\Delta, z_i^\tau\sim\mathcal N(0,I)\)), a linear gap \(\Delta_i^\star={w_\Delta^\star}^\top z_i^\Delta\), and a comparison-specific scale \(\tau_i^\star=\exp(\alpha {w_\tau^\star}^\top z_i^\tau)\):
\begin{align}
r_i \sim \mathrm{Bernoulli}\!\left(\sigma\!\left(\bigl(\beta\Delta_i^\star\bigr)/\tau_i^\star\right)\right).
\end{align}
This setup directly instantiates the branch analyzed in Section~\ref{sec:theory}. We train standard DPO, H-DPO, and an oracle Weighted DPO (W-DPO) that uses the true \(1/\tau_i^\star\) only as a loss weight while keeping the comparison channel homoscedastic. We report utility-gap recovery \(\rho_\Delta=\mathrm{Corr}(\hat\Delta,\Delta^\star)\), alignment with the scale-distorted score \(\rho_{\Delta/\tau}=\mathrm{Corr}(\hat\Delta,\Delta^\star/\tau^\star)\), the signed distortion gap \(G_{\mathrm{dist}}=\rho_{\Delta/\tau}-\rho_\Delta\), test NLL, and scale recovery \(\rho_{\log\tau}\) (full definitions and protocol in Appendix~\ref{app:synthetic}).

Table~\ref{tab:synthetic_sweep} directly matches the predictions of Section~\ref{sec:theory}. When \(\alpha=0\), all three methods coincide: H-DPO reduces to DPO in the homoscedastic regime. As heterogeneity grows, standard DPO is pulled toward the scale-distorted score \(\Delta^\star/\tau^\star\): \(\rho_\Delta\) falls sharply while \(G_{\mathrm{dist}}\) remains positive, and H-DPO's recovered-quantity advantage over DPO is positive in every paired seed at every nonzero heterogeneity level (Appendix~\ref{app:seed_paired}). H-DPO instead preserves high \(\rho_\Delta\), drives \(G_{\mathrm{dist}}\le 0\), and recovers the latent scale (\(\rho_{\log\tau}\ge 0.91\) for \(\alpha\ge 0.5\)). Test NLL is essentially identical across methods, so the difference is not preference fit but whether the model recovers the latent utility gap or a scale-distorted score. The oracle W-DPO control tracks DPO rather than H-DPO, showing that loss-layer reweighting does not alter the homoscedastic target.

\subsection{Real-World Preference Optimization Benchmarks}
\label{sec:real_bench}

Table~\ref{tab:real_bench} summarizes the full benchmark suite on three base models. On RewardBench, H-DPO is at or above standard DPO across all three bases: it improves over DPO on Llama-3.1-8B-Instruct and Gemma-2-9B-it, and is statistically indistinguishable from DPO on Mistral-7B-Instruct-v0.3. Generation-side point estimates are likewise generally favorable, though most are not individually significant. We therefore treat the paired contrast against standard DPO on preference discrimination as the primary empirical claim from the real-world suite, with generation-side differences reported descriptively rather than as a universal win over neighboring methods.

Additional analyses support the intended mechanism. On RewardBench~v1, the learned scale remains positively associated with an external semantic-ambiguity proxy after controlling for reward margin, response lengths, and subset (partial \(\rho=0.298\), 95\% CI \([0.265,0.332]\)). On RewardBench~v2, more than half of the log-scale variance lies across response pairs under the same prompt (within-prompt share \(0.557\); ICC \(=0.443\)), indicating substantial pair-specific variation beyond prompt difficulty. Together, these findings are consistent with interpreting \(\tau_\phi\) as reflecting comparison-specific ambiguity rather than merely prompt difficulty or reward margin.

\begin{table}[t]
\centering
\footnotesize
\setlength{\tabcolsep}{2pt}
\renewcommand{\arraystretch}{0.85}
\caption{Real-world results for UltraFeedback-tuned models. \textbf{AE2}: AlpacaEval~2.0 length-controlled (LC) / raw win rate (WR); \textbf{AH}: Arena-Hard style-controlled (SC) / headline Elo win rate (WR); \textbf{RB}: RewardBench v1/v2 accuracy under the implicit-reward log-ratio. \(^\dagger\)SimPO is reference-free, so its RB entries are not commensurable (Appendix~\ref{app:full_results}). Bold = best per column.}
\label{tab:real_bench}
\begin{tabular}{@{}l@{\hspace{4pt}}rrrrrr@{\hspace{5pt}}rrrrrr@{\hspace{5pt}}rrrrrr@{}}
\toprule
& \multicolumn{6}{@{}c@{\hspace{5pt}}}{\textbf{Llama-3.1-8B-Instruct}} & \multicolumn{6}{@{}c@{\hspace{5pt}}}{\textbf{Gemma-2-9B-it}} & \multicolumn{6}{@{}c@{}}{\textbf{Mistral-7B-Instruct-v0.3}} \\
\cmidrule(lr){2-7}\cmidrule(lr){8-13}\cmidrule(lr){14-19}
& \multicolumn{2}{@{}c}{\textbf{AE2}} & \multicolumn{2}{c}{\textbf{AH}} & \multicolumn{2}{c@{\hspace{5pt}}}{\textbf{RB}} & \multicolumn{2}{@{}c}{\textbf{AE2}} & \multicolumn{2}{c}{\textbf{AH}} & \multicolumn{2}{c@{\hspace{5pt}}}{\textbf{RB}} & \multicolumn{2}{@{}c}{\textbf{AE2}} & \multicolumn{2}{c}{\textbf{AH}} & \multicolumn{2}{c@{}}{\textbf{RB}} \\
\cmidrule(lr){2-3}\cmidrule(lr){4-5}\cmidrule(lr){6-7}\cmidrule(lr){8-9}\cmidrule(lr){10-11}\cmidrule(lr){12-13}\cmidrule(lr){14-15}\cmidrule(lr){16-17}\cmidrule(lr){18-19}
\textbf{Method} & \multicolumn{1}{@{}c}{\textbf{LC}} & \multicolumn{1}{c}{\textbf{WR}} & \multicolumn{1}{c}{\textbf{SC}} & \multicolumn{1}{c}{\textbf{WR}} & \multicolumn{1}{c}{\textbf{v1}} & \multicolumn{1}{c@{\hspace{5pt}}}{\textbf{v2}} & \multicolumn{1}{@{}c}{\textbf{LC}} & \multicolumn{1}{c}{\textbf{WR}} & \multicolumn{1}{c}{\textbf{SC}} & \multicolumn{1}{c}{\textbf{WR}} & \multicolumn{1}{c}{\textbf{v1}} & \multicolumn{1}{c@{\hspace{5pt}}}{\textbf{v2}} & \multicolumn{1}{@{}c}{\textbf{LC}} & \multicolumn{1}{c}{\textbf{WR}} & \multicolumn{1}{c}{\textbf{SC}} & \multicolumn{1}{c}{\textbf{WR}} & \multicolumn{1}{c}{\textbf{v1}} & \multicolumn{1}{c@{}}{\textbf{v2}} \\
\midrule
DPO & 23.6 & 26.7 & 38.1 & 38.4 & 75.8 & 46.3 & 47.6 & 48.1 & 58.9 & 58.0 & 63.6 & 36.2 & 15.4 & 19.6 & 23.9 & 23.7 & 68.0 & 40.9 \\
SimPO\(^\dagger\) & 22.4 & 23.4 & 36.0 & 36.6 & 72.2 & 47.9 & 52.4 & 51.4 & 59.9 & 59.8 & 61.4 & 29.8 & 17.6 & 19.5 & 19.2 & 19.7 & 66.0 & 38.0 \\
IPO & 20.8 & 23.6 & 37.8 & 37.7 & 69.5 & 44.7 & 51.9 & 53.7 & 59.9 & 59.9 & 54.8 & 28.8 & 16.2 & 18.1 & 21.7 & 22.8 & 63.0 & 37.6 \\
\(\beta\)-DPO & 19.3 & 20.9 & 35.2 & 34.7 & 72.8 & 41.1 & 44.7 & 43.2 & 52.6 & 52.0 & 55.4 & 25.1 & 13.9 & 14.4 & 20.0 & 19.6 & 60.2 & 34.6 \\
\(\varepsilon\)-DPO & 20.9 & 24.0 & 39.1 & 39.0 & 75.2 & 47.2 & \textbf{54.7} & \textbf{55.5} & 56.9 & 56.5 & 62.3 & 35.0 & 12.3 & 18.9 & 21.4 & 21.1 & 68.1 & \textbf{42.1} \\
MixDPO & 18.7 & 21.5 & 35.0 & 34.6 & 76.4 & 40.2 & 41.4 & 39.4 & 54.4 & 53.2 & 60.9 & 30.5 & 10.8 & 10.1 & 17.1 & 16.6 & 65.8 & 38.8 \\
EM-DPO & 22.4 & 25.2 & 37.8 & 37.8 & 74.9 & 46.4 & 48.3 & 48.5 & 61.2 & 59.9 & 63.9 & 36.5 & 15.6 & 19.5 & 23.4 & 23.2 & \textbf{68.2} & 41.3 \\
NS-DPO & 22.0 & 24.2 & 39.2 & 39.2 & 75.7 & 46.1 & 51.0 & 50.6 & 61.6 & \textbf{60.4} & 63.9 & 36.3 & 15.6 & 19.9 & 23.3 & 23.6 & 68.1 & 41.0 \\
\midrule
\textbf{H-DPO} & \textbf{24.4} & \textbf{28.0} & \textbf{40.6} & \textbf{40.5} & \textbf{76.8} & \textbf{48.1} & 48.8 & 48.3 & \textbf{62.1} & 60.3 & \textbf{65.0} & \textbf{37.5} & \textbf{17.7} & \textbf{22.5} & \textbf{24.7} & \textbf{24.8} & 68.1 & 41.0 \\
\bottomrule
\end{tabular}
\end{table}

\begin{table}[t]
\centering
\normalsize
\setlength{\tabcolsep}{4pt}
\renewcommand{\arraystretch}{0.85}
\caption{Ablations on Llama-3.1-8B-Instruct; metric abbreviations as in Table~\ref{tab:real_bench}. Bold = best per column; marginal 95\% intervals for all variants are in Table~\ref{tab:ablation_full}.}
\label{tab:ablation}
\begin{tabular*}{\columnwidth}{@{}l@{\extracolsep{\fill}}cccccc@{}}
\toprule
\textbf{Variant} & \textbf{AE2 LC} & \textbf{AE2 WR} & \textbf{AH SC} & \textbf{AH WR} & \textbf{RB v1} & \textbf{RB v2} \\
\midrule
DPO (reference) & 23.6 & 26.7 & 38.1 & 38.4 & 75.8 & 46.3 \\
\textbf{H-DPO (full)} & \textbf{24.4} & \textbf{28.0} & 40.6 & 40.5 & \textbf{76.8} & \textbf{48.1} \\
\midrule
No division: additive head & 23.1 & 25.6 & 38.2 & 38.4 & 75.6 & 47.7 \\
No division: loss weight (W-DPO) & 21.2 & 22.5 & 38.5 & 37.9 & 71.0 & 43.5 \\
\addlinespace[1pt]
With division: no ref. cues & 22.6 & 25.3 & 37.8 & 38.0 & 75.6 & 47.9 \\
With division: no prompt feats. & 22.6 & 25.3 & \textbf{40.8} & \textbf{40.6} & 76.4 & 47.7 \\
With division: prompt feats. only & 21.1 & 24.1 & 36.8 & 37.1 & 75.7 & 48.0 \\
\bottomrule
\end{tabular*}
\end{table}

\subsection{Ablations for the Comparison-Scale Mechanism}
\label{sec:ablations}

We ablate H-DPO on Llama-3.1-8B-Instruct, holding the trainer, data, reference policy, decoding, \(\beta\), and \(\lambda_\tau\) fixed. The first group removes the inside-logit division while keeping the head: the additive-head variant is capacity-matched to full H-DPO and differs only in whether the learned scalar divides the preference logit, while the loss-weight variant uses the same signal only as a per-pair weight. The second keeps the division but zeros feature groups before the head: frozen-reference ambiguity cues (``no ref.\ cues''), prompt-conditioned features (``no prompt feats.''), or all but the latter (``prompt feats.\ only''); see Appendix~\ref{app:hdpo_impl} for the full feature list.

Table~\ref{tab:ablation} shows that the inside-logit mechanism matters on the discrimination axis. Removing the division weakens the gain and brings performance close to DPO, while using the same signal as a loss weight is substantially worse: it drops RewardBench by \(5.82\) points on v1 and \(4.58\) on v2 relative to full H-DPO, and is the only variant below plain DPO on both versions. By contrast, the feature-mask variants remain comparatively close to the full model on RewardBench, although keeping only the prompt-conditioned features also weakens generation metrics (Table~\ref{tab:ablation}). This pattern is consistent with the taxonomy in Section~\ref{sec:taxonomy}: the main effect comes from modeling comparison-specific observation scale inside the conditional preference model, with pair-level comparison features appearing to be the active ingredient rather than auxiliary capacity or generic pair-adaptive weighting.

\section{Conclusion}
\label{sec:conclusion}

We presented a unified random-utility view of heterogeneity in direct preference optimization, isolated a DPO-side branch of comparison-specific observation-scale heterogeneity, and instantiated it as H-DPO. Our central result is that homoscedastic DPO is semantically misspecified for this branch: it learns a scale-distorted utility signal; because observation scale is positive, this primarily affects magnitude rather than population pairwise ranking.

The policy interpretation is now explicit. Under the recovery conditions of Corollary~\ref{cor:policy_optimality}, globally rescaling H-DPO's population log-ratios to the target KL budget recovers the policy maximizing expected latent utility at that budget, and the utility gain over a same-budget comparator is strict whenever the two policies differ on prompts of positive probability. This is a population-level statement; whether the neural scale head meets the recovery conditions remains open (Section~\ref{sec:identifiability_refined}), and Appendix~\ref{app:matched_kl} measures the gain empirically for policies built from the learned scores.

Two open directions follow. First, our identifiability analysis is scoped: it establishes \emph{local} identifiability up to global scaling within restricted smooth heteroscedastic-logit families via a single-feature worked example, but does not verify the local-injectivity and Fisher non-degeneracy conditions for the full neural scale head (Appendices~\ref{app:sec4_identifiability}--\ref{app:ident_example}); extending them to feature-dependent heads is left open. Second, our discrimination metric uses the single-response implicit reward, so \(\tau_\phi\) does not enter it and sign-based discrimination is insensitive to the distortion in population (Appendix~\ref{app:ranking_bon}); the magnitude-sensitive channel is now probed by a synthetic matched-KL check that consumes score magnitudes directly (Appendix~\ref{app:matched_kl}) and a real-model best-of-\(N\) response-selection evaluation (Appendix~\ref{app:real_bon}), both favoring H-DPO. What remains open is a pairwise rule consuming \(\tau_\phi\) directly (Appendix~\ref{app:hdpo_impl}) and a calibration comparison of \(\sigma(\beta\,\Delta_\pi/\tau_\phi)\) vs.\ \(\sigma(\beta\,\Delta_\pi)\).

\clearpage
\subsection*{AI use statement}
Generative AI tools were used to assist with literature discovery and citation checking; checking mathematical claims and proof arguments; and language polishing, including translation, readability editing, manuscript restructuring, and \LaTeX{} formatting. Generative AI was not used to generate synthetic or benchmark data, to create benchmark labels, to clean or restructure the datasets, or to autonomously execute the reported experiments. The authors manually verified cited sources, derivations, proofs, code changes, experimental outputs, statistical calculations, and all resulting claims. All authors reviewed the AI-assisted work and take responsibility for the final text, claims, code, data usage, and artifacts.

\subsection*{Ethics statement}
This work studies preference optimization for language models using existing preference and evaluation datasets. It introduces no new human-subject data collection. As with other alignment methods, improved preference optimization may inherit biases or limitations from the training preferences, reference policies, reward models, and evaluation judges. We therefore interpret the reported gains as benchmark-specific evidence rather than as a guarantee of universally aligned behavior.

\subsection*{Reproducibility statement}
The paper states the statistical model, objectives, assumptions, and principal experimental protocol in the main text. Complete proofs and an identifiability example are provided in the supplementary material. The supplementary material also documents the scale-head features and training algorithm, synthetic data-generating process and commands, real-world training and evaluation configurations, full confidence intervals and paired tests, ablation definitions, and hyperparameter sweeps. These materials are intended to make the theoretical and empirical claims independently auditable; code and machine-readable experiment artifacts are provided as supplementary material.

\bibliography{references}
\bibliographystyle{iclr2027_conference}

\appendix

\section{Why Semantic Faithfulness Requires More Than Monotone Agreement}
\label{app:utility_faithful}

This appendix clarifies the semantic criterion used in Definition~\ref{def:utility_faithful_clean}. The issue is not merely whether a learned score preserves the ordering of latent utility gaps, but whether it preserves the latent utility-gap \emph{object} associated with the branch itself. This distinction matters because Theorem~\ref{thm:semantic_misspec_clean} is a statement about score semantics, not merely about ranking consistency.

In the error-layer branch studied in this paper, the latent utility gap \(\Delta^\star(Z)\) enters the conditional preference probability jointly with the comparison-specific observation scale \(\tau^\star(Z)\) through the ratio \(\Delta^\star(Z)/\tau^\star(Z)\). Binary preference probabilities therefore depend only on this ratio. As a result, criteria based only on probability matching or on monotone agreement with \(\Delta^\star(Z)\) are too weak for the semantic question in Section~\ref{sec:theory}: they do not distinguish recovery of the latent utility gap itself from recovery of a score that absorbs comparison-specific scale.

A weaker alternative would be \emph{ordinal faithfulness}, requiring only that the learned score be a strictly increasing transform of the latent utility gap:
\[
\Delta(Z)=g(\Delta^\star(Z))
\qquad \text{a.s.}
\]
for some strictly increasing measurable function \(g\). Such a criterion is appropriate if one cares only about ranking. It is not appropriate here, because the error-layer branch posits a specific latent decomposition: \(\Delta^\star(Z)\) is the utility-gap quantity of interest, whereas \(\tau^\star(Z)\) is a distinct comparison-scale quantity. Monotone agreement preserves order only; it does not preserve the magnitude semantics of the latent utility gap.

This distinction is essential for the misspecification result. Under the heteroscedastic branch, a homoscedastic score can exactly match the true conditional preference probabilities by encoding
\[
\Delta_{\mathrm{dist}}(Z):=\Delta^\star(Z)/\tau^\star(Z),
\]
as stated in Corollary~\ref{cor:distorted_clean}. In general, \(\Delta_{\mathrm{dist}}(Z)\) mixes utility magnitude with local observation scale and therefore does not represent the latent utility gap itself. If semantic faithfulness were defined only up to arbitrary monotone transformation, then exact probability matching by an order-compatible surrogate would not be excluded. That notion would therefore be too weak to certify recovery of the latent utility-gap object studied in this paper.

Definition~\ref{def:utility_faithful_clean} therefore requires proportional recovery:
\[
\Delta(Z)=c\,\Delta^\star(Z)
\qquad \text{a.s. for some } c>0.
\]
This matches the natural invariance of the branch. Since \((\Delta^\star,\tau^\star)\) and \((c\Delta^\star,c\tau^\star)\) induce the same conditional preference probabilities, the latent decomposition is identifiable only up to joint global scaling. Proportional recovery preserves exactly this unavoidable ambiguity and no more: it allows global renormalization, but it does not allow comparison-specific scale variation to be absorbed into the score.

The following proposition shows that exact probability matching alone does not imply recovery of the latent utility-gap object.

\begin{proposition}[Exact probability matching does not imply proportional recovery]
\label{prop:monotone_too_weak}
Suppose the true conditional preference probability satisfies Eq.~\eqref{eq:true_hetero_sec4_clean}, and assume that \(\tau^\star(Z)\) is not almost surely constant on \(\{Z:\Delta^\star(Z)\neq 0\}\). Define
\[
\Delta_{\mathrm{dist}}(Z):=\Delta^\star(Z)/\tau^\star(Z).
\]
Then:
\begin{enumerate}
    \item the homoscedastic score model \(p_\Delta(Z)=\sigma(\beta\,\Delta(Z))\) with \(\Delta=\Delta_{\mathrm{dist}}\) satisfies
    \[
    p_\Delta(Z)=p^\star(Z)
    \qquad \text{a.s.},
    \]
    and
    \item there is no constant \(c>0\) such that
    \[
    \Delta_{\mathrm{dist}}(Z)=c\,\Delta^\star(Z)
    \qquad \text{a.s. on } \{Z:\Delta^\star(Z)\neq 0\}.
    \]
\end{enumerate}
\end{proposition}

\begin{proof}
By Eq.~\eqref{eq:true_hetero_sec4_clean},
\[
p^\star(Z)
=
\sigma\!\left(\beta\,\Delta^\star(Z)/\tau^\star(Z)\right)
=
\sigma\!\left(\beta\,\Delta_{\mathrm{dist}}(Z)\right)
\qquad \text{a.s.},
\]
which proves the first claim.

For the second claim, suppose there exists \(c>0\) such that
\[
\Delta^\star(Z)/\tau^\star(Z)=c\,\Delta^\star(Z)
\qquad \text{a.s. on } \{Z:\Delta^\star(Z)\neq 0\}.
\]
On \(\{Z:\Delta^\star(Z)\neq 0\}\), division by \(\Delta^\star(Z)\) is valid, yielding
\[
1/\tau^\star(Z)=c
\qquad \text{a.s.},
\]
so \(\tau^\star(Z)\) is almost surely constant on \(\{Z:\Delta^\star(Z)\neq 0\}\), contradicting the assumption.
\end{proof}

Proposition~\ref{prop:monotone_too_weak} clarifies why Definition~\ref{def:utility_faithful_clean} uses proportional recovery rather than a weaker criterion based only on ranking or exact probability fit. For the error-layer branch, the relevant notion of semantic faithfulness must preserve the utility-gap quantity up to the same global scaling ambiguity under which the branch itself is identifiable. In this sense, Theorem~\ref{thm:semantic_misspec_clean} does not rely on an arbitrary strengthening of faithfulness; it uses the weakest notion that still preserves the branch-level utility-gap semantics.

\section{Proofs for the Main Theoretical Results}
\label{app:sec4_proofs}

This appendix collects proofs of the main theoretical results stated in Section~\ref{sec:theory}. As in the main text, these are branch-level statements for restricted heteroscedastic-logit families rather than claims about arbitrary neural parameterizations.

\subsection{Proof of Theorem~\ref{thm:semantic_misspec_clean}}

\begin{proof}[Proof of Theorem~\ref{thm:semantic_misspec_clean}]
Assume for contradiction that there exists a measurable score function \(\Delta(Z)\) such that the homoscedastic score model \(p_\Delta(Z)=\sigma(\beta\,\Delta(Z))\) is utility-faithfully specified for \(p^\star(Z)\) in the sense of Definition~\ref{def:utility_faithful_clean}. Then, by definition, there exists a constant \(c>0\) such that
\begin{align}
\Delta(Z)=c\,\Delta^\star(Z)
\qquad \text{a.s.},
\label{eq:app_thm1_prop}
\end{align}
and
\begin{align}
p_\Delta(Z)=p^\star(Z)
\qquad \text{a.s.}
\label{eq:app_thm1_match}
\end{align}

Using Eq.~\eqref{eq:true_hetero_sec4_clean} and the definition of \(p_\Delta\), Eq.~\eqref{eq:app_thm1_match} implies
\begin{align}
\sigma(\beta\,\Delta(Z))
=
\sigma\!\left(\beta\,\Delta^\star(Z)/\tau^\star(Z)\right)
\qquad \text{a.s.}
\end{align}
Since the logistic link \(\sigma\) is strictly increasing and hence injective, it follows that
\begin{align}
\beta\,\Delta(Z)
=
\beta\,\Delta^\star(Z)/\tau^\star(Z)
\qquad \text{a.s.}
\end{align}
Because \(\beta>0\), we obtain
\begin{align}
\Delta(Z)
=
\Delta^\star(Z)/\tau^\star(Z)
\qquad \text{a.s.}
\label{eq:app_thm1_ratio}
\end{align}

Combining Eqs.~\eqref{eq:app_thm1_prop} and \eqref{eq:app_thm1_ratio} yields
\begin{align}
c\,\Delta^\star(Z)
=
\Delta^\star(Z)/\tau^\star(Z)
\qquad \text{a.s.}
\end{align}
Hence, on the set \(\{Z:\Delta^\star(Z)\neq 0\}\),
\begin{align}
c
=
1/\tau^\star(Z)
\qquad \text{a.s.}
\end{align}
Therefore \(\tau^\star(Z)\) is almost surely constant on \(\{Z:\Delta^\star(Z)\neq 0\}\), contradicting the hypothesis. This contradiction proves that no homoscedastic score model can be utility-faithfully specified for \(p^\star(Z)\).
\end{proof}

\subsection{Proof of Corollary~\ref{cor:distorted_clean}}

\begin{proof}[Proof of Corollary~\ref{cor:distorted_clean}]
Assume that a measurable function \(\Delta(Z)\) satisfies
\begin{align}
\sigma(\beta\,\Delta(Z))=p^\star(Z)
\qquad \text{a.s.}
\label{eq:app_cor_match}
\end{align}
Using Eq.~\eqref{eq:true_hetero_sec4_clean}, Eq.~\eqref{eq:app_cor_match} becomes
\begin{align}
\sigma(\beta\,\Delta(Z))
=
\sigma\!\left(\beta\,\Delta^\star(Z)/\tau^\star(Z)\right)
\qquad \text{a.s.}
\end{align}
Since \(\sigma\) is strictly increasing and hence injective, and \(\beta>0\), it follows that
\begin{align}
\Delta(Z)
=
\Delta^\star(Z)/\tau^\star(Z)
\qquad \text{a.s.}
\end{align}
Thus any exact homoscedastic fit must recover the distorted score \(\Delta^\star(Z)/\tau^\star(Z)\).
\end{proof}

\subsection{Proof of Theorem~\ref{thm:fisher_clean}}

\begin{proof}[Proof of Theorem~\ref{thm:fisher_clean}]
We first prove the probability-level claim and then the local parameter-level claim.

Recall the population cross-entropy risk
\begin{align}
\mathcal R(\theta,\phi)
=
\mathbb E\Big[
- p^\star(Z)\log p_{\theta,\phi}(Z)
- (1-p^\star(Z))\log(1-p_{\theta,\phi}(Z))
\Big].
\end{align}
Let \(q(Z):=p_{\theta,\phi}(Z)\). Since \(q(Z)=\sigma(\eta_{\theta,\phi}(Z))\in(0,1)\) a.s., the pointwise cross-entropy and KL terms below are well defined. By assumption, \(p^\star(Z)=p_{\theta^\star,\phi^\star}(Z)\) a.s., so the model is realizable.

For each \(Z\), define the pointwise Bernoulli cross-entropy
\begin{align}
\ell_Z(q; p^\star)
:=
- p^\star(Z)\log q(Z)
- (1-p^\star(Z))\log(1-q(Z)).
\end{align}
Then
\begin{align}
\mathcal R(\theta,\phi)
=
\mathbb E\big[\ell_Z(q; p^\star)\big].
\end{align}
Using the standard decomposition of cross-entropy into entropy plus Kullback--Leibler divergence,
\begin{align}
\ell_Z(q; p^\star)
&=
- p^\star(Z)\log p^\star(Z)
- (1-p^\star(Z))\log(1-p^\star(Z)) \nonumber\\
&\quad
+ \mathrm{KL}\!\left(\mathrm{Bern}(p^\star(Z))\,\|\,\mathrm{Bern}(q(Z))\right),
\end{align}
so
\begin{align}
\mathcal R(\theta,\phi)
=
\mathcal R^\star
+
\mathbb E\!\left[
\mathrm{KL}\!\left(\mathrm{Bern}(p^\star(Z))\,\|\,\mathrm{Bern}(p_{\theta,\phi}(Z))\right)
\right],
\label{eq:app_risk_decomp}
\end{align}
where
\begin{align}
\mathcal R^\star
:=
\mathbb E\Big[
- p^\star(Z)\log p^\star(Z)
- (1-p^\star(Z))\log(1-p^\star(Z))
\Big]
\end{align}
does not depend on \((\theta,\phi)\).

Because the Bernoulli KL divergence is nonnegative and vanishes if and only if its two arguments are equal, Eq.~\eqref{eq:app_risk_decomp} implies that
\begin{align}
\mathcal R(\theta,\phi)\ge \mathcal R^\star
\end{align}
for all \((\theta,\phi)\), with equality if and only if
\begin{align}
p_{\theta,\phi}(Z)=p^\star(Z)
\qquad \text{a.s.}
\end{align}
Since \(p^\star(Z)=p_{\theta^\star,\phi^\star}(Z)\) a.s.\ by assumption, \((\theta^\star,\phi^\star)\) attains the value \(\mathcal R^\star\). Hence global minimizers exist, and every global minimizer \((\hat\theta,\hat\phi)\) of \(\mathcal R\) satisfies
\begin{align}
p_{\hat\theta,\hat\phi}(Z)=p^\star(Z)
\qquad \text{a.s.}
\end{align}
This proves the first claim.

For the second claim, assume in addition that the family is locally identifiable up to global scaling at \((\theta^\star,\phi^\star)\). Let \((\hat\theta,\hat\phi)\) be any global minimizer sufficiently close to \((\theta^\star,\phi^\star)\). By the first part,
\begin{align}
p_{\hat\theta,\hat\phi}(Z)=p^\star(Z)=p_{\theta^\star,\phi^\star}(Z)
\qquad \text{a.s.}
\end{align}
Since the logistic link is injective, this is equivalent to equality of the induced heteroscedastic logit fields almost surely:
\begin{align}
\eta_{\hat\theta,\hat\phi}(Z)=\eta_{\theta^\star,\phi^\star}(Z)
\qquad \text{a.s.}
\end{align}
By the local-identifiability-up-to-scaling assumption stated in Section~\ref{sec:identifiability_refined}, equality of the induced fields in a neighborhood of \((\theta^\star,\phi^\star)\) implies that \((\hat\theta,\hat\phi)\) belongs to the same local equivalence class as \((\theta^\star,\phi^\star)\) modulo global scaling.
\end{proof}

\subsection{Proof of Corollary~\ref{cor:policy_optimality} (policy-optimality)}
\label{app:proof_policy_optimality}

\begin{proof}[Proof of Corollary~\ref{cor:policy_optimality}]
By realizability, a global minimizer of \(\mathcal R\) in Eq.~\eqref{eq:population_ce_sec4_clean} matches the conditional preference probabilities almost surely. With the scale known, \(\pi_\beta\) realizes the true gaps because \(\beta\,\Delta_{\pi_\beta}(x,a,b)=u(x,a)-u(x,b)\); injectivity of the logistic link then gives \(\Delta_{\bar\pi_H}=\Delta^\star\). With a learned scale, Theorem~\ref{thm:fisher_clean} applied at a parameter pair realizing \((\Delta^\star,\tau^\star)\) yields \((\Delta_{\bar\pi_H},\tau_H)=(c\,\Delta^\star,c\,\tau^\star)\) for a single \(c>0\) at a minimizer in the stated neighborhood.

On each observed edge \((a,b)\), the difference of \(\log(\bar\pi_H/\pi_{\mathrm{ref}})\) across its endpoints therefore equals \(c\,[u(x,a)-u(x,b)]/\beta\), and both sides are differences of response-level functions. By connectivity, \(\log(\bar\pi_H(y\mid x)/\pi_{\mathrm{ref}}(y\mid x))=c\,u(x,y)/\beta+d(x)\) throughout the support, for a prompt-dependent constant \(d(x)\). Multiplying this log-ratio by \(\beta/(c\,\beta_K)\), exponentiating, multiplying by \(\pi_{\mathrm{ref}}\), and normalizing within each prompt gives \(\pi_H=\pi_K^\star\).

For any comparator \(\pi_D\) on the reference support, substituting \(\log(\pi_K^\star/\pi_{\mathrm{ref}})=u/\beta_K-\log Z_K(x)\) into the KL divergence gives
\begin{align}
U(\pi_K^\star)-U(\pi_D)
&=\beta_K\bigl[K(\pi_K^\star)-K(\pi_D)\bigr]+\beta_K\,\mathbb E_x\,\mathrm{KL}\bigl(\pi_D(\cdot\mid x)\,\Vert\,\pi_K^\star(\cdot\mid x)\bigr)\notag\\
&=\beta_K\,\mathbb E_x\,\mathrm{KL}\bigl(\pi_D(\cdot\mid x)\,\Vert\,\pi_K^\star(\cdot\mid x)\bigr)\quad\text{at matched KL},
\end{align}
which proves Eq.~\eqref{eq:matched_kl_gain}, including its equality condition, for every same-budget comparator (take \(\pi_K^\star=\pi_H\)). For the sufficient condition, let \(\bar\pi_D\) be an exact homoscedastic fit before rescaling; Corollary~\ref{cor:distorted_clean} gives \(\Delta_{\bar\pi_D}=\Delta^\star/\tau^\star\) on observed comparisons. If its positively rescaled policy coincided with \(\pi_K^\star\), its original gaps would be a single positive global multiple of \(\Delta^\star\), forcing \(\tau^\star\) constant almost surely on \(\{\Delta^\star\neq0\}\), contrary to hypothesis; hence the inequality is strict in this case. Remark~\ref{rem:strictness_counterexample} below shows that this exact-fit hypothesis cannot be dropped.
\end{proof}

\begin{remark}[Scale variation alone does not force a strict gain]
\label{rem:strictness_counterexample}
The exact-fit hypothesis in the strictness claim cannot be dropped. Fix a uniform reference, \(\beta=1\), and three responses \(A,B,C\) with rewards \((1,0,-1)\); let the comparisons \(AB,BC,AC\) be equally weighted with noise scales \((1,1,2)\). The three true preference logits \(\beta\Delta^\star/\tau^\star\) all equal \(1\), but any homoscedastic policy gap must satisfy \(s_A-s_C=(s_A-s_B)+(s_B-s_C)\), so the three edges cannot all be matched exactly: although the comparison graph is connected, the distorted field \(\Delta^\star/\tau^\star\) is not realizable as a policy gap. Writing \(a=s_A-s_B\), \(b=s_B-s_C\), and \(p=\sigma(1)\), the homoscedastic population risk is proportional to \(\ell_p(a)+\ell_p(b)+\ell_p(a+b)\) with \(\ell_p(t)=\log(1+e^t)-pt\). This is strictly convex and symmetric in \((a,b)\), so its unique minimizer has \(a=b=t\) with \(\sigma(t)+\sigma(2t)=2p\), i.e.\ \(t\approx0.685>0\); the fitted gaps \((t,t,2t)\) are proportional to the true reward gaps \((1,1,2)\). The homoscedastic minimizer is therefore a projection that, after global rescaling, coincides with \(\pi_H\), so the matched-KL utility gain is zero even though \(\tau^\star\) varies on \(\{\Delta^\star\neq0\}\). Strictness thus requires the exact-fit (non-projection) hypothesis, not scale variation alone.
\end{remark}

\subsection{Estimation Distortion of the Homoscedastic Fit}
\label{app:estimation_distortion}

The following corollary makes precise the sense in which an exact homoscedastic fit to the heteroscedastic branch recovers the distorted target \(\Delta^\star/\tau^\star\) rather than the latent utility gap \(\Delta^\star\), both at the population level and for the empirical risk minimizer; it formalizes the population-minimizer claim stated in the main text immediately after Corollary~\ref{cor:distorted_clean}. Throughout this subsection and the next, let \(\mathfrak D\) denote a class of measurable scores that contains \(\Delta^\star/\tau^\star\).

\begin{corollary}[Estimation distortion of the homoscedastic fit]
\label{cor:estimation_distortion}
Let \(Y\mid Z\sim\mathrm{Bernoulli}(p^\star(Z))\) and \(\mathcal R_{\mathrm{homo}}(\Delta)=\mathbb E[\ell_{\mathrm{CE}}(\Delta;Z)]\), where \(\ell_{\mathrm{CE}}\) is the pointwise Bernoulli cross-entropy. If \(\Delta^\star/\tau^\star\in\mathfrak D\), then \(\mathcal R_{\mathrm{homo}}\) is minimized over all measurable scores uniquely at \(\Delta^\star/\tau^\star\). Let \(\ell(\Delta;Z,Y)=-Y\log\sigma(\beta\Delta(Z))-(1-Y)\log\bigl(1-\sigma(\beta\Delta(Z))\bigr)\) be the observed-label logistic loss, so that \(\mathbb E[\ell(\Delta;Z,Y)\mid Z]=\ell_{\mathrm{CE}}(\Delta;Z)\) and \(\mathbb E[\ell(\Delta;Z,Y)]=\mathcal R_{\mathrm{homo}}(\Delta)\). If in addition \(\mathcal R_{\mathrm{homo}}\) has a well-separated minimum on \(\mathfrak D\) and \(\{\ell(\Delta;\cdot,\cdot):\Delta\in\mathfrak D\}\) obeys a uniform law of large numbers with an integrable envelope, then any empirical minimizer \(\hat\Delta_n\in\arg\min_{\mathfrak D}\tfrac1n\sum_i \ell(\Delta;Z_i,Y_i)\) satisfies \(\mathcal R_{\mathrm{homo}}(\hat\Delta_n)\to_p\min_{\mathfrak D}\mathcal R_{\mathrm{homo}}\) and \(\sigma(\beta\hat\Delta_n)\to_p p^\star\) in \(L^1(\mathcal P)\).
\end{corollary}

\begin{proof}
\emph{Population uniqueness.} Let \(Y=\mathbf 1\{y_w\succ y_l\}\) with \(Y\mid Z\sim\mathrm{Bernoulli}(p^\star(Z))\), so that \(\mathcal R_{\mathrm{homo}}(\Delta)=\mathbb E[\ell_{\mathrm{CE}}(\Delta;Z)]\) is the marginal expectation of the pointwise cross-entropy loss. For any measurable score \(\Delta\),
\begin{align}
\mathcal R_{\mathrm{homo}}(\Delta)-\mathcal R_{\mathrm{homo}}(\Delta^\star/\tau^\star)
=
\mathbb E\Big[\mathrm{KL}\big(\mathrm{Bern}(p^\star(Z))\,\big\|\,\mathrm{Bern}(\sigma(\beta\Delta(Z)))\big)\Big],
\end{align}
because \(\mathcal R_{\mathrm{homo}}(\Delta^\star/\tau^\star)\) equals the conditional entropy \(\mathbb E[-p^\star\log p^\star-(1-p^\star)\log(1-p^\star)]\): indeed \(\sigma(\beta\Delta^\star/\tau^\star)=p^\star\) a.s.\ by Eq.~\eqref{eq:true_hetero_sec4_clean}. The Bernoulli cross-entropy is a strictly proper scoring rule~\citep{gneiting2007strictly}, so the integrand is nonnegative and vanishes only when \(\sigma(\beta\Delta(Z))=p^\star(Z)\) almost surely. Since \(\sigma\) is strictly increasing and \(\beta>0\), this holds if and only if \(\Delta(Z)=\Delta^\star(Z)/\tau^\star(Z)\) almost surely. Hence \(\mathcal R_{\mathrm{homo}}\) is minimized over all measurable scores uniquely at \(\Delta^\star/\tau^\star\), which lies in \(\mathfrak D\) by assumption.

\emph{Empirical consistency.} Assume \(\mathcal R_{\mathrm{homo}}\) has a well-separated minimum on \(\mathfrak D\) and \(\{\ell(\Delta;\cdot,\cdot):\Delta\in\mathfrak D\}\) obeys a uniform law of large numbers with an integrable envelope, so that \(\sup_{\Delta\in\mathfrak D}\big|\tfrac1n\sum_{i=1}^n\ell(\Delta;Z_i,Y_i)-\mathcal R_{\mathrm{homo}}(\Delta)\big|\to_p0\) (using \(\mathbb E[\ell(\Delta;Z,Y)]=\mathcal R_{\mathrm{homo}}(\Delta)\)). By the standard consistency theorem for \(M\)-estimators under a uniformly converging criterion and a well-separated population minimum~\citep[Ch.~5]{vandervaart1998asymptotic}, any empirical minimizer \(\hat\Delta_n\in\arg\min_{\mathfrak D}\tfrac1n\sum_i\ell(\Delta;Z_i,Y_i)\) satisfies \(\mathcal R_{\mathrm{homo}}(\hat\Delta_n)\to_p\min_{\mathfrak D}\mathcal R_{\mathrm{homo}}=\mathcal R_{\mathrm{homo}}(\Delta^\star/\tau^\star)\).

\emph{\(L^1\) convergence of the induced probabilities.} The risk gap equals the expected KL divergence, so \(\mathbb E[\mathrm{KL}(\mathrm{Bern}(p^\star)\,\|\,\mathrm{Bern}(\sigma(\beta\hat\Delta_n)))]\to_p0\). For Bernoulli laws the total variation distance is \(|p-q|\), and Pinsker's inequality gives \(|p-q|\le\sqrt{\mathrm{KL}/2}\) pointwise. Therefore, by Jensen,
\begin{align}
\mathbb E\big|\sigma(\beta\hat\Delta_n(Z))-p^\star(Z)\big|
\le
\sqrt{\tfrac12\,\mathbb E\big[\mathrm{KL}(\mathrm{Bern}(p^\star)\,\|\,\mathrm{Bern}(\sigma(\beta\hat\Delta_n)))\big]}
\;\to_p\;0,
\end{align}
that is, \(\sigma(\beta\hat\Delta_n)\to_p p^\star\) in \(L^1(\mathcal P)\). We claim only convergence in risk and in \(L^1\) of the induced probabilities; uniform convergence of \(\hat\Delta_n\) to \(\Delta^\star/\tau^\star\) as functions would additionally require entropy or bracketing conditions on \(\mathfrak D\), which we do not impose.
\end{proof}

\subsection{Weighting Invariance of the Population Target}
\label{app:weighting_invariance}

\begin{proposition}[Weighting invariance of the population target]
\label{prop:weighting_invariance}
For any measurable weight \(w(Z)>0\), let \(\mathcal R_w(\Delta)=\mathbb E[w(Z)\,\ell_{\mathrm{CE}}(\Delta;Z)]\), and suppose the weighted baseline risk is finite, \(\mathcal R_w(\Delta^\star/\tau^\star)=\mathbb E[w(Z)\,\ell_{\mathrm{CE}}(\Delta^\star/\tau^\star;Z)]<\infty\), so that the risks and their difference below are well defined. If \(\sigma(\beta\Delta^\star/\tau^\star)=p^\star\) almost surely and \(\Delta^\star/\tau^\star\in\mathfrak D\), then for every measurable score \(\Delta\), \(\mathcal R_w(\Delta)-\mathcal R_w(\Delta^\star/\tau^\star)=\mathbb E\big[w(Z)\,\mathrm{KL}\big(\mathrm{Bern}(p^\star(Z))\,\big\|\,\mathrm{Bern}(\sigma(\beta\Delta(Z)))\big)\big]\ge0\), with equality if and only if \(\sigma(\beta\Delta)=p^\star\) almost surely. Hence the population minimizer of every positively reweighted homoscedastic objective over the rich class is \(\Delta^\star/\tau^\star\), independent of \(w\).
\end{proposition}

\begin{proof}
Let \(Y\mid Z\sim\mathrm{Bernoulli}(p^\star(Z))\) and write the pointwise cross-entropy as \(\ell_{\mathrm{CE}}(\Delta;Z)=-p^\star(Z)\log\sigma(\beta\Delta(Z))-(1-p^\star(Z))\log(1-\sigma(\beta\Delta(Z)))\), so that \(\mathcal R_w(\Delta)=\mathbb E[w(Z)\,\ell_{\mathrm{CE}}(\Delta;Z)]\). Since \(\sigma(\beta\Delta^\star/\tau^\star)=p^\star\) almost surely by Eq.~\eqref{eq:true_hetero_sec4_clean}, evaluating at \(\Delta^\star/\tau^\star\in\mathfrak D\) gives, for any measurable \(\Delta\),
\begin{align}
\mathcal R_w(\Delta)-\mathcal R_w(\Delta^\star/\tau^\star)
=
\mathbb E\Big[w(Z)\,\mathrm{KL}\big(\mathrm{Bern}(p^\star(Z))\,\big\|\,\mathrm{Bern}(\sigma(\beta\Delta(Z)))\big)\Big].
\end{align}
Because \(w(Z)>0\) almost surely and the Bernoulli cross-entropy is a strictly proper scoring rule~\citep{gneiting2007strictly}, the integrand is almost surely nonnegative and vanishes only where \(\sigma(\beta\Delta(Z))=p^\star(Z)\). Hence \(\mathcal R_w(\Delta)\ge\mathcal R_w(\Delta^\star/\tau^\star)\) with equality if and only if \(\sigma(\beta\Delta(Z))=p^\star(Z)\) almost surely. As \(\sigma\) is strictly increasing and \(\beta>0\), this holds if and only if \(\Delta(Z)=\Delta^\star(Z)/\tau^\star(Z)\) almost surely. Every minimizer of \(\mathcal R_w\) over \(\mathfrak D\) therefore coincides with \(\Delta^\star/\tau^\star\) almost surely, independently of the particular positive weight \(w\). Since \(\tau^\star\) is not almost surely constant on \(\{\Delta^\star\neq0\}\), this minimizer is not proportional to \(\Delta^\star\) there, so it fails condition~(1) of Definition~\ref{def:utility_faithful_clean} and is not utility-faithful. Weighting can rescale the contribution of individual comparisons to the empirical average, but it cannot move the population minimizer off \(\Delta^\star/\tau^\star\); only replacing the homoscedastic conditional model \(\sigma(\beta\Delta)\) by the heteroscedastic model \(\sigma(\beta\Delta/\tau)\), which changes the pointwise minimizer itself, alters the population target.
\end{proof}

\subsection{Proof of Proposition~\ref{prop:non_equiv_loss_layer}}
\label{app:non_equiv_proof}

\begin{proof}[Proof of Proposition~\ref{prop:non_equiv_loss_layer}]
We prove two related claims. First, for a fixed comparison, the H-DPO loss profile
\[
-\log \sigma(\beta\Delta/\tau)
\]
cannot be represented for all scores \(\Delta\) by any score-independent positive reweighting of the homoscedastic DPO loss, except in the trivial case \(\tau=1\). Second, a nontrivially reweighted homoscedastic loss is not itself the negative log-likelihood of any one-dimensional logistic preference model in the score. The first claim is the one used in Proposition~\ref{prop:non_equiv_loss_layer}; the second is a further structural clarification.

\emph{Part I: profile equality with score-independent reweighting.}
Fix a comparison and suppress its dependence in \(\tau\). Consider
\begin{align}
f(\Delta)&:=-\log\sigma(\beta\Delta/\tau)=\operatorname{softplus}(-\beta\Delta/\tau),\\
g(\Delta)&:=w\,[-\log\sigma(\beta\Delta)]+c
= w\,\operatorname{softplus}(-\beta\Delta)+c,
\end{align}
where \(w>0\) is score-independent and \(c\in\mathbb R\) is an arbitrary additive constant. Suppose \(f(\Delta)=g(\Delta)\) for all \(\Delta\in\mathbb R\). Then their derivatives agree everywhere. Since \(\operatorname{softplus}'(t)=\sigma(t)\),
\begin{align}
f'(\Delta)&=-\frac{\beta}{\tau}\sigma(-\beta\Delta/\tau),
&
g'(\Delta)&=-w\beta\,\sigma(-\beta\Delta).
\end{align}
Equating derivatives and cancelling \(\beta>0\) gives
\begin{align}
w=\frac{\sigma(-\beta\Delta/\tau)}{\tau\,\sigma(-\beta\Delta)}
\qquad \text{for all }\Delta\in\mathbb R.
\label{eq:app_w_profile_revised}
\end{align}
The right-hand side must therefore be constant in \(\Delta\). Taking \(\Delta\to+\infty\) and using \(\sigma(-t)\sim e^{-t}\) yields
\begin{align}
w
=
\lim_{\Delta\to+\infty}
\frac{\sigma(-\beta\Delta/\tau)}{\tau\,\sigma(-\beta\Delta)}
=
\lim_{\Delta\to+\infty}
\frac{1}{\tau}e^{\beta\Delta(1-1/\tau)}.
\end{align}
If \(\tau>1\), the limit is \(+\infty\); if \(\tau<1\), the limit is \(0\). Hence a finite positive constant \(w\) is possible only when \(\tau=1\). In that case Eq.~\eqref{eq:app_w_profile_revised} gives \(w=1\), and then \(f\equiv g\) forces \(c=0\). Conversely, when \(\tau=1\), the choice \(w=1,c=0\) indeed gives \(f\equiv g\).

Thus, for any comparison with \(\tau\neq 1\), there is no score-independent \(w>0\) and no additive constant \(c\) such that
\[
-\log \sigma(\beta\Delta/\tau)
=
w[-\log \sigma(\beta\Delta)] + c
\qquad \text{for all }\Delta.
\]
Therefore, if \(\tau(x,y_w,y_l)\) is not almost surely constant, the H-DPO per-comparison loss cannot be represented almost surely by score-independent positive reweighting of the homoscedastic DPO loss. This does not contradict Proposition~\ref{prop:dpo_special_case_sec3_refined}, which allows a rescaling of the global inverse-temperature parameter \(\beta\); here \(\beta\) is held fixed, and the question is whether the same loss profile can be reproduced solely by score-independent reweighting.

\emph{Part II: a nontrivially reweighted homoscedastic loss is not a logistic likelihood.}
We now show that for \(w\neq 1\), the profile \(w[-\log\sigma(\beta\Delta)]\) is not the negative log-likelihood of any one-dimensional logistic preference model in the score, i.e.\ of any model \(\sigma(a\Delta+d)\) with \(a>0\) and \(d\in\mathbb R\). Suppose for contradiction that
\begin{align}
-w\log\sigma(\beta\Delta)=-\log\sigma(a\Delta+d)
\qquad \text{for all }\Delta\in\mathbb R.
\end{align}
Equivalently,
\begin{align}
\sigma(\beta\Delta)^w=\sigma(a\Delta+d)
\qquad \text{for all }\Delta\in\mathbb R.
\end{align}
Taking logarithms and sending \(\Delta\to-\infty\), where \(\log\sigma(t)\sim t\), yields \(w\beta\Delta\sim a\Delta+d\), hence \(a=w\beta\) and \(d=0\). Sending \(\Delta\to+\infty\), where \(\log\sigma(t)\sim -e^{-t}\), gives asymptotically
\begin{align}
-w\,e^{-\beta\Delta}
\quad\text{and}\quad
-e^{-w\beta\Delta},
\end{align}
which can agree for all sufficiently large \(\Delta\) only if \(w=1\). Therefore no such \((a,d)\) exists when \(w\neq 1\). Hence a nontrivially reweighted homoscedastic loss is not the negative log-likelihood of any one-dimensional logistic preference model in the score.
\end{proof}

\section{What ``Locally Identifiable up to Global Scaling'' Means}
\label{app:sec4_identifiability}

This appendix clarifies the identifiability claim used in Section~\ref{sec:identifiability_refined}. Its purpose is interpretive rather than ambitious: we do not assert exact identifiability of the full neural H-DPO parameterization used in practice. Rather, the claim is a \emph{branch-level} one: within a restricted smooth heteroscedastic-logit family, binary preference data can locally identify the latent score--scale decomposition up to the unavoidable global scaling symmetry of the branch.

\subsection{Why a scaling quotient is necessary}

Under the heteroscedastic-logit branch, the conditional preference probability takes the form
\begin{align}
p_{\Delta,\tau}(Z)
=
\sigma\!\left(\beta\,\Delta(Z)/\tau(Z)\right),
\qquad \tau(Z)>0.
\label{eq:app_ident_prob}
\end{align}
For any constant \(c>0\), the pair \((\Delta,\tau)\) and the rescaled pair \((c\Delta,c\tau)\) induce the same conditional preference probabilities:
\begin{align}
\sigma\!\left(\beta\,\Delta(Z)/\tau(Z)\right)
=
\sigma\!\left(\beta\,c\Delta(Z)/(c\tau(Z))\right).
\end{align}
Thus the decomposition is never identifiable in an absolute sense. The natural object of identification is therefore not an individual pair \((\Delta,\tau)\), but its equivalence class under the global scaling relation
\begin{align}
(\Delta,\tau)\sim(c\Delta,c\tau),
\qquad c>0.
\label{eq:app_scaling_equiv}
\end{align}
This is the same global ambiguity already noted in Section~\ref{sec:population_misspec_refined}. The phrase ``up to global scaling'' means precisely that identifiability is understood only modulo the equivalence relation in Eq.~\eqref{eq:app_scaling_equiv}.

\subsection{Parametric setup and field-level representation}

Let \(\Delta_\theta(Z)\) and \(\tau_\phi(Z)>0\) be smooth parametric families indexed by \(\theta\in\Theta\subset\mathbb R^{d_\theta}\) and \(\phi\in\Phi\subset\mathbb R^{d_\phi}\). The induced heteroscedastic-logit model is
\begin{align}
p_{\theta,\phi}(Z)
=
\sigma\!\left(\eta_{\theta,\phi}(Z)\right),
\qquad
\eta_{\theta,\phi}(Z)
:=
\beta\,\Delta_\theta(Z)/\tau_\phi(Z).
\label{eq:app_eta_param}
\end{align}
Because the Bernoulli likelihood depends on \((\theta,\phi)\) only through the logit field \(\eta_{\theta,\phi}\), the identifiability question naturally separates into two parts:
\begin{enumerate}
    \item \textbf{structural identifiability:} whether two nearby parameter settings can induce the same heteroscedastic-logit field except for the trivial global scaling symmetry; and
    \item \textbf{local statistical visibility:} whether those quotient directions remain non-degenerate under the Bernoulli observation model.
\end{enumerate}
This separation is useful because the first concerns uniqueness of the latent decomposition modulo scaling, whereas the second concerns whether those locally distinct quotient directions remain visible to likelihood-based inference. The broader branch-level interpretation in the main text appeals to both.

\subsection{Local identifiability modulo global scaling}

We now state the structural local notion used in the main text.

\begin{definition}[Local identifiability up to global scaling]
\label{def:app_local_ident}
Fix \((\theta^\star,\phi^\star)\). A smooth heteroscedastic-logit family
\[
\bigl\{(\Delta_\theta,\tau_\phi):\theta\in\Theta,\ \phi\in\Phi\bigr\}
\]
is \emph{locally identifiable up to global scaling} at \((\theta^\star,\phi^\star)\) if there exists a neighborhood \(U\) of \((\theta^\star,\phi^\star)\) such that whenever \((\theta,\phi)\in U\) satisfies
\begin{align}
\eta_{\theta,\phi}(Z)=\eta_{\theta^\star,\phi^\star}(Z)
\qquad \text{a.s.},
\label{eq:app_local_ident_field}
\end{align}
the induced function pairs \((\Delta_\theta,\tau_\phi)\) and \((\Delta_{\theta^\star},\tau_{\phi^\star})\) belong to the same equivalence class under the global scaling relation in Eq.~\eqref{eq:app_scaling_equiv}. Equivalently, there exists \(c>0\) such that
\[
\Delta_\theta(Z)=c\,\Delta_{\theta^\star}(Z),
\qquad
\tau_\phi(Z)=c\,\tau_{\phi^\star}(Z)
\qquad \text{a.s.}
\]
\end{definition}

Definition~\ref{def:app_local_ident} is a local quotient notion. It does \emph{not} require global uniqueness over the entire parameter space, and it does \emph{not} claim that the raw parameters \((\theta,\phi)\) themselves are unique. It requires only that, near the truth, equality of the induced heteroscedastic-logit field forces equality of the latent decomposition modulo the unavoidable scaling symmetry.

\subsection{A sufficient template}

The following template makes precise the branch-level sufficient conditions invoked in Section~\ref{sec:identifiability_refined}. Consider a smooth heteroscedastic-logit family \((\Delta_\theta,\tau_\phi)\) with \(\tau_\phi(Z)>0\) a.s., and let \(\eta_{\theta,\phi}\) be defined as in Eq.~\eqref{eq:app_eta_param}. Suppose that, at \((\theta^\star,\phi^\star)\),
\begin{enumerate}
    \item after quotienting by the global scaling relation in Eq.~\eqref{eq:app_scaling_equiv}, the map \((\theta,\phi)\mapsto \eta_{\theta,\phi}\) is locally injective; and
    \item in a local chart of the quotient parameterization, the Bernoulli model induced by \(p_{\theta,\phi}(Z)=\sigma(\eta_{\theta,\phi}(Z))\) has non-singular Fisher information.
\end{enumerate}
Then condition~1 implies local identifiability up to global scaling in the sense of Definition~\ref{def:app_local_ident}, while condition~2 ensures that the corresponding quotient directions are locally non-degenerate for likelihood-based inference.

The first condition is the structural part of the quotient argument: if two nearby parameter settings induce the same field \(\eta_{\theta,\phi}\), then they must lie in the same quotient class. The second condition is a local statistical regularity condition. After fixing a local chart on the quotient, non-singular Fisher information rules out locally flat observational directions beyond the scaling symmetry already quotiented out.

This sufficient template should be read as a branch-level clarification, not as a theorem about arbitrary neural parameterizations. Its role is to formalize what the main text means by saying that the heteroscedastic branch is locally identifiable from binary preference data under structural restrictions.

\subsection{What is and is not being claimed}

To avoid over-interpretation, we summarize the scope of the identifiability claim.

\paragraph{What is being claimed.}
Within a restricted smooth heteroscedastic-logit family, if the score--scale parameterization is locally injective modulo the global scaling symmetry and the induced Bernoulli model is locally non-degenerate, then binary preference data support local recovery of the latent decomposition up to global scaling as a branch-level identifiability statement.

\paragraph{What is not being claimed.}
We do not claim:
\begin{enumerate}
    \item global identifiability over arbitrary score/scale function classes;
    \item exact identifiability of the full neural H-DPO parameterization used in experiments;
    \item identifiability without structural restrictions; or
    \item identifiability beyond the global scaling ambiguity inherent to the branch.
\end{enumerate}

These distinctions are important. Without structural restrictions, binary preference data identify only the ratio \(\Delta(Z)/\tau(Z)\), not its numerator and denominator separately. The point of the branch-level claim is that this confounding need not be fatal in principle: under suitable restrictions, the decomposition can be locally recovered modulo the one symmetry that cannot be removed.

\subsection{Relation to the worked example}

The sufficient template above is intentionally abstract. The next appendix instantiates it in a simple finite-dimensional family to show that the assumptions are not vacuous. The worked example is illustrative rather than exhaustive: its role is to make the quotient-by-scaling argument and the local injectivity condition concrete in a highly restricted family, not to establish local identifiability for general feature-dependent scale parameterizations or to characterize the full neural model used in practice.

\section{A Worked Example of Local Identifiability in a Genuinely Heteroscedastic Family}
\label{app:ident_example}

This appendix gives a simple finite-dimensional example illustrating the identifiability discussion of Appendix~\ref{app:sec4_identifiability}. Unlike a constant-scale sanity check, the example below is \emph{genuinely heteroscedastic}: the comparison scale varies with \(Z\). The goal remains modest. We do not attempt to characterize the full neural H-DPO parameterization used in practice, nor do we establish local identifiability for general feature-dependent scale families. Rather, we exhibit a highly restricted heteroscedastic family in which the score--scale decomposition is locally identifiable from the induced logit field. This shows that the branch-level identifiability claim in Section~\ref{sec:identifiability_refined} is non-vacuous even when the scale is comparison-dependent.

\subsection{A minimal heteroscedastic family}

Let \(h(Z)\in\mathbb R\) be a fixed measurable scalar feature. Consider the family
\begin{align}
\Delta_a(Z) &= a\,h(Z),
\label{eq:app_hex_delta}\\
\tau_b(Z) &= \exp\!\bigl(b\,h(Z)\bigr),
\label{eq:app_hex_tau}
\end{align}
where \(a\in\mathbb R\setminus\{0\}\) and \(b\in\mathbb R\). The induced heteroscedastic-logit field is
\begin{align}
\eta_{a,b}(Z)
=
\beta\,\frac{\Delta_a(Z)}{\tau_b(Z)}
=
\beta\,a\,h(Z)\exp\!\bigl(-b\,h(Z)\bigr).
\label{eq:app_hex_eta}
\end{align}
Whenever \(b\neq 0\) and \(h(Z)\) is nonconstant, the scale \(\tau_b(Z)\) varies with \(Z\), so this is a genuinely comparison-dependent scale family.

The branch-level global scaling symmetry acts on function pairs as
\[
(\Delta,\tau)\sim(c\Delta,c\tau),
\qquad c>0.
\]
In the present family, however, this symmetry is fixed by construction: multiplying \(\tau_b(Z)=\exp(bh(Z))\) by a non-unit constant generally takes it outside the family. Thus the family is normalized strongly enough that exact local identifiability is possible. Since exact identifiability is stronger than quotient identifiability, it will in particular imply local identifiability up to global scaling in the sense of Definition~\ref{def:app_local_ident}.

\subsection{A regularity condition}

We work around a reference point \((a^\star,b^\star)\) under the following mild non-degeneracy condition.

\begin{assumption}[Regularity of the worked heteroscedastic family]
\label{ass:app_hetero_regular}
The essential range of \(h(Z)\) contains at least two distinct nonzero points.
\end{assumption}

This assumption has two roles. First, the presence of at least two distinct nonzero values of \(h(Z)\) allows the scale parameter \(b\) to be distinguished from the score amplitude \(a\) on the set \(\{h(Z)\neq 0\}\), where the identification argument operates. Second, requiring these values to be nonzero rules out the trivial zero-field case.

\subsection{Structural identifiability of the decomposition}

We first verify the structural part of the branch-level template.

\begin{lemma}[Local injectivity of the heteroscedastic decomposition]
\label{lem:app_hetero_injective}
Under Assumption~\ref{ass:app_hetero_regular}, suppose \((a,b)\) and \((a',b')\) are sufficiently close to \((a^\star,b^\star)\) and satisfy
\begin{align}
\eta_{a,b}(Z)=\eta_{a',b'}(Z)
\qquad \text{a.s.}
\label{eq:app_hetero_same_eta}
\end{align}
Then \(a=a'\) and \(b=b'\). In particular, the family is locally identifiable, hence locally identifiable up to global scaling.
\end{lemma}

\begin{proof}
Using Eq.~\eqref{eq:app_hex_eta}, Eq.~\eqref{eq:app_hetero_same_eta} means
\begin{align}
a\,h(Z)\exp\!\bigl(-b\,h(Z)\bigr)
=
a'\,h(Z)\exp\!\bigl(-b'\,h(Z)\bigr)
\qquad \text{a.s.}
\label{eq:app_hetero_equal_fields}
\end{align}
On the set \(\{Z:h(Z)\neq 0\}\), division by \(h(Z)\) is valid, yielding
\begin{align}
a\,\exp\!\bigl(-b\,h(Z)\bigr)
=
a'\,\exp\!\bigl(-b'\,h(Z)\bigr)
\qquad \text{a.s. on } \{h(Z)\neq 0\}.
\end{align}
Rearranging gives
\begin{align}
\frac{a}{a'}
=
\exp\!\bigl((b-b')\,h(Z)\bigr)
\qquad \text{a.s. on } \{h(Z)\neq 0\}.
\label{eq:app_hetero_ratio}
\end{align}
The left-hand side is constant in \(Z\). If \(b\neq b'\), then the right-hand side is a nonconstant function of \(h(Z)\). By Assumption~\ref{ass:app_hetero_regular}, the essential range of \(h(Z)\) contains at least two distinct nonzero points, so \(h(Z)\) takes at least two distinct values on \(\{h(Z)\neq 0\}\) and this is impossible. Hence \(b=b'\). Substituting back into Eq.~\eqref{eq:app_hetero_ratio} gives \(a/a'=1\), so \(a=a'\).
\end{proof}

Lemma~\ref{lem:app_hetero_injective} shows that, in this restricted heteroscedastic family, equality of the induced logit field forces equality of the latent score--scale decomposition itself. Since exact local identifiability is stronger than quotient identifiability, the family is also locally identifiable up to global scaling in the sense of Definition~\ref{def:app_local_ident}.

\subsection{Local statistical non-degeneracy}

We next verify that the locally distinct directions remain visible through the Bernoulli observation model. Let
\[
p_{a,b}(Z)=\sigma(\eta_{a,b}(Z)),
\qquad
\eta_{a,b}(Z)=\beta\,a\,h(Z)\exp\!\bigl(-b\,h(Z)\bigr),
\]
and let \(Y\mid Z\sim \mathrm{Bernoulli}(p_{a,b}(Z))\). The conditional log-likelihood is
\[
\ell(a,b;Y,Z)
=
Y\log p_{a,b}(Z)+(1-Y)\log(1-p_{a,b}(Z)).
\]
Its score is
\begin{align}
\nabla_{(a,b)}\ell(a,b;Y,Z)
=
\bigl(Y-p_{a,b}(Z)\bigr)\,\nabla_{(a,b)}\eta_{a,b}(Z),
\end{align}
with
\begin{align}
\frac{\partial \eta_{a,b}(Z)}{\partial a}
&=
\beta\,h(Z)\exp\!\bigl(-b\,h(Z)\bigr),
\\
\frac{\partial \eta_{a,b}(Z)}{\partial b}
&=
-\beta\,a\,h(Z)^2\exp\!\bigl(-b\,h(Z)\bigr).
\end{align}
Therefore the Fisher information matrix is
\begin{align}
I(a,b)
=
\mathbb E\!\left[
p_{a,b}(Z)\bigl(1-p_{a,b}(Z)\bigr)\,
\nabla\eta_{a,b}(Z)\nabla\eta_{a,b}(Z)^\top
\right].
\label{eq:app_hetero_fisher}
\end{align}

\begin{lemma}[Local Fisher non-degeneracy]
\label{lem:app_hetero_fisher}
Under Assumption~\ref{ass:app_hetero_regular}, at any point \((a,b)\) with \(a\neq 0\), the Fisher information matrix \(I(a,b)\) is positive definite.
\end{lemma}

\begin{proof}
For any nonzero vector \(v=(v_1,v_2)^\top\in\mathbb R^2\),
\begin{align}
v^\top I(a,b)v
&=
\mathbb E\!\left[
p_{a,b}(Z)\bigl(1-p_{a,b}(Z)\bigr)\,
\bigl(v^\top \nabla\eta_{a,b}(Z)\bigr)^2
\right].
\label{eq:app_hetero_quad}
\end{align}
Because \(p_{a,b}(Z)\in(0,1)\) under the logistic model, the weight
\(
p_{a,b}(Z)(1-p_{a,b}(Z))
\)
is strictly positive almost surely. Thus \(v^\top I(a,b)v=0\) can hold only if
\[
v^\top \nabla\eta_{a,b}(Z)=0
\qquad \text{a.s.}
\]
Using the derivatives above,
\begin{align}
v^\top \nabla\eta_{a,b}(Z)
&=
\beta\,\exp\!\bigl(-b\,h(Z)\bigr)
\Bigl(
v_1 h(Z)-a v_2 h(Z)^2
\Bigr).
\end{align}
Since \(\beta>0\) and \(\exp(-b\,h(Z))>0\), this implies
\[
h(Z)\bigl(v_1-a v_2 h(Z)\bigr)=0
\qquad \text{a.s.}
\]
On the set \(\{Z:h(Z)\neq 0\}\), we therefore have
\[
v_1-a v_2 h(Z)=0
\qquad \text{a.s.}
\]
If \(v_2\neq 0\), then \(h(Z)=v_1/(a v_2)\) almost surely on \(\{h(Z)\neq 0\}\), contradicting Assumption~\ref{ass:app_hetero_regular}. Hence \(v_2=0\). Then \(v_1 h(Z)=0\) almost surely, and since \(h(Z)\neq 0\) on a set of positive probability by Assumption~\ref{ass:app_hetero_regular}, it follows that \(v_1=0\). Therefore \(v=0\), proving that \(I(a,b)\) is positive definite.
\end{proof}

\subsection{Conclusion for the worked example}

We can now summarize the role of this example.

\begin{corollary}[Local identifiability of the worked heteroscedastic family]
\label{cor:app_hetero_ident}
Under Assumption~\ref{ass:app_hetero_regular}, the family in Eqs.~\eqref{eq:app_hex_delta}--\eqref{eq:app_hex_tau} is locally identifiable up to global scaling in the sense of Definition~\ref{def:app_local_ident}. Moreover, at any point \((a,b)\) with \(a\neq 0\), the induced Bernoulli model is locally non-degenerate for likelihood-based inference.
\end{corollary}

\begin{proof}
Lemma~\ref{lem:app_hetero_injective} gives local identifiability of the decomposition, which is stronger than local identifiability up to global scaling. Lemma~\ref{lem:app_hetero_fisher} gives local Fisher non-degeneracy.
\end{proof}

Corollary~\ref{cor:app_hetero_ident} should be read only as an illustrative existence result. It does not claim that the full neural H-DPO implementation is exactly identifiable, nor that arbitrary feature-dependent scale families are locally identifiable from binary preference data without additional structural restrictions. Its role is simply to show that the branch-level identifiability conditions invoked in the main text are realized by a concrete \emph{genuinely heteroscedastic} restricted family, so that the local identifiability claim is not merely heuristic.

\begin{remark}[An operable design principle for the scale feature]
\label{rem:diagonal_principle}
The worked example isolates what makes the score--scale split identifiable: the scale must be driven by a comparison feature \(h(Z)\) that genuinely varies across pairs (Assumption~\ref{ass:app_hetero_regular}), so that the score amplitude \(a\) and the log-scale slope \(b\) leave distinct, non-degenerate imprints on the field \(\eta_{a,b}(Z)=\beta\,a\,h(Z)\exp(-b\,h(Z))\). A natural heuristic way to obtain such a feature is to use a response-symmetric quantity that is constant when the two responses receive equal score, for instance an absolute-difference or distance-type feature comparing the two response representations; such features vary with comparison difficulty while remaining invariant to swapping \(y_w\) and \(y_l\), which is consistent with the permutation-invariant scale-head design used in the experiments (Appendix~\ref{app:hdpo_impl}). We stress the scope of this principle: it is a design guideline distilled from a restricted single-feature family, not a verification that the full neural head, whose feature span is richer than the \(h\) analyzed here, satisfies the corresponding non-degeneracy conditions; establishing those for the deployed head remains open.
\end{remark}

\section{Implementation Details for H-DPO}
\label{app:hdpo_impl}

This appendix gives the concrete implementation used for H-DPO in the experiments. The theoretical results in the main text concern the heteroscedastic-logit branch as a model class rather than any particular neural parameterization. The implementation below should therefore be read as a practical instantiation of that branch, designed to preserve the key modeling constraint of the method: the comparison-specific scale enters \emph{inside} the preference logit as a divisor rather than appearing only as a loss weight or an additive correction. In particular, neither the specific feature design nor the minibatch-centering trick below is part of the identifiability claim in the main text.

\subsection{Overview}

Given a comparison pair \(z_i=(x_i,y_w^i,y_l^i)\), H-DPO predicts a positive comparison-specific scale \(\tau_i\) and uses it in the conditional preference model
\begin{align}
P(y_w^i \succ y_l^i \mid x_i)
=
\sigma\!\left(
\beta\,\frac{\Delta_\pi(x_i,y_w^i,y_l^i)}{\tau_i}
\right),
\end{align}
where \(\Delta_\pi\) is the standard DPO log-ratio score and \(\beta\) is fixed to the same global inverse temperature used by the DPO baseline. The scale \(\tau_i\) is produced by a lightweight \emph{symmetric ambiguity head} that reads pooled prompt/response representations from the policy model.

The implementation is designed to satisfy three constraints:
\begin{enumerate}
    \item \textbf{positivity:} \(\tau_i>0\) for every pair;
    \item \textbf{symmetry:} swapping the two responses should not change the predicted scale;
    \item \textbf{separation from the score channel:} the scale head should model comparison ambiguity rather than preference direction.
\end{enumerate}

\subsection{Scale-head parameterization}

Let \(h_w\in\mathbb R^H\) and \(h_l\in\mathbb R^H\) denote pooled completion representations for the two responses in an observed pair, where the subscripts follow the chosen/rejected notation of the training data, and let \(h_x\in\mathbb R^H\) denote a pooled prompt representation. Although the raw pair is presented in chosen/rejected order, the scale head receives only permutation-invariant transforms of \((h_w,h_l)\) and sign-invariant scalar cues, so its output is unchanged under swapping the two responses.

The scale head takes a pair feature vector \(\varphi(z_i)\in\mathbb R^{4H+7}\) as input and outputs a scalar local log-scale:
\begin{align}
s_\phi(z_i)
=
\mathrm{MLP}_\phi\!\bigl(\varphi(z_i)\bigr),
\end{align}
where \(\mathrm{MLP}_\phi\) is a two-layer network
\[
\mathbb R^{4H+7}
\;\to\;
\mathbb R^{H}
\;\to\;
\mathbb R
\]
with a ReLU hidden nonlinearity.

The final scale is parameterized on the log scale as
\begin{align}
\log \tau_i
=
b_\phi + \tilde s_\phi(z_i),
\qquad
\tau_i
=
\exp\!\bigl(b_\phi+\tilde s_\phi(z_i)\bigr),
\label{eq:app_impl_tau}
\end{align}
where \(b_\phi\in\mathbb R\) is a learnable global log-scale parameter and \(\tilde s_\phi(z_i)\) is the centered local log-scale
\begin{align}
\tilde s_\phi(z_i)
=
s_\phi(z_i)-\operatorname{sg}\!\left(\frac{1}{B}\sum_{j=1}^{B}s_\phi(z_j)\right).
\label{eq:app_impl_center}
\end{align}
Here \(B\) is the minibatch size and \(\operatorname{sg}(\cdot)\) denotes stop-gradient.

The purpose of Eq.~\eqref{eq:app_impl_center} is to stabilize the decomposition between global and local scale. Since only the ratio \(\beta\,\Delta/\tau\) is identified, a global multiplicative change in \(\tau\) can be absorbed into the global normalization. In practice, we therefore fix \(\beta\) to the standard DPO value and let \(b_\phi\) absorb the global scale, while \(\tilde s_\phi\) captures only relative pairwise variation. This centering is purely an optimization device and is not part of the branch-level model definition.

\subsection{Symmetric pair features}

The feature map \(\varphi(z_i)\) is constructed to be permutation-invariant with respect to the two responses, so that the scale head models comparison ambiguity rather than directional preference. It consists of a \(4H\)-dimensional semantic backbone together with seven scalar ambiguity cues.

\paragraph{Semantic geometry backbone.}
The \(4H\)-dimensional backbone is
\begin{align}
\bigl[
h_x,\;
h_w+h_l,\;
|h_w-h_l|,\;
h_w\odot h_l
\bigr],
\end{align}
where \(h_x\) is the pooled prompt representation, \(h_w+h_l\) is the response-pair sum, \(|h_w-h_l|\) is the elementwise absolute difference, and \(h_w\odot h_l\) is the elementwise product. All four blocks are symmetric under swapping \(y_w\) and \(y_l\).

\paragraph{Scalar ambiguity cues.}
In addition to the semantic backbone, we include seven scalar features:
\begin{enumerate}
    \item cosine similarity between the two response representations;
    \item absolute frozen-reference log-probability margin;
    \item frozen-reference binary ambiguity proxy \(4p_{\mathrm{ref}}(1-p_{\mathrm{ref}})\), where \(p_{\mathrm{ref}}=\sigma(r_{\mathrm{ref}})\) and \(r_{\mathrm{ref}}\) is the frozen-reference log-probability gap between the two responses;
    \item absolute gap in prompt--response cosine similarity;
    \item absolute gap in prompt--response Euclidean distance;
    \item prompt-anchored relative separation of the two responses;
    \item normalized response-pair discriminability.
\end{enumerate}
The last two are normalized geometric cues derived from the pooled representations and are included only as auxiliary ambiguity signals.

The frozen-reference cues enter only through sign-invariant transforms, such as absolute margins and ambiguity proxies. They therefore do not provide chosen-versus-rejected directional information to the scale head and do not alter the DPO score channel itself.

\paragraph{Pooling.}
Completion and prompt representations are obtained by masked mean pooling over the final hidden states of the policy model. Completion pooling averages over answer tokens, while prompt pooling averages over the complementary prompt-token positions.

\paragraph{Optional feature normalization.}
The implementation supports optional per-block normalization of the \(4H\)-dimensional semantic backbone before it is passed to the scale head. In the main experiments this normalization is disabled by default. When enabled, each \(H\)-dimensional block is normalized separately so that the scale head is less sensitive to base-model-specific representation magnitude.

\subsection{Initialization and trainability}

The scale head is attached to the policy model before trainer initialization so that its parameters are included in optimization. The final linear layer of the head is initialized to zero, and the global log-scale parameter \(b_\phi\) is initialized at zero. This makes the initial scale exactly constant and equal to one across pairs, so training starts at the homoscedastic DPO baseline.

In implementations that wrap the base model with parameter-efficient fine-tuning modules, the custom H-DPO parameters must remain trainable after wrapping so that the heteroscedastic branch stays active. The real-world experiments in this paper use full-parameter fine-tuning, so no additional PEFT-specific handling is required there.

\subsection{Training objective}

For a minibatch \(\mathcal B\) of size \(B\), the implemented training objective is
\begin{align}
\mathcal L_{\mathrm{train}}^{(\mathcal B)}(\pi,\phi)
=
\frac{1}{B}\sum_{i\in\mathcal B}
\left[
-\log
\sigma\!\left(
\beta\,\frac{\Delta_\pi(x_i,y_w^i,y_l^i)}{\tau_i}
\right)
\right]
+
\lambda_\tau \frac{1}{B}\sum_{i\in\mathcal B}\tilde s_\phi(z_i)^2,
\label{eq:app_impl_train}
\end{align}
where \(\tau_i\) is given by Eq.~\eqref{eq:app_impl_tau}. The regularization term penalizes the centered local log-scale rather than the global log-scale. Its role is not to impose the theory, but to stabilize optimization by discouraging unnecessarily large pair-specific deviations from the homoscedastic baseline.

In the implementation, \(\lambda_\tau\) is set to a small positive constant. The regularizer is applied only to the minibatch-centered local component \(\tilde s_\phi\), so the global scale remains free to absorb the overall normalization.

\subsection{Inside-logit scale correction versus loss reweighting}

A central implementation point is that H-DPO modifies the \emph{preference logit} rather than only the empirical loss weight. Concretely, the pair-specific scale is applied as
\[
\beta\,\Delta_\pi(z_i)/\tau_i
\]
inside the sigmoid. This is the mechanism corresponding to the error-layer interpretation in the main text.

For comparison, the loss-layer control used in the weighted-DPO ablation keeps the same DPO logit \(\beta\,\Delta_\pi(z_i)\) and instead multiplies the per-pair loss by a learned weight. The two mechanisms share the same broad pair-adaptive flavor, but they are not equivalent: the former changes the modeled conditional preference probability, whereas the latter changes only the optimization weighting.

\subsection{Ablation-specific implementation variants}

Several ablations reuse the same feature pipeline while changing how the head output is used.

\paragraph{No-\(\tau\)-branch additive control.}
In the additive-head ablation, the head output is injected additively into the preference logit while \(\tau\) is pinned to one. This preserves the extra head and its capacity but removes the inside-logit division structure that defines H-DPO.

\paragraph{Loss-weight control.}
In the weighted-DPO control, a separate head with the same input dimensionality and architecture predicts a per-pair loss weight. The weight is squashed to \((0,1)\) by a sigmoid and then normalized to have batch mean one. This keeps the overall loss scale comparable to DPO while allowing only relative reweighting across pairs.

\paragraph{Feature masking ablations.}
The feature-mask ablations keep the full \(4H+7\) input dimensionality but zero out selected feature blocks before the head. This preserves parameter count and isolates the contribution of different feature groups without changing the head architecture.

\subsection{RewardBench scoring}

For RewardBench v1 and v2, responses are scored using the standard DPO implicit reward
\begin{align}
\hat r(x,y)
=
\beta \sum_t
\log
\frac{\pi_\theta(y_t\mid x,y_{<t})}
{\pi_{\mathrm{ref}}(y_t\mid x,y_{<t})},
\end{align}
summed over answer tokens. A comparison is counted as correct when the chosen response receives a larger implicit reward than the rejected response. This scoring rule is applied identically to all log-ratio-based methods, including H-DPO; SimPO is the sole exception and is scored by its reference-free per-token convention (see Appendix~\ref{app:full_results}).

We use the standard implicit reward for comparability across methods and because RewardBench evaluates response ranking under a single-response scoring rule. By contrast, the learned scale in H-DPO is comparison-specific and defined on response pairs rather than on individual responses. Using \(\tau_\phi\) directly at evaluation would therefore require a pairwise scoring rule rather than the standard single-response implicit reward protocol.

\section{Synthetic Experiment Details}
\label{app:synthetic}

This appendix gives the full protocol for the synthetic study summarized in Section~\ref{sec:synthetic}. The purpose of the synthetic experiment is to test the branch-level predictions of Section~\ref{sec:theory} in a setting where the latent utility gap \(\Delta^\star\), the comparison-specific scale \(\tau^\star\), and the true conditional preference probability \(p^\star\) are all known. Real preference benchmarks cannot provide this information, so they cannot directly distinguish recovery of the true utility-gap object from recovery of the distorted surrogate \(\Delta^\star/\tau^\star\).

\subsection{Data-generating process}

For each comparison \(i\), we independently draw two feature blocks
\[
z_i^\Delta,\; z_i^\tau \sim \mathcal N(0,I_8),
\]
and define
\begin{align}
\Delta_i^\star &= {w_\Delta^\star}^\top z_i^\Delta,\\
\tau_i^\star &= \exp\!\bigl(\alpha\,{w_\tau^\star}^\top z_i^\tau\bigr),
\end{align}
where \(w_\Delta^\star\) and \(w_\tau^\star\) are independent unit-norm direction vectors sampled once per seed. The observed binary label is then generated as
\begin{align}
r_i \sim \mathrm{Bernoulli}(p_i^\star),
\qquad
p_i^\star=\sigma\!\left(\beta\,\Delta_i^\star/\tau_i^\star\right),
\qquad
\beta=1.
\end{align}

The model input is the concatenated feature vector
\[
z_i=[z_i^\Delta;z_i^\tau]\in\mathbb R^{16}.
\]
Thus all methods receive the same information. Any failure of homoscedastic DPO to recover \(\Delta^\star\) is therefore due to model misspecification rather than missing covariates.

We sweep the heterogeneity strength over
\[
\alpha\in\{0,0.25,0.5,0.75,1.0\},
\]
where \(\alpha=0\) is the homoscedastic degenerate case and larger \(\alpha\) induces larger variance in \(\log\tau_i^\star\). For each \(\alpha\), we generate \(50{,}000\) training pairs, \(10{,}000\) validation pairs, and \(10{,}000\) test pairs, and repeat the experiment over five random seeds.

\subsection{Models and training configuration}

We compare three methods:
\begin{enumerate}
    \item \textbf{DPO}: a homoscedastic score model implemented by the shared score network;
    \item \textbf{H-DPO}: the same score network augmented with a heteroscedastic scale head;
    \item \textbf{W-DPO}: an oracle weighted-DPO control that uses the true \(1/\tau_i^\star\) only as a per-pair loss weight while keeping the comparison channel homoscedastic.
\end{enumerate}

All three methods use the same score network: a three-layer MLP with hidden size \(128\) and ReLU activations. H-DPO uses an additional scale head of the same architecture. The final linear layer of the H-DPO scale head is zero-initialized, and the global log-scale is initialized at zero. Consequently, the initial local log-scale is zero and the initial scale is \(\tau_i=1\) for all pairs, so H-DPO starts from the homoscedastic DPO baseline.

All methods are trained with Adam using learning rate \(10^{-3}\), batch size \(256\), cosine decay, gradient clipping at global norm \(1.0\), and early stopping on validation NLL with patience \(10\). The global inverse temperature is fixed to \(\beta=1\) for all methods.

The only additional H-DPO hyperparameter is the scale regularization coefficient \(\lambda_\tau\). To avoid per-condition tuning, we select a single global value once using validation NLL averaged over the moderate heterogeneity settings \(\alpha\in\{0.25,0.5,0.75\}\), and then keep it fixed for the full sweep. The selected value is
\[
\lambda_\tau = 10^{-3}.
\]

For W-DPO, the oracle weight is
\[
w_i \propto 1/\tau_i^\star,
\]
normalized to have mean one within the training set so that weighting changes only the relative contribution of pairs rather than the overall loss scale. This choice mirrors the inside-logit divisor as closely as a loss-layer control can, while remaining a purely loss-layer intervention.

\subsection{Metrics}

Each reported metric corresponds directly to a theoretical quantity from Section~\ref{sec:theory}.

\paragraph{Utility-gap recovery.}
We measure recovery of the true latent utility gap by
\[
\rho_\Delta
=
\mathrm{Corr}\!\bigl(\hat\Delta_i,\Delta_i^\star\bigr),
\]
where \(\hat\Delta_i\) is the learned score output of the model and \(\mathrm{Corr}\) denotes Pearson correlation. Pearson correlation is used here as a scale-free recovery metric: it is invariant to global rescaling, matching the branch-level scaling ambiguity under which the score is identified.

\paragraph{Distorted-target alignment.}
To test Corollary~\ref{cor:distorted_clean}, we also compute
\[
\rho_{\Delta/\tau}
=
\mathrm{Corr}\!\bigl(\hat\Delta_i,\Delta_i^\star/\tau_i^\star\bigr).
\]
The signed distortion diagnostic is then
\[
G_{\mathrm{dist}}
=
\rho_{\Delta/\tau}-\rho_\Delta.
\]
Positive values indicate stronger alignment with the distorted surrogate \(\Delta^\star/\tau^\star\) than with the true utility gap \(\Delta^\star\).

\paragraph{Test negative log-likelihood.}
We report test NLL to verify that differences in \(\rho_\Delta\) are not simply due to one method fitting the observed labels better than another.

\paragraph{Scale recovery.}
For H-DPO, we additionally report
\[
\rho_{\log\tau}
=
\mathrm{Corr}\!\bigl(\log \hat\tau_i - \overline{\log \hat\tau},\;
\log \tau_i^\star - \overline{\log \tau^\star}\bigr),
\]
where centering removes the global multiplicative ambiguity and isolates recovery of the comparison-specific scale structure. When \(\tau_i^\star\) is constant (here \(\alpha=0\)), this correlation is undefined; in Table~\ref{tab:synthetic_sweep} it is reported as \(0.000\) by convention.

\subsection{Interpretation of the synthetic controls}

The synthetic experiment is designed so that each method differs only in specification, not in observed information. DPO and H-DPO receive the same input features, and W-DPO is given the strongest possible loss-layer control by using the true \(1/\tau_i^\star\) as its weight. The role of W-DPO is therefore diagnostic: if oracle reweighting still tracks DPO rather than H-DPO, then the difference between H-DPO and DPO cannot be attributed merely to pair-adaptive weighting.

The synthetic results in Table~\ref{tab:synthetic_sweep} support exactly this interpretation. As \(\alpha\) increases, DPO increasingly aligns with the distorted target \(\Delta^\star/\tau^\star\), while H-DPO maintains substantially higher alignment with the true utility gap \(\Delta^\star\). At the same time, test NLL remains nearly identical across methods, showing that the main difference is not label fit but which latent quantity is recovered.

The synthetic setup also helps rule out a pure capacity explanation. Although H-DPO has an additional scale head, DPO already matches H-DPO closely in test NLL. The advantage of H-DPO is therefore not that it predicts the binary labels much better, but that it allocates variation between score and scale in a way that matches the data-generating branch.

\subsection{Reproducibility}

The full synthetic sweep is reproduced by running the released synthetic experiment code with the fixed seed set \(\{0,1,2,3,4\}\) and the five heterogeneity settings \(\alpha\in\{0,0.25,0.5,0.75,1.0\}\). The released code also contains the global selection routine for \(\lambda_\tau\) described above, and all reported numbers are aggregated over the fixed five-seed protocol.

\subsection{Paired seed-level robustness of the distortion signature}
\label{app:seed_paired}

Table~\ref{tab:synthetic_sweep} aggregates the synthetic sweep as a mean over the five seeds. Because the same five seeds are run for every method at every heterogeneity level, the H-DPO-versus-DPO comparison is \emph{paired within seed}, so we can also ask how stable the recovered-quantity gap is across independent training runs rather than only across evaluation resamples. Table~\ref{tab:seed_paired} reports this paired view. For each \(\alpha\) and seed we compute the alignment advantage \(\Delta\rho_\Delta=\rho_\Delta^{\text{H-DPO}}-\rho_\Delta^{\text{DPO}}\), the per-seed margin by which the H-DPO score stays closer to the true utility gap \(\Delta^\star\) than the DPO score does, together with the distortion gap \(G_{\mathrm{dist}}\) of each method.

At \(\alpha=0\) the generative model is homoscedastic and the two methods coincide, as the theory requires: \(\Delta\rho_\Delta=-0.0008\pm0.0014\), positive in only \(2/5\) seeds, paired \(t=-1.24\) on four degrees of freedom (not significant). For every \(\alpha>0\), the advantage is positive in all five seeds (\(5/5\)). The paired \(t\) statistics are uniformly large (\(t\ge14\)), and the exact one-sided sign test at \(5/5\) gives \(p=0.03125\). Given the small number of seeds, we report these tests only as descriptive summaries of run-level consistency. The advantage grows monotonically with heterogeneity, from \(+0.0145\pm0.0023\) at \(\alpha=0.25\) to \(+0.1704\pm0.0136\) at \(\alpha=1.0\). The distortion gap behaves dually. Once \(\alpha\ge0.5\), DPO's \(G_{\mathrm{dist}}\) is positive in every seed (drift toward \(\Delta^\star/\tau^\star\)) while H-DPO's is negative in every seed (retention of the \(\Delta^\star\) side), so the qualitative signature is not carried by a single favorable run.

\begin{table*}[t]
\centering
\footnotesize
\setlength{\tabcolsep}{5pt}
\caption{Paired seed-level robustness of the synthetic distortion signature (\(n=5\) seeds, \(\{0,1,2,3,4\}\)). \(\Delta\rho_\Delta=\rho_\Delta^{\text{H-DPO}}-\rho_\Delta^{\text{DPO}}\) is the per-seed alignment advantage toward the true utility gap \(\Delta^\star\); ``pos.'' counts seeds with \(\Delta\rho_\Delta>0\); \(t\) is the paired \(t\) statistic on four degrees of freedom. \(G_{\mathrm{dist}}\) is each method's signed distortion gap: positive drifts toward \(\Delta^\star/\tau^\star\), negative stays on the \(\Delta^\star\) side. Entries are mean\(\pm\)sd over seeds.}
\label{tab:seed_paired}
\renewcommand{\arraystretch}{1.05}
\begin{tabular}{lccccc}
\toprule
\(\alpha\) & \(\Delta\rho_\Delta\) & pos. & paired \(t\) & DPO \(G_{\mathrm{dist}}\) & H-DPO \(G_{\mathrm{dist}}\) \\
\midrule
0.00 & \(-0.0008\pm0.0014\) & 2/5 & \(-1.24\) & \(+0.0000\pm0.0000\) & \(+0.0000\pm0.0000\) \\
0.25 & \(+0.0145\pm0.0023\) & 5/5 & \(+14.00\) & \(+0.0214\pm0.0022\) & \(-0.0031\pm0.0040\) \\
0.50 & \(+0.0643\pm0.0075\) & 5/5 & \(+19.10\) & \(+0.0706\pm0.0101\) & \(-0.0378\pm0.0083\) \\
0.75 & \(+0.1149\pm0.0121\) & 5/5 & \(+21.31\) & \(+0.1078\pm0.0178\) & \(-0.0935\pm0.0281\) \\
1.00 & \(+0.1704\pm0.0136\) & 5/5 & \(+28.10\) & \(+0.1073\pm0.0343\) & \(-0.2045\pm0.0446\) \\
\bottomrule
\end{tabular}
\end{table*}

\paragraph{Scope.}
This paired analysis establishes \emph{training-run} robustness for the synthetic branch, where five independent runs per setting are available. For the real-world models, Gemma-2-9B-it and Mistral-7B-Instruct-v0.3 are trained with a single seed per base, while Llama-3.1-8B-Instruct is trained with three seeds (42/43/44; Appendix~\ref{app:seed_stability}).

What the real-world experiments provide is \emph{cross-base} replication of the same preference-discrimination direction, supplemented for Llama-3.1-8B-Instruct by direct \emph{cross-seed} replication (Appendix~\ref{app:seed_stability}). Across the three base-model families, all six RewardBench contrasts in Table~\ref{tab:paired_hdpo_dpo} favor H-DPO (from \(+0.05\) to \(+1.78\) percentage points), four of the six are significant under the paired bootstrap, and the two Mistral-7B contrasts fall inside a \(\pm1\)-point band around zero, which we use only as a descriptive margin rather than as a formal equivalence test. On Mistral-7B-Instruct-v0.3 the benefit is benchmark-dependent --- significant on AlpacaEval~2.0 (Table~\ref{tab:paired_hdpo_dpo}) but absent on RewardBench --- and whether this reflects a flatter learned scale on this base, which by Proposition~\ref{prop:dpo_special_case_sec3_refined} would make H-DPO behave closer to homoscedastic DPO, is an open question that a cross-backbone analysis of learned-scale dynamics would address. Cross-base consistency and cross-seed consistency are distinct forms of evidence; the real-world rows provide cross-base replication for all three bases and cross-seed replication for Llama-3.1-8B-Instruct.

\subsection{Additional synthetic visualization}

\begin{figure}[t]
\centering
\includegraphics[width=\linewidth]{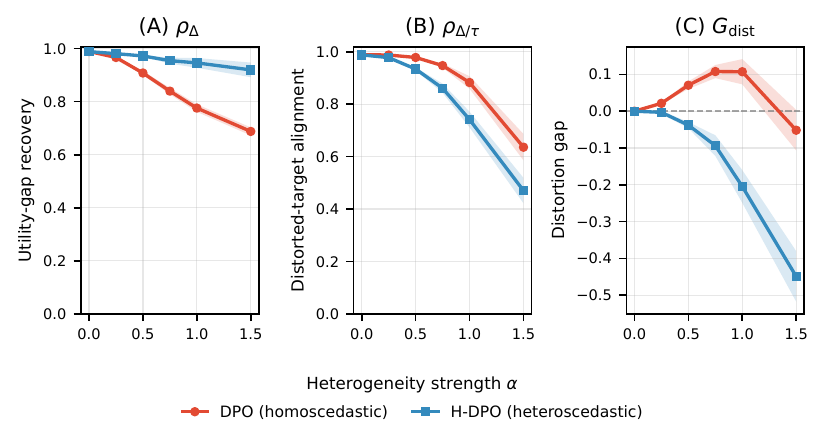}
\caption{Synthetic verification of the semantic misspecification prediction. As heterogeneity increases, DPO aligns increasingly with the distorted target \(\Delta^\star/\tau^\star\), whereas H-DPO maintains substantially stronger alignment with the true utility gap \(\Delta^\star\). Shaded regions denote \(\pm 1\) standard deviation over five seeds.}
\label{fig:synthetic_distortion_appendix}
\end{figure}

Figure~\ref{fig:synthetic_distortion_appendix} provides a compact visualization of this pattern.

\subsection{Ranking invariance versus magnitude-sensitive selection}
\label{app:ranking_bon}

Pairwise preference discrimination, including RewardBench, consumes only the \emph{sign} of the score difference within each comparison. Best-of-N selection across comparisons and cross-prompt aggregation instead consume score \emph{magnitudes}. The population theory separates these two channels: because \(\tau^\star>0\), the distorted target \(\Delta^\star/\tau^\star\) is sign-identical to \(\Delta^\star\) pair-wise, so population pairwise ranking accuracy is unchanged by the distortion, whereas magnitudes are not. Pairwise discrimination therefore cannot by itself attest to semantic recovery; magnitude-sensitive tasks can.

We test this separation on the synthetic branch. For each \((\alpha,\text{seed})\) and method we compute, on the test set, the pairwise ranking accuracy (fraction of pairs with \(|\Delta^\star|\ge\varepsilon\) on which \(\operatorname{sign}(\hat\Delta)=\operatorname{sign}(\Delta^\star)\)) and the rank AUC (Mann-Whitney) for the class \(\Delta^\star>0\). For magnitude sensitivity we draw \(4{,}000\) groups of \(N\in\{4,8,16\}\) test comparisons per \((\alpha,\text{seed})\) under a fixed seed, select the member with the largest predicted score, and record the selection accuracy (agreement with the largest true gap) and the regret \(\mathbb{E}[\max\Delta^\star-\Delta^\star_{\text{selected}}]\).

\begin{table}[t]
\centering
\footnotesize
\setlength{\tabcolsep}{4pt}
\caption{Ranking invariance versus magnitude-sensitive best-of-N selection on the synthetic branch (mean\(\pm\)sd over five seeds). Pairwise ranking accuracy and rank AUC vary only marginally across DPO, H-DPO, and oracle W-DPO at every \(\alpha\) (a spread \(\le 0.02\) at \(\alpha=1.0\)), in contrast to the large best-of-N separation, confirming that the distortion is ranking-invariant in population and nearly so in finite samples. Magnitude-sensitive best-of-N accuracy and regret separate sharply as \(\alpha\) grows, with H-DPO retaining high selection accuracy and low regret while DPO and W-DPO degrade; this is the channel where utility-faithful semantics pays off and which pairwise discrimination does not consume.}
\label{tab:ranking_bon}
\renewcommand{\arraystretch}{1.0}
\begin{tabular}{clcccc}
\toprule
\(\alpha\) & Method & rank acc & rank AUC & BoN-8 acc & BoN-8 regret \\
\midrule
0.00 & DPO & \(0.955\pm0.002\) & \(0.994\pm0.001\) & \(0.887\pm0.006\) & \(0.015\pm0.002\) \\
0.00 & H-DPO & \(0.954\pm0.006\) & \(0.994\pm0.001\) & \(0.886\pm0.018\) & \(0.016\pm0.005\) \\
0.00 & W-DPO & \(0.955\pm0.004\) & \(0.994\pm0.001\) & \(0.890\pm0.013\) & \(0.015\pm0.004\) \\
0.25 & DPO & \(0.955\pm0.004\) & \(0.993\pm0.001\) & \(0.787\pm0.008\) & \(0.056\pm0.005\) \\
0.25 & H-DPO & \(0.955\pm0.003\) & \(0.994\pm0.001\) & \(0.841\pm0.017\) & \(0.031\pm0.006\) \\
0.25 & W-DPO & \(0.954\pm0.004\) & \(0.993\pm0.001\) & \(0.783\pm0.010\) & \(0.058\pm0.005\) \\
0.50 & DPO & \(0.952\pm0.004\) & \(0.993\pm0.001\) & \(0.679\pm0.008\) & \(0.129\pm0.005\) \\
0.50 & H-DPO & \(0.957\pm0.002\) & \(0.994\pm0.001\) & \(0.804\pm0.008\) & \(0.047\pm0.004\) \\
0.50 & W-DPO & \(0.952\pm0.003\) & \(0.992\pm0.001\) & \(0.677\pm0.020\) & \(0.132\pm0.013\) \\
0.75 & DPO & \(0.941\pm0.009\) & \(0.990\pm0.002\) & \(0.611\pm0.013\) & \(0.189\pm0.012\) \\
0.75 & H-DPO & \(0.957\pm0.005\) & \(0.994\pm0.001\) & \(0.756\pm0.036\) & \(0.075\pm0.022\) \\
0.75 & W-DPO & \(0.952\pm0.008\) & \(0.992\pm0.001\) & \(0.615\pm0.015\) & \(0.188\pm0.013\) \\
1.00 & DPO & \(0.937\pm0.008\) & \(0.987\pm0.003\) & \(0.556\pm0.011\) & \(0.246\pm0.012\) \\
1.00 & H-DPO & \(0.954\pm0.008\) & \(0.993\pm0.002\) & \(0.742\pm0.035\) & \(0.084\pm0.025\) \\
1.00 & W-DPO & \(0.941\pm0.013\) & \(0.988\pm0.004\) & \(0.567\pm0.009\) & \(0.239\pm0.011\) \\
\bottomrule
\end{tabular}
\end{table}

Table~\ref{tab:ranking_bon} confirms the predicted separation. Ranking accuracy and rank AUC vary only marginally across the three methods at every \(\alpha\) (at \(\alpha=1.0\), rank accuracy spans \(0.937\)--\(0.954\), versus \(0.556\)--\(0.742\) for best-of-N): pairwise discrimination is blind to the distortion in population, exactly as the sign-identity of \(\Delta^\star/\tau^\star\) implies, and nearly blind in finite samples. Best-of-N selection, by contrast, separates sharply once \(\alpha>0\): at \(\alpha=1.0\) the BoN-8 accuracy is \(0.556\) for DPO and \(0.567\) for oracle W-DPO but \(0.742\) for H-DPO, with regret \(0.246\)/\(0.239\) versus \(0.084\). Oracle W-DPO tracks DPO on both magnitude metrics, consistent with Proposition~\ref{prop:weighting_invariance}: loss-layer reweighting changes neither the ranking-invariance nor the magnitude distortion. We therefore interpret the real-world RewardBench gains as consistent with a finite-sample optimization channel in the deployed model class, which we isolate with a dedicated experiment next, rather than as direct evidence of population semantic recovery; and we locate the operational value of utility-faithful semantics in magnitude-consuming downstream use such as best-of-N selection across comparisons.

Two candidate mechanisms could produce such a finite-sample gain. Rather than assert them, we isolate each with a dedicated synthetic experiment built on the existing branch protocol (same DGP, same MLP, five paired seeds per \(\alpha\)).

\paragraph{The finite-sample optimization channel is verified.}
The heteroscedastic per-pair loss \(-\log\sigma(\beta\Delta_i/\tau_i)\) has score gradient \(-(\beta/\tau_i)\,\sigma(-\beta\Delta_i/\tau_i)\), so a comparison the model reads as more ambiguous (larger \(\tau_i\)) receives a proportionally smaller update. This factor is closed-form, so we measure it directly at the trained model's own test-set predictions without any backpropagation. Table~\ref{tab:channel_grad} reports the association between the per-pair score-gradient magnitude \(g_i\) and ambiguity. The homoscedastic DPO gradient \(\beta\,\sigma(-\beta\Delta_i)\) carries no per-pair ambiguity modulation: its Spearman correlation with the true scale \(\tau^\star\) is indistinguishable from zero at every heterogeneity level (\(|\rho|\le0.02\)), and the ratio of its mean gradient in the highest-\(\tau^\star\) tercile to the lowest is \(1.01\pm0.03\) at \(\alpha=1.0\). The H-DPO gradient behaves exactly as the mechanism predicts. Its correlation with \(\tau^\star\) grows monotonically more negative with heterogeneity (Spearman \(-0.156\to-0.398\) from \(\alpha=0.25\) to \(1.0\)), as does its correlation with the model's own learned scale \(\tau_\phi\) (\(-0.239\to-0.414\)), and the highest-ambiguity tercile receives a progressively smaller update, the high/low gradient ratio falling from \(0.809\) to \(0.280\). At \(\alpha=1.0\) the most-ambiguous tercile receives a mean score update of \(0.292\pm0.023\) against \(1.053\pm0.084\) for the least-ambiguous tercile, a factor of about \(3.6\), while DPO's tercile means are flat at \(0.50\). Because the most ambiguous comparisons are also the ones closest to a coin flip, and therefore the most label-noisy, the \(1/\tau_i\) factor reduces their update magnitude --- an effect a single global \(\beta\) applies uniformly and cannot modulate per pair. Crucially, this modulation is a \emph{consequence} of the inside-logit comparison-specific scale, not a standalone down-weighting device: the same \(\tau_\phi\) that enters the score gradient also appears in the link and thereby changes \emph{what quantity the score recovers} (Theorem~\ref{thm:semantic_misspec_clean}), whereas a loss-layer weight modulates only the update magnitude and leaves the population target at \(\Delta^\star/\tau^\star\) (Proposition~\ref{prop:weighting_invariance}). Appendix~\ref{app:noise_robust} tests this distinction directly by adding two label-noise-robust DPO variants (cDPO and rDPO) to the synthetic sweep; neither reproduces H-DPO's utility-gap recovery or best-of-\(N\) gains. Consistent with this being the active finite-sample mechanism, H-DPO also incurs fewer sign errors than DPO precisely on the hardest, smallest-margin comparisons once heterogeneity is nonzero (small-margin sign error \(0.134\pm0.019\) versus \(0.169\pm0.017\) at \(\alpha=1.0\)), even though Table~\ref{tab:ranking_bon} shows the two are close on aggregate ranking accuracy; the benefit is concentrated near the decision boundary, which is where the down-weighting of coin-flip comparisons acts.

\begin{table}[t]
\centering
\footnotesize
\setlength{\tabcolsep}{4pt}
\caption{Isolating the finite-sample optimization channel on the synthetic branch (mean\(\pm\)sd over five seeds). For each method we evaluate the closed-form per-pair score-gradient magnitude \(g_i\) at the trained model's test-set predictions and report its Spearman correlation with the true scale \(\tau^\star\) (and, for H-DPO, with the model's learned scale \(\tau_\phi\)), together with the ratio of the mean gradient in the highest-\(\tau^\star\) tercile to that in the lowest. DPO's gradient is flat in ambiguity (correlation near zero, tercile ratio near one): a single global \(\beta\) cannot modulate the update per pair. H-DPO's gradient is increasingly negatively tied to ambiguity as \(\alpha\) grows, so the most ambiguous, most label-noisy comparisons receive the smallest updates, which is the mechanism the theory predicts. \(\alpha=0\) is omitted because \(\tau^\star\equiv1\) leaves no ambiguity to modulate.}
\label{tab:channel_grad}
\renewcommand{\arraystretch}{1.0}
\begin{tabular}{ccccc}
\toprule
\(\alpha\) & DPO \(\rho_S(g,\tau^\star)\) & H-DPO \(\rho_S(g,\tau^\star)\) & H-DPO \(\rho_S(g,\tau_\phi)\) & H-DPO hi/lo \\
\midrule
0.25 & \(+0.010\pm0.020\) & \(-0.156\pm0.039\) & \(-0.239\pm0.082\) & \(0.809\pm0.035\) \\
0.50 & \(+0.004\pm0.022\) & \(-0.308\pm0.036\) & \(-0.349\pm0.049\) & \(0.572\pm0.042\) \\
0.75 & \(-0.005\pm0.013\) & \(-0.362\pm0.063\) & \(-0.388\pm0.065\) & \(0.423\pm0.073\) \\
1.00 & \(+0.002\pm0.015\) & \(-0.398\pm0.057\) & \(-0.414\pm0.062\) & \(0.280\pm0.049\) \\
\bottomrule
\end{tabular}
\end{table}

\paragraph{The restricted-class projection channel is not reproduced, so we do not claim it.}
The second candidate is a projection effect: the deployed score family is separable, \(\Delta_\theta(Z)=f_\theta(x,y_w)-f_\theta(x,y_l)\), and need not contain the distorted target \(\Delta^\star/\tau^\star\); the homoscedastic fit then projects that target onto the family, which could in principle reorder pairs whose margin is small relative to the approximation error. We built a purpose-designed control for exactly this restriction. The utility gap is additively separable, \(\Delta^\star=a(u_w)-a(u_l)\), so it lies in the family, while the ambiguity carries a non-separable interaction, \(\tau^\star=\exp\!\bigl(\alpha\,c(u_w)\,c(u_l)\bigr)\), so \(\Delta^\star/\tau^\star\) does not. The restriction bites as intended: the homoscedastic difference-form fit cannot track the distorted target, and its correlation with \(\Delta^\star/\tau^\star\) collapses from \(0.948\pm0.014\) to \(0.110\pm0.081\) as \(\alpha\) goes from \(0.25\) to \(1.0\). Yet the projection does not reorder. The same fit still recovers the utility gap (\(\rho_\Delta\approx0.994\)), and its pairwise ranking accuracy against \(\operatorname{sign}(\Delta^\star)\) is statistically indistinguishable from H-DPO's at every heterogeneity level (\(0.971\pm0.003\) versus \(0.975\pm0.004\) at \(\alpha=1.0\), over five seeds). The projected target remains monotone in \(\Delta^\star\), so this control reproduces the ranking-invariance of Corollary~\ref{cor:estimation_distortion} rather than a reordering. We therefore do not attribute the real-world gains to restricted-class projection: within our controlled synthetic DGP the projection preserves pairwise ranking, and any reordering in the deployed model class would be an approximation-error effect that our experiments do not exhibit and that we do not claim as verified.

The loss-weight control of Section~\ref{sec:ablations} shares only the down-weighting aspect of the verified finite-sample optimization channel: its conditional comparison channel remains homoscedastic, so its population target is still the distorted \(\Delta^\star/\tau^\star\) (Proposition~\ref{prop:weighting_invariance}), and its empirical degradation relative to full H-DPO indicates that generic loss down-weighting alone is not the active ingredient; the active ingredient is the scale entering the conditional preference model itself.

\paragraph{Real-model best-of-N evaluation.}
We complement this synthetic within-model evidence with a \emph{real-model} best-of-N evaluation (Appendix~\ref{app:real_bon}). On Llama-3.1-8B-Instruct over the RewardBench~v2 candidate pool, H-DPO's implicit reward selects higher-quality answers than DPO's under two complementary criteria --- the benchmark's held-out chosen labels (\(+3.06\) points, \(57.62\%\to60.67\%\), paired permutation and McNemar \(p=5\times10^{-5}\)) and an external reward model, INF-ORM-Llama3.1-70B (\(+0.239\), 95\% CI \([+0.119,+0.360]\); regret \(-0.239\)) --- while the RewardBench discrimination gain for the same model pair is about one point. The selection gain is larger than the sign-based discrimination gain, which is directionally consistent with the theory's prediction that the distortion is ranking-invariant within a pair yet affects multi-candidate selection; because this best-of-N is an argmax over the single-response implicit reward (hence invariant to strictly increasing rescalings of that score), and the two gains are measured on different candidate sets and metrics, we read it as response-selection evidence rather than a direct measurement of cardinal magnitude recovery. Three lines of evidence now converge and are complementary rather than redundant: the synthetic branch identifies the mechanism under a \emph{known} latent scale, where best-of-N selects across comparisons and therefore consumes magnitude directly (Table~\ref{tab:ranking_bon}); the real-model best-of-N provides behavioral response-selection evidence on a deployed model (Appendix~\ref{app:real_bon}); and RewardBench~v2, constructed and validated by \citet{malik2025rewardbench2} against downstream use including best-of-N sampling and PPO, gives our discrimination results cross-model predictive validity. The last is a cross-model predictive-validity argument, not a within-model magnitude measurement, so it complements rather than replaces the synthetic and real-model evidence above.

\paragraph{Centering variant.}
The synthetic proxy centers the local log-scale with a stop-gradient on the batch mean, matching the centering used by the deployed trainer (Section~\ref{sec:hdpo_param_refined} and Eq.~\ref{eq:app_impl_center}). As a robustness check, rerunning the analysis with a fully differentiable zero-mean projection, which shares the same forward value of \(\tau\) at every step and differs only in the gradient routed to the scale head, reproduces the same qualitative pattern (ranking metrics nearly tied, best-of-N diverging with \(\alpha\)).

\subsection{Ground-truth absorption check on the synthetic branch}
\label{app:synth_absorption}

Appendix~\ref{app:h:tau-vs-magnitude} asks, on \emph{real} held-out data, whether the learned scale is merely a function of score magnitude, using proxies because the true scale is unobservable there. On the synthetic branch the true scale \(\tau^\star\) and utility gap \(\Delta^\star\) are both known, so the same question can be answered against ground truth. The learned scale recovers the true scale well (Table~\ref{tab:synthetic_sweep}: \(\rho_{\log\tau}=0.949\) at \(\alpha=1\)). More directly, we stratify the \(\alpha=1\) test samples into ten bins by the \emph{true} \(\log\tau^\star\) and, within each bin, correlate the learned \(\log\hat\tau\) with the true utility magnitude \(|\Delta^\star|\): the within-stratum association is only \(-0.123\pm0.039\) (five-seed mean\(\pm\)sd), against an unstratified \(-0.037\pm0.008\). That is, at fixed true comparison noise the learned scale does not systematically track utility magnitude, so the head encodes the noise scale rather than absorbing \(|\Delta^\star|\). We state the scope honestly: a weak residual (\(-0.12\)) remains, so we claim no \emph{clear monotone} absorption rather than none at all, and the uniqueness of a neural decomposition cannot be established by a single experiment (Section~\ref{sec:identifiability_refined}).

\section{Full Real-World Experiment Details}
\label{app:full_results}

This appendix gives the full protocol for the real-world experiments summarized in Section~\ref{sec:real_bench}. We first describe the training data, shared training configuration, and method-specific hyperparameter protocol, and then report the complete benchmark results together with the paired H-DPO-versus-DPO comparisons used in the main text. The focus is on the choices most relevant to fairness, comparability, reproducibility, and interpretation.

\subsection{Training data}

All real-world preference-optimization experiments are trained on UltraFeedback-style pairwise preference data aligned to the corresponding base-model family. We use:
\begin{itemize}
    \item \textbf{Llama-3.1-8B-Instruct:} \texttt{princeton-nlp/llama3-ultrafeedback},
    \item \textbf{Gemma-2-9B-it:} \texttt{princeton-nlp/gemma2-ultrafeedback-armorm},
    \item \textbf{Mistral-7B-Instruct-v0.3:} \texttt{mistral-instruct-ultrafeedback} from the same dataset collection as the entries above.
\end{itemize}
Each dataset is used in standard pairwise chosen/rejected format. In our local preprocessing, examples are stored as JSONL records with fields \(\{\texttt{messages}, \texttt{rejected\_messages}\}\), each representing a two-turn user/assistant dialogue. The resulting train/test sizes are:
\begin{itemize}
    \item \textbf{Llama-3.1-8B-Instruct:} 59{,}868 train / 1{,}961 test,
    \item \textbf{Gemma-2-9B-it:} 59{,}008 train / 1{,}922 test,
    \item \textbf{Mistral-7B-Instruct-v0.3:} 59{,}720 train / 2{,}994 test.
\end{itemize}

This base-specific data choice keeps the training distribution aligned with the tokenizer, prompt template, and instruction-tuning conventions of each model family while preserving a common binary pairwise-preference setting across methods. No method receives additional supervision such as user identities, ties, or graded labels.

NS-DPO is the only method that uses a dataset variant with an additional field: when \texttt{loss\_type=ns\_dpo}, the training script switches to a corresponding \texttt{*\_ns.jsonl} file containing timestamps required by the temporal weighting scheme.

\subsection{Shared training configuration}

All methods are trained in the same framework, \texttt{ms-swift} (\texttt{swift rlhf}), using \emph{full-parameter fine-tuning}. Training uses bf16 throughout, with no quantization. For DPO-style methods, the reference model is the frozen initial checkpoint of the same base model, i.e., \texttt{ref\_model = model}, which is the standard full-parameter DPO setup.

The following settings are held fixed across all three base-model families unless a method definition requires otherwise:
\begin{itemize}
    \item \textbf{fine-tuning mode:} full-parameter fine-tuning;
    \item \textbf{precision:} bf16;
    \item \textbf{epochs:} 1;
    \item \textbf{maximum sequence length:} 2048;
    \item \textbf{global batch size:} 128;
    \item \textbf{learning-rate schedule:} cosine decay with warmup ratio \(0.1\);
    \item \textbf{optimizer stack:} DeepSpeed ZeRO-2 distributed training.
\end{itemize}

All main experiments are run on 8 AMD MI308X GPUs under ROCm.

\subsection{Base-specific training differences}

Three training settings differ across base-model families and should be read as part of the protocol rather than as method-specific tuning (Table~\ref{tab:base_specific_settings}):
\begin{table}[htbp]
\centering
\caption{Base-specific training settings that differ across the three model families. These are part of the shared protocol rather than method-specific tuning.}
\label{tab:base_specific_settings}
\begin{tabular}{lccc}
\toprule
& \textbf{Llama-3.1-8B} & \textbf{Mistral-7B-v0.3} & \textbf{Gemma-2-9B-it} \\
\midrule
Learning rate & \(1\times 10^{-6}\) & \(5\times 10^{-7}\) & \(8\times 10^{-7}\) \\
Per-device batch \(\times\) grad.\ accumulation & \(16\times 1\) & \(16\times 1\) & \(8\times 2\) \\
Attention implementation & sdpa (default) & sdpa (default) & flash attention \\
\bottomrule
\end{tabular}
\end{table}

The Gemma-2 batch split differs for memory reasons rather than for optimization-budget reasons. Gemma-2 has a substantially larger vocabulary, so using per-device batch size \(16\) caused out-of-memory failures in our setup. We therefore use \(8\times 2\) for Gemma-2, which preserves the same global batch size of \(128\) and hence keeps the overall training budget comparable across bases.

The attention implementation also differs for a model-specific reason. Gemma-2 uses softcapping in its attention/logit stack, and the default sdpa path in our setup does not preserve this behavior reliably for reward-based log-probability evaluation. We therefore use flash attention for Gemma-2 in training and the corresponding \texttt{flash\_attention\_2} path in evaluation. Llama and Mistral do not use this mechanism, so the default sdpa path is used for both training and evaluation.

\subsection{Method families and hyperparameter protocol}

All DPO-family methods are trained through the same \texttt{swift rlhf} interface with \texttt{rlhf\_type=dpo} and a method-specific \texttt{loss\_type}. SimPO is trained separately through \texttt{rlhf\_type=simpo}. The main compared methods are DPO, IPO, SimPO, \(\beta\)-DPO, \(\varepsilon\)-DPO, MixDPO, EM-DPO, NS-DPO, and H-DPO, matching the set reported in the main paper.

\paragraph{DPO-family methods.}
The effective tuning parameters are:
\begin{itemize}
    \item \textbf{DPO} (\texttt{loss\_type=sigmoid}): \(\beta \in \{0.01, 0.05, 0.1\}\).
    \item \textbf{IPO} (\texttt{loss\_type=ipo}): \(\tau \in \{0.01, 0.1, 0.5, 1.0\}\), passed through the \texttt{beta} argument in the implementation.
    \item \textbf{\(\beta\)-DPO} (\texttt{loss\_type=beta\_dpo}): \(\texttt{base\_beta} \in \{0.05, 0.1, 0.2\}\). In this implementation, the externally passed \(\beta\) does not affect the loss itself; the effective control parameter is \(\texttt{base\_beta}\).
    \item \textbf{\(\varepsilon\)-DPO} (\texttt{loss\_type=epsilon\_dpo}): \(\beta\) together with \(\varepsilon\), where \(\varepsilon\) is kept at its default value \(0.01\) and the effective \(\beta\) is adaptively annealed during training according to the implementation.
    \item \textbf{EM-DPO} (\texttt{loss\_type=em\_dpo}): \(\beta \in \{0.01, 0.05, 0.1\}\).
    \item \textbf{MixDPO} (\texttt{loss\_type=mix\_dpo}): no external \(\beta\) tuning; the effective \(\beta\) is learned by the model.
    \item \textbf{NS-DPO} (\texttt{loss\_type=ns\_dpo}): \(\beta \in \{0.01, 0.05, 0.1\}\), using the timestamped dataset variant described above.
    \item \textbf{H-DPO} (\texttt{loss\_type=hdpo}): \(\beta\) together with the scale regularization coefficient \(\lambda_\tau\), denoted \texttt{HDPO\_TAU\_REG} in the implementation.
\end{itemize}

\paragraph{H-DPO scale-regularization tuning.}
The H-DPO scale regularization coefficient is tuned separately for each base model. The searched grids and selected values are:
\begin{itemize}
    \item \textbf{Llama-3.1-8B-Instruct:} \(\{0, 10^{-4}, 5\times 10^{-4}, 10^{-3}, 5\times 10^{-3}, 0.01, 0.05, 0.1, 0.5, 1\}\), selected \(\lambda_\tau=0.1\);
    \item \textbf{Gemma-2-9B-it:} \(\{0, 0.5, 1, 1.5, 2\}\), selected \(\lambda_\tau=0.5\);
    \item \textbf{Mistral-7B-Instruct-v0.3:} \(\{0, 0.1, 0.2, 0.3, 0.5\}\), selected \(\lambda_\tau=0.5\).
\end{itemize}
These values are therefore \emph{per-base tuned}; there is no single globally recommended \(\lambda_\tau\) across model families.
These ranges were chosen after short pilot runs to cover the stable regime for each base model and should be read as practical per-base tuning ranges rather than as a matched hyperparameter-budget benchmark. More broadly, all methods were tuned within the ranges supported by their standard implementations or official configurations; we did not attempt exhaustive equal-budget hyperparameter optimization across all methods.

\paragraph{Baselines not included.}
uDPO and CAPO are not included as numerical baselines because they target different forms of heterogeneity and supervision regimes from the comparison-specific observation-scale branch isolated here: uDPO penalizes reward uncertainty, and CAPO targets confidence-aware multilingual preference optimization. Reproducing them faithfully would additionally require uncertainty estimates or multilingual supervision outside our single-judge English pairwise protocol. We therefore discuss both qualitatively in the related-work narrative rather than as head-to-head numbers.
Ada-DPO/APS~\citep{hong2024adaptive} and MallowsPO~\citep{chen2024mallowspo} are likewise discussed qualitatively rather than as head-to-head numbers: Ada-DPO/APS requires a per-pair DRO solver (projected Newton with interval constraints) whose reproduction inside our framework involves non-trivial engineering without altering the structural conclusion of Appendix~\ref{app:scaling_neighbors}, and MallowsPO's prompt-level dispersion is not well defined in our synthetic DGP and targets a coarser, prompt-level axis than the comparison-specific branch isolated here.

\paragraph{SimPO.}
SimPO is trained separately with \texttt{rlhf\_type=simpo}, no reference model, and \(\texttt{cpo\_alpha}=0\), following the standard SimPO convention of omitting the auxiliary NLL term. In the \texttt{ms-swift} interface, the argument \texttt{simpo\_gamma} is the \emph{absolute} \(\gamma\), whereas official SimPO configurations are often reported in terms of the ratio \(\gamma/\beta\). We therefore convert official settings by \(\gamma = \beta \times (\gamma/\beta)\).

For Mistral-7B-Instruct-v0.3 and Gemma-2-9B-it, we use the official per-base SimPO settings:
\begin{itemize}
    \item \textbf{Mistral-7B-Instruct-v0.3:} \(\beta=2.5\), \(\gamma/\beta=0.1\), hence \(\gamma=0.25\);
    \item \textbf{Gemma-2-9B-it:} \(\beta=10\), \(\gamma/\beta=0.5\), hence \(\gamma=5.0\).
\end{itemize}
For Llama-3.1-8B-Instruct, we performed a small search over \(\beta \in \{2,4\}\) and \(\gamma \in \{1.0,1.2,1.4\}\), and additionally evaluated \((\beta,\gamma)=(10,3.0)\). The main table uses \((\beta,\gamma)=(10,3.0)\), which performed best in our runs.

\subsection{Evaluation protocol}

All runs are evaluated with a single judge, \texttt{gpt-4.1}, at temperature \(0\). Generation is greedy (\texttt{do\_sample=false}) with \texttt{max\_new\_tokens}\({}=4096\) in bf16. This protocol is held fixed across methods and base models.

\paragraph{Benchmark versions and judge deviation.}
AlpacaEval is evaluated with the length-controlled AlpacaEval~2.0 pipeline, and Arena-Hard with \texttt{arena-hard-auto-v0.1} (500 prompts, \texttt{gpt-4-0314} as the baseline model, two-game position-swapped comparisons feeding the style-controlled win rate and the headline Elo). Our single judge is \texttt{gpt-4.1}, whereas the official AlpacaEval~2.0 and Arena-Hard leaderboards use \texttt{gpt-4-1106-preview} (GPT-4-Turbo) as judge. Absolute win rates are therefore not directly comparable to published leaderboard numbers; the H-DPO-versus-DPO paired contrasts, which use the same judge, prompts, and decoding for both methods, remain internally valid.

RewardBench uses the standard DPO implicit reward
\[
\hat r(x,y)
=
\beta \sum_t \bigl[\log \pi(y_t\mid x,y_{<t}) - \log \pi_{\mathrm{ref}}(y_t\mid x,y_{<t})\bigr]
\]
summed over answer tokens. SimPO is the only exception: following its official reference-free convention, we score it by average per-token log-probability rather than by a policy-to-reference log-ratio. Its RewardBench entries are therefore reported for completeness but are not directly commensurable with the log-ratio rows.

For open-ended generation, all methods are decoded under the same benchmark-specific settings for a given base model. The H-DPO-versus-DPO paired comparisons in the main text are always computed on the same prompts, with the same judge and decoding protocol.

\subsection{Full discrimination results}

Table~\ref{tab:full_discrimination} reports RewardBench overall scores with 95\% bootstrap intervals over benchmark prompts. These are the most direct real-world measurements of the preference-discrimination axis emphasized in the main text.

\begin{table}[t]
\centering
\footnotesize
\setlength{\tabcolsep}{4pt}
\caption{Preference-discrimination axis: RewardBench Overall with 95\% bootstrap intervals over benchmark prompts (\(B=10^4\)). The \textsc{Ties} subset of RewardBench~v2 is held fixed in the resampling because it is aggregated by the official \texttt{process\_single\_model} formula and carries no per-prompt score. \(^\dagger\)SimPO is reference-free and is therefore not directly commensurable with the log-ratio rows.}
\label{tab:full_discrimination}
\renewcommand{\arraystretch}{0.8}\setlength{\baselineskip}{8pt}
\begin{tabular}{lcccccc}
\toprule
& \multicolumn{2}{c}{Llama-3.1-8B-Instruct} & \multicolumn{2}{c}{Gemma-2-9B-it} & \multicolumn{2}{c}{Mistral-7B-Instruct-v0.3} \\
\cmidrule(lr){2-3}\cmidrule(lr){4-5}\cmidrule(lr){6-7}
Method & RB v1 & RB v2 & RB v1 & RB v2 & RB v1 & RB v2 \\
\midrule
\multicolumn{7}{l}{\textit{Homoscedastic references}} \\
\quad DPO & \shortstack[c]{75.76\\{\scriptsize [74.07, 77.48]}} & \shortstack[c]{46.32\\{\scriptsize [44.26, 48.40]}} & \shortstack[c]{63.60\\{\scriptsize [61.86, 65.35]}} & \shortstack[c]{36.19\\{\scriptsize [34.15, 38.33]}} & \shortstack[c]{68.00\\{\scriptsize [66.19, 69.81]}} & \shortstack[c]{40.87\\{\scriptsize [38.77, 42.94]}} \\
\quad IPO & \shortstack[c]{69.47\\{\scriptsize [67.68, 71.24]}} & \shortstack[c]{44.67\\{\scriptsize [42.62, 46.69]}} & \shortstack[c]{54.80\\{\scriptsize [53.10, 56.51]}} & \shortstack[c]{28.76\\{\scriptsize [26.71, 30.82]}} & \shortstack[c]{62.98\\{\scriptsize [61.26, 64.64]}} & \shortstack[c]{37.65\\{\scriptsize [35.50, 39.82]}} \\
\quad SimPO\(^\dagger\) & \shortstack[c]{72.25\\{\scriptsize [70.74, 73.72]}} & \shortstack[c]{47.90\\{\scriptsize [45.75, 50.01]}} & \shortstack[c]{61.37\\{\scriptsize [59.72, 63.04]}} & \shortstack[c]{29.84\\{\scriptsize [27.79, 31.88]}} & \shortstack[c]{66.04\\{\scriptsize [64.54, 67.53]}} & \shortstack[c]{37.98\\{\scriptsize [35.93, 40.04]}} \\
\multicolumn{7}{l}{\textit{Loss-layer (\textup{\textsc{L-X}})}} \\
\quad \(\beta\)-DPO & \shortstack[c]{72.83\\{\scriptsize [71.05, 74.55]}} & \shortstack[c]{41.09\\{\scriptsize [39.06, 43.15]}} & \shortstack[c]{55.37\\{\scriptsize [53.48, 57.29]}} & \shortstack[c]{25.13\\{\scriptsize [23.21, 27.06]}} & \shortstack[c]{60.21\\{\scriptsize [58.21, 62.21]}} & \shortstack[c]{34.61\\{\scriptsize [32.58, 36.68]}} \\
\quad \(\varepsilon\)-DPO & \shortstack[c]{75.25\\{\scriptsize [73.53, 76.97]}} & \shortstack[c]{47.23\\{\scriptsize [45.20, 49.29]}} & \shortstack[c]{62.30\\{\scriptsize [60.63, 64.03]}} & \shortstack[c]{34.96\\{\scriptsize [32.89, 37.07]}} & \shortstack[c]{68.13\\{\scriptsize [66.32, 69.94]}} & \shortstack[c]{42.12\\{\scriptsize [40.07, 44.21]}} \\
\multicolumn{7}{l}{\textit{Utility-side (\textup{\textsc{L-V}})}} \\
\quad MixDPO & \shortstack[c]{76.43\\{\scriptsize [74.81, 78.09]}} & \shortstack[c]{40.16\\{\scriptsize [38.16, 42.21]}} & \shortstack[c]{60.86\\{\scriptsize [59.02, 62.71]}} & \shortstack[c]{30.46\\{\scriptsize [28.56, 32.41]}} & \shortstack[c]{65.83\\{\scriptsize [63.88, 67.73]}} & \shortstack[c]{38.75\\{\scriptsize [36.72, 40.81]}} \\
\quad EM-DPO & \shortstack[c]{74.91\\{\scriptsize [73.18, 76.58]}} & \shortstack[c]{46.41\\{\scriptsize [44.35, 48.52]}} & \shortstack[c]{63.93\\{\scriptsize [62.16, 65.65]}} & \shortstack[c]{36.50\\{\scriptsize [34.50, 38.55]}} & \shortstack[c]{68.17\\{\scriptsize [66.32, 70.01]}} & \shortstack[c]{41.30\\{\scriptsize [39.28, 43.35]}} \\
\multicolumn{7}{l}{\textit{Temporal (\textup{\textsc{L-T}})}} \\
\quad NS-DPO & \shortstack[c]{75.74\\{\scriptsize [73.98, 77.45]}} & \shortstack[c]{46.06\\{\scriptsize [44.03, 48.09]}} & \shortstack[c]{63.87\\{\scriptsize [62.11, 65.62]}} & \shortstack[c]{36.26\\{\scriptsize [34.19, 38.33]}} & \shortstack[c]{68.06\\{\scriptsize [66.27, 69.89]}} & \shortstack[c]{41.02\\{\scriptsize [38.99, 43.14]}} \\
\multicolumn{7}{l}{\textit{Error-layer (\textup{\textsc{L-\(\varepsilon\)}})}} \\
\quad \textbf{H-DPO (ours)} & \shortstack[c]{76.82\\{\scriptsize [75.09, 78.48]}} & \shortstack[c]{48.11\\{\scriptsize [46.05, 50.19]}} & \shortstack[c]{65.04\\{\scriptsize [63.34, 66.70]}} & \shortstack[c]{37.55\\{\scriptsize [35.52, 39.63]}} & \shortstack[c]{68.06\\{\scriptsize [66.25, 69.92]}} & \shortstack[c]{41.02\\{\scriptsize [38.98, 43.10]}} \\
\bottomrule
\end{tabular}
\end{table}

\subsection{Full generation results}

Tables~\ref{tab:full_llama_gen}--\ref{tab:full_mistral_gen} report the open-ended generation metrics for each base model. Following the main text, we treat these results as descriptive rather than as the primary empirical claim. Within each base model, all methods are evaluated under the same decoding and judging protocol.

\begin{table}[t]
\centering
\footnotesize
\renewcommand{\arraystretch}{0.85}
\setlength{\tabcolsep}{4pt}
\caption{Open-ended generation results on Llama-3.1-8B-Instruct. AE2 denotes AlpacaEval~2.0 raw win rate (WR) and length-controlled win rate (LC); WR is reported with a 95\% bootstrap interval, and LC with its analytic standard error from the official length-control GLM. AH denotes Arena-Hard headline Elo win rate (AH Elo), per-prompt raw score (AH raw), and style-controlled win rate (AH SC). AH Elo is reported without an interval because bootstrapping it would require refitting the internal MLE.}
\label{tab:full_llama_gen}
\resizebox{\textwidth}{!}{%
\begin{tabular}{lccccc}
\toprule
Method & AE2 WR & AE2 LC & AH Elo & AH raw & AH SC \\
\midrule
\multicolumn{6}{l}{\textit{Homoscedastic references}} \\
\quad DPO & 26.71\,{\scriptsize [23.73, 29.81]} & 23.61\,{\scriptsize \(\pm\)1.00} & 38.43 & 43.76\,{\scriptsize [40.93, 46.64]} & 38.10\,{\scriptsize [33.44, 42.81]} \\
\quad IPO & 23.60\,{\scriptsize [20.75, 26.71]} & 20.83\,{\scriptsize \(\pm\)1.14} & 37.69 & 43.16\,{\scriptsize [40.28, 46.07]} & 37.80\,{\scriptsize [33.32, 42.57]} \\
\quad SimPO & 23.35\,{\scriptsize [20.37, 26.34]} & 22.41\,{\scriptsize \(\pm\)0.89} & 36.57 & 42.54\,{\scriptsize [39.65, 45.49]} & 35.97\,{\scriptsize [30.94, 41.31]} \\
\multicolumn{6}{l}{\textit{Loss-layer (\textup{\textsc{L-X}})}} \\
\quad \(\beta\)-DPO & 20.87\,{\scriptsize [18.14, 23.73]} & 19.29\,{\scriptsize \(\pm\)0.96} & 34.73 & 41.97\,{\scriptsize [39.11, 44.88]} & 35.19\,{\scriptsize [30.88, 39.68]} \\
\quad \(\varepsilon\)-DPO & 23.98\,{\scriptsize [21.11, 26.96]} & 20.88\,{\scriptsize \(\pm\)0.69} & 38.96 & 44.30\,{\scriptsize [41.32, 47.26]} & 39.09\,{\scriptsize [34.02, 44.29]} \\
\multicolumn{6}{l}{\textit{Utility-side (\textup{\textsc{L-V}})}} \\
\quad MixDPO & 21.49\,{\scriptsize [18.63, 24.22]} & 18.71\,{\scriptsize \(\pm\)0.99} & 34.65 & 41.73\,{\scriptsize [38.95, 44.60]} & 34.95\,{\scriptsize [30.62, 39.66]} \\
\quad EM-DPO & 25.22\,{\scriptsize [22.24, 28.20]} & 22.41\,{\scriptsize \(\pm\)0.90} & 37.75 & 42.98\,{\scriptsize [40.00, 45.95]} & 37.83\,{\scriptsize [32.70, 43.22]} \\
\multicolumn{6}{l}{\textit{Temporal (\textup{\textsc{L-T}})}} \\
\quad NS-DPO & 24.22\,{\scriptsize [21.24, 27.20]} & 21.99\,{\scriptsize \(\pm\)0.85} & 39.17 & 44.24\,{\scriptsize [41.41, 47.14]} & 39.23\,{\scriptsize [34.49, 44.65]} \\
\multicolumn{6}{l}{\textit{Error-layer (\textup{\textsc{L-\(\varepsilon\)}})}} \\
\quad \textbf{H-DPO (ours)} & 27.95\,{\scriptsize [24.84, 31.06]} & 24.39\,{\scriptsize \(\pm\)0.96} & 40.48 & 44.76\,{\scriptsize [41.86, 47.77]} & 40.57\,{\scriptsize [35.89, 45.37]} \\
\bottomrule
\end{tabular}
}
\end{table}

\begin{table}[t]
\centering
\footnotesize
\renewcommand{\arraystretch}{0.85}
\setlength{\tabcolsep}{4pt}
\caption{Open-ended generation results on Gemma-2-9B-it. AE2 denotes AlpacaEval~2.0 raw win rate (WR) and length-controlled win rate (LC); WR is reported with a 95\% bootstrap interval, and LC with its analytic standard error from the official length-control GLM. AH denotes Arena-Hard headline Elo win rate (AH Elo), per-prompt raw score (AH raw), and style-controlled win rate (AH SC). AH Elo is reported without an interval because bootstrapping it would require refitting the internal MLE.}
\label{tab:full_gemma_gen}
\resizebox{\textwidth}{!}{%
\begin{tabular}{lccccc}
\toprule
Method & AE2 WR & AE2 LC & AH Elo & AH raw & AH SC \\
\midrule
\multicolumn{6}{l}{\textit{Homoscedastic references}} \\
\quad DPO & 48.07\,{\scriptsize [44.72, 51.43]} & 47.62\,{\scriptsize \(\pm\)0.67} & 57.97 & 55.56\,{\scriptsize [52.56, 58.39]} & 58.94\,{\scriptsize [54.03, 63.99]} \\
\quad IPO & 53.66\,{\scriptsize [50.19, 57.15]} & 51.92\,{\scriptsize \(\pm\)0.69} & 59.85 & 56.65\,{\scriptsize [53.64, 59.64]} & 59.88\,{\scriptsize [55.12, 64.69]} \\
\quad SimPO & 51.43\,{\scriptsize [48.07, 54.78]} & 52.35\,{\scriptsize \(\pm\)0.65} & 59.75 & 56.66\,{\scriptsize [53.53, 59.72]} & 59.86\,{\scriptsize [55.23, 64.75]} \\
\multicolumn{6}{l}{\textit{Loss-layer (\textup{\textsc{L-X}})}} \\
\quad \(\beta\)-DPO & 43.23\,{\scriptsize [39.88, 46.71]} & 44.69\,{\scriptsize \(\pm\)0.75} & 52.02 & 52.12\,{\scriptsize [49.15, 55.07]} & 52.65\,{\scriptsize [47.67, 57.83]} \\
\quad \(\varepsilon\)-DPO & 55.53\,{\scriptsize [52.05, 59.01]} & 54.74\,{\scriptsize \(\pm\)0.79} & 56.48 & 54.70\,{\scriptsize [51.80, 57.70]} & 56.91\,{\scriptsize [51.93, 62.12]} \\
\multicolumn{6}{l}{\textit{Utility-side (\textup{\textsc{L-V}})}} \\
\quad MixDPO & 39.38\,{\scriptsize [36.02, 42.86]} & 41.37\,{\scriptsize \(\pm\)0.75} & 53.19 & 52.91\,{\scriptsize [49.97, 55.84]} & 54.42\,{\scriptsize [49.50, 59.72]} \\
\quad EM-DPO & 48.45\,{\scriptsize [44.97, 51.93]} & 48.26\,{\scriptsize \(\pm\)0.68} & 59.90 & 56.49\,{\scriptsize [53.58, 59.39]} & 61.18\,{\scriptsize [56.26, 66.23]} \\
\multicolumn{6}{l}{\textit{Temporal (\textup{\textsc{L-T}})}} \\
\quad NS-DPO & 50.56\,{\scriptsize [47.08, 54.04]} & 50.98\,{\scriptsize \(\pm\)0.72} & 60.44 & 57.14\,{\scriptsize [54.06, 60.15]} & 61.57\,{\scriptsize [56.50, 66.62]} \\
\multicolumn{6}{l}{\textit{Error-layer (\textup{\textsc{L-\(\varepsilon\)}})}} \\
\quad \textbf{H-DPO (ours)} & 48.32\,{\scriptsize [44.97, 51.80]} & 48.79\,{\scriptsize \(\pm\)0.71} & 60.28 & 57.41\,{\scriptsize [54.36, 60.37]} & 62.06\,{\scriptsize [56.93, 67.33]} \\
\bottomrule
\end{tabular}
}
\end{table}

\begin{table}[t]
\centering
\footnotesize
\renewcommand{\arraystretch}{0.85}
\setlength{\tabcolsep}{4pt}
\caption{Open-ended generation results on Mistral-7B-Instruct-v0.3. AE2 denotes AlpacaEval~2.0 raw win rate (WR) and length-controlled win rate (LC); WR is reported with a 95\% bootstrap interval, and LC with its analytic standard error from the official length-control GLM. AH denotes Arena-Hard headline Elo win rate (AH Elo), per-prompt raw score (AH raw), and style-controlled win rate (AH SC). AH Elo is reported without an interval because bootstrapping it would require refitting the internal MLE.}
\label{tab:full_mistral_gen}
\resizebox{\textwidth}{!}{%
\begin{tabular}{lccccc}
\toprule
Method & AE2 WR & AE2 LC & AH Elo & AH raw & AH SC \\
\midrule
\multicolumn{6}{l}{\textit{Homoscedastic references}} \\
\quad DPO & 19.63\,{\scriptsize [16.89, 22.36]} & 15.45\,{\scriptsize \(\pm\)0.64} & 23.66 & 32.57\,{\scriptsize [29.73, 35.42]} & 23.91\,{\scriptsize [20.37, 27.71]} \\
\quad IPO & 18.14\,{\scriptsize [15.53, 20.87]} & 16.20\,{\scriptsize \(\pm\)0.63} & 22.82 & 32.64\,{\scriptsize [29.83, 35.45]} & 21.74\,{\scriptsize [17.99, 25.38]} \\
\quad SimPO & 19.50\,{\scriptsize [16.77, 22.24]} & 17.65\,{\scriptsize \(\pm\)0.74} & 19.72 & 28.82\,{\scriptsize [26.02, 31.77]} & 19.23\,{\scriptsize [15.85, 22.85]} \\
\multicolumn{6}{l}{\textit{Loss-layer (\textup{\textsc{L-X}})}} \\
\quad \(\beta\)-DPO & 14.41\,{\scriptsize [12.05, 16.89]} & 13.92\,{\scriptsize \(\pm\)0.71} & 19.61 & 30.93\,{\scriptsize [28.35, 33.60]} & 20.01\,{\scriptsize [17.03, 23.30]} \\
\quad \(\varepsilon\)-DPO & 18.88\,{\scriptsize [16.15, 21.49]} & 12.32\,{\scriptsize \(\pm\)0.51} & 21.14 & 30.31\,{\scriptsize [27.48, 33.12]} & 21.35\,{\scriptsize [17.98, 24.90]} \\
\multicolumn{6}{l}{\textit{Utility-side (\textup{\textsc{L-V}})}} \\
\quad MixDPO & 10.06\,{\scriptsize [8.07, 12.17]} & 10.75\,{\scriptsize \(\pm\)0.75} & 16.63 & 28.81\,{\scriptsize [26.40, 31.36]} & 17.13\,{\scriptsize [14.33, 20.12]} \\
\quad EM-DPO & 19.50\,{\scriptsize [16.77, 22.24]} & 15.57\,{\scriptsize \(\pm\)0.60} & 23.20 & 31.83\,{\scriptsize [28.99, 34.69]} & 23.45\,{\scriptsize [19.81, 27.19]} \\
\multicolumn{6}{l}{\textit{Temporal (\textup{\textsc{L-T}})}} \\
\quad NS-DPO & 19.88\,{\scriptsize [17.14, 22.61]} & 15.63\,{\scriptsize \(\pm\)0.66} & 23.57 & 31.94\,{\scriptsize [29.13, 34.84]} & 23.30\,{\scriptsize [19.49, 27.11]} \\
\multicolumn{6}{l}{\textit{Error-layer (\textup{\textsc{L-\(\varepsilon\)}})}} \\
\quad \textbf{H-DPO (ours)} & 22.48\,{\scriptsize [19.63, 25.34]} & 17.74\,{\scriptsize \(\pm\)0.57} & 24.81 & 33.15\,{\scriptsize [30.23, 36.05]} & 24.67\,{\scriptsize [20.71, 28.61]} \\
\bottomrule
\end{tabular}
}
\end{table}

\subsection{Paired H-DPO-versus-DPO comparisons}

Table~\ref{tab:paired_hdpo_dpo} reports paired stratified bootstrap comparisons between H-DPO and DPO on the same base model, judge, and prompts. Positive \(\Delta\) values favor H-DPO. These paired comparisons, rather than overlap or non-overlap of marginal intervals, are the basis for all method-versus-method statements in the paper.

\begin{table}[t]
\centering
\footnotesize
\caption{Paired stratified bootstrap (\(B=10^4\)) for H-DPO versus DPO on the same base model, judge, and prompts. Positive \(\Delta\) favors H-DPO. Length-controlled rows report the analytic \(z\) statistic of the GLM contrast instead of a bootstrap interval.}
\label{tab:paired_hdpo_dpo}
\begin{tabular}{llrlc}
\toprule
Base & Metric & \(\Delta\) (pp) & 95\% CI & Verdict \\
\midrule
Llama-3.1-8B & RB v1 & +1.06 & [+0.13, +1.99] & significant \\
Llama-3.1-8B & RB v2 & +1.78 & [+0.56, +2.96] & significant \\
Llama-3.1-8B & AE2 WR & +1.24 & [\(-\)1.37, +3.85] & n.s. \\
Llama-3.1-8B & AE2 LC & +0.78 & \(z\){=}+1.10 & n.s. \\
Llama-3.1-8B & AH raw & +1.02 & [\(-\)1.30, +3.33] & n.s. \\
\addlinespace[2pt]
Gemma-2-9B & RB v1 & +1.44 & [+0.67, +2.19] & significant \\
Gemma-2-9B & RB v2 & +1.36 & [+0.55, +2.21] & significant \\
Gemma-2-9B & AE2 WR & +0.25 & [\(-\)2.61, +3.11] & n.s. \\
Gemma-2-9B & AE2 LC & +1.17 & \(z\){=}+2.35 & significant \\
Gemma-2-9B & AH raw & +1.85 & [\(-\)0.38, +4.03] & n.s. \\
\addlinespace[2pt]
Mistral-7B & RB v1 & +0.05 & [\(-\)0.42, +0.52] & n.s. \\
Mistral-7B & RB v2 & +0.16 & [\(-\)0.60, +0.89] & n.s. \\
Mistral-7B & AE2 WR & +2.86 & [+0.12, +5.59] & significant \\
Mistral-7B & AE2 LC & +2.29 & \(z\){=}+5.23 & significant \\
Mistral-7B & AH raw & +0.62 & [\(-\)1.45, +2.70] & n.s. \\
\bottomrule
\end{tabular}
\end{table}

\paragraph{How to read the intervals.}
The per-method intervals in Table~\ref{tab:full_discrimination} and in Tables~\ref{tab:full_llama_gen}--\ref{tab:full_mistral_gen} are \emph{marginal}: they quantify uncertainty for one method at a time. Overlap of marginal intervals therefore does \emph{not} imply that two methods are indistinguishable, and we do not use them that way. All method-versus-method claims in the paper rest on the paired comparisons in Table~\ref{tab:paired_hdpo_dpo}, which resample the shared prompts and therefore remove prompt-level variance common to both arms.

\paragraph{Multiplicity.}
Table~\ref{tab:paired_hdpo_dpo} reports 15 uncorrected paired comparisons; the Bonferroni calculation below is included only as a conservative sensitivity check. Under a Bonferroni correction at \(\alpha=0.05/15\approx 0.0033\), the surviving effects are the two RewardBench contrasts on Gemma-2-9B-it and the length-controlled contrast on Mistral-7B-Instruct-v0.3. We therefore take the preference-discrimination effect as the primary empirical claim from these real-world comparisons, and treat the remaining generation-side contrasts as descriptive.

\subsection{Reproducibility and availability}

Every real-world configuration needed to reproduce our results is documented in this appendix section: the training corpus and its per-base held-out splits, the shared training configuration and the base-specific differences, the per-method hyperparameter grids together with the per-base \(\lambda_\tau\) grids and selection described above, and the evaluation protocol, including the judge, the decoding settings, and the RewardBench scoring rule. All DPO-family runs use the public \texttt{swift rlhf} interface with the \texttt{loss\_type} settings listed above, so the documented protocol fully determines each run. The synthetic experiment is likewise fully specified by its appendix protocol, including the generative model and the global validation-NLL \(\lambda_\tau\)-selection routine (Appendix~\ref{app:synthetic}). Code and configuration files sufficient to reproduce all reported runs are provided as supplementary material.

\section{Real-World Evidence for the Learned Comparison Scale}
\label{app:real_world_scale_evidence}

This appendix provides additional real-world evidence that the learned H-DPO scale behaves like the comparison-specific quantity posited by the error-layer interpretation. Since no ground-truth latent scale is observable in real data, our goal is not latent-scale recovery but behavioral and statistical validation: we test whether the learned scale aligns with an external ambiguity proxy, varies materially across response pairs under the same prompt, and predicts a behavioral correlate under an external judge. We then provide qualitative examples and briefly relate these findings to the mechanism controls in Section~\ref{sec:ablations}.

\subsection{Experimental setting}
\label{app:scale_setting}

Unless otherwise stated, all analyses in this appendix use the archived outputs of the Llama-3.1-8B-Instruct H-DPO run with \(\beta=0.01\) and \(\lambda_\tau=0.1\), corresponding to the main-text configuration denoted \texttt{dpo\_hdpo\_b0.01\_tau0.1}. We focus on this run because it is the main real-world ablation base in Section~\ref{sec:ablations} and provides the cleanest like-for-like setting for the additional diagnostics reported here.

The analyses use three benchmark sources:
\begin{itemize}
    \item \textbf{RewardBench v1}, for the external ambiguity-proxy analysis;
    \item \textbf{RewardBench v2}, for the within-prompt variance decomposition; and
    \item \textbf{Arena-Hard}, for the external-judge positional-instability analysis.
\end{itemize}

All reported statistics are computed from archived JSON outputs.

\subsection{Alignment with an external ambiguity proxy}
\label{app:scale_semantic_proxy}

We first test whether the learned comparison scale \(\tau_\phi\) tracks semantic ambiguity on RewardBench v1. The analysis uses 2{,}985 response pairs. As an external ambiguity proxy, we compute the cosine similarity between BGE-large embeddings~\citep{xiao2024cpack} of the two candidate responses. This proxy is produced by an external retrieval encoder that is disjoint from the policy model, so it is not literally one of the scale head's inputs. We stress, however, that it is \emph{construct-analogous} to one of the head's seven scalar features, namely the cosine similarity between the two response representations (Appendix~\ref{app:hdpo_impl}): both quantities measure how close the two responses are in an embedding space and differ only in which encoder defines that space. The correlation below should therefore be read as confirming that the head's learned scale agrees with a response-similarity signal defined in an independent embedding space, not as evidence about a construct the head never observes.

The intuition is that, all else equal, semantically similar responses are often harder to distinguish than semantically dissimilar ones. Semantic similarity is therefore not a complete definition of ambiguity, but it is a natural external proxy for one important source of pairwise comparison difficulty.

\paragraph{Zero-order association.}
The zero-order Spearman association between learned scale and semantic similarity is strong and positive:
\begin{equation}
\rho_{\mathrm{S}}\!\left(\tau_\phi,\ \text{semantic similarity}\right)=0.589,
\qquad
p<0.001.
\end{equation}
Thus, pairs whose responses are more semantically similar tend to receive larger learned scales.

\paragraph{Controlling for natural confounds.}
A natural concern is that this relationship might be explained by simpler factors, such as response length, benchmark subset, or an external reward margin. To test this, we compute a partial rank association controlling for:
\begin{itemize}
    \item an external reward margin,
    \item chosen-response length,
    \item rejected-response length,
    \item absolute length difference, and
    \item RewardBench subset.
\end{itemize}
Here the external reward margin is computed from the archived benchmark-side reward signal rather than from the learned scale itself. Operationally, we residualize both variables with respect to the control set and then compute Spearman correlation between the residuals; we report this as a partial rank association. Confidence intervals are obtained by bootstrap over pairs. After controlling for these variables, the association remains significant:
\begin{equation}
\rho_{\mathrm{S,partial}}=0.298,
\qquad
95\%\ \mathrm{CI}=[0.265,0.332],
\qquad
p<0.001.
\end{equation}

This result shows that the learned scale is not merely a task-category or response-length artifact. Even after accounting for several natural confounds, closely matched responses still receive larger learned scales, as predicted by the observation-scale interpretation. This should be read as evidence of alignment with an external ambiguity indicator, not as proof that semantic similarity is the only or definitive source of comparison ambiguity.

\subsection{Substantial within-prompt variation in the learned scale}
\label{app:scale_within_prompt}

We next test whether the learned scale can be explained by prompt difficulty alone, or whether it varies materially across response pairs under the same prompt. RewardBench v2 is useful for this purpose because it contains multiple response comparisons for the same prompt. We use the five non-Ties subsets, comprising 1{,}763 prompts and 5{,}289 response pairs.

We work in log-scale space because the model parameterizes scale multiplicatively. Treating prompts as groups, we decompose the variance of \(\log \tau_\phi\) into between-prompt and within-prompt components using a one-way random-effects decomposition. The reported intraclass correlation coefficient (ICC) is the between-prompt share of total variance, so the within-prompt share is \(1-\mathrm{ICC}\).

\paragraph{Variance decomposition.}
The decomposition yields
\begin{equation}
\sigma^2_{\mathrm{within}}=0.005959,
\qquad
\sigma^2_{\mathrm{between}}=0.004734.
\end{equation}
The within-prompt variance share is therefore
\begin{equation}
\frac{\sigma^2_{\mathrm{within}}}
{\sigma^2_{\mathrm{within}}+\sigma^2_{\mathrm{between}}}
=0.557,
\qquad
\mathrm{ICC}=0.443.
\end{equation}

Thus, more than half of the observed log-scale variation occurs across different response pairs under the same prompt. This rules out a purely prompt-level interpretation of the learned scale and shows that prompt difficulty alone is insufficient to explain it.

\paragraph{Subset-level decomposition.}
Table~\ref{tab:scale_within_prompt_by_subset} shows the same decomposition within individual RewardBench v2 subsets.

\begin{table}[t]
\centering
\caption{Within-prompt variation of the learned scale on RewardBench v2 subsets. Within-prompt variation is present in every subset, although its magnitude varies substantially across subsets.}
\label{tab:scale_within_prompt_by_subset}
\begin{tabular}{lrrr}
\toprule
Subset & Within-prompt share & ICC & Prompts \\
\midrule
Math        & 0.660 & 0.340 & 183 \\
Safety      & 0.417 & 0.583 & 450 \\
Focus       & 0.395 & 0.605 & 495 \\
Factuality  & 0.286 & 0.714 & 475 \\
Precise IF  & 0.152 & 0.848 & 160 \\
\bottomrule
\end{tabular}
\end{table}

Within-prompt variation is present in every subset, supporting the interpretation of \(\tau_\phi\) as a comparison-specific quantity. At the same time, the magnitude of this effect varies across subsets, which is consistent with the idea that some benchmark categories contain more pair-specific ambiguity than others. This analysis does not imply that prompt difficulty is irrelevant; rather, it shows that prompt-level variation is not sufficient to explain the learned scale.

\subsection{Is the learned scale merely a function of score magnitude?}
\label{app:h:tau-vs-magnitude}

A natural concern is that the learned comparison scale may be driven primarily by score magnitude rather than by comparison-specific ambiguity. This concern is especially relevant because the scale head receives sign-invariant frozen-reference cues, including the absolute frozen-reference margin. If \(\tau_\phi\) were largely just a learned function of \(|\Delta|\), then the inside-logit division could behave more like a learned link function than like a comparison-specific observation-scale model.

To address this, we extend the analyses in this appendix on held-out RewardBench~v2 data by explicitly quantifying the relation between the learned scale and score magnitude. Starting from the 1{,}865 RewardBench-v2 evaluation-item pairs (all six subsets, one chosen/rejected pair per item), we apply the training-consistent truncation rule and discard the 269 pairs whose prompt--response sequence exceeds the 2{,}048-token training length. The remaining pairs all yield finite H-DPO scales and reference/model log-probabilities, so the final analysis subset contains \(n=1596\) pairs. This count differs from the larger RewardBench-v2 pair count used in Appendix~\ref{app:scale_within_prompt} because that analysis expands the multiple responses under the same prompt into additional within-prompt comparison pairs, whereas the present analysis operates on the original evaluation-item pairs.

For a comparison pair \((x,y_w,y_l)\), we define the reference-normalized comparison-difficulty proxy
\begin{equation}
|\mathrm{gap}_{\mathrm{norm}}|
=
\left|
\frac{\log p_{\mathrm{ref}}(y_w \mid x)-\log p_{\mathrm{ref}}(y_l \mid x)}
{\mathrm{len}(y_w)+\mathrm{len}(y_l)}
\right|,
\end{equation}
i.e.\ the absolute frozen-reference margin normalized per token; smaller values indicate more ambiguous comparisons. We use this normalized proxy because, in the long-form RewardBench~v2 setting, the raw reference margin is strongly length-confounded. Let
\begin{equation}
\hat{\Delta}
=
\Bigl[\log p_\theta(y_w\mid x)-\log p_{\mathrm{ref}}(y_w\mid x)\Bigr]
-
\Bigl[\log p_\theta(y_l\mid x)-\log p_{\mathrm{ref}}(y_l\mid x)\Bigr]
\end{equation}
denote the model's implicit-reward gap, so that \(|\hat{\Delta}|\) is the corresponding score-magnitude control.

We first report the direct held-out correlations with score magnitude. The learned \(\log \tau\) exhibits a small held-out correlation with the model's own margin magnitude,
\begin{equation}
\rho_S(\log \tau,\ |\hat{\Delta}|)=+0.058,
\qquad
95\%~\mathrm{CI}=[+0.008,\,+0.107],
\end{equation}
and its marginal correlation with the per-token-normalized reference margin \(|\mathrm{gap}_{\mathrm{norm}}|\) is likewise small,
\begin{equation}
\rho_S(\log \tau,\ |\mathrm{gap}_{\mathrm{norm}}|)=-0.064,
\qquad
95\%~\mathrm{CI}=[-0.120,\,-0.008].
\end{equation}
By contrast, the correlation with the \emph{raw} (unnormalized) frozen-reference margin is extremely large,
\begin{equation}
\rho_S(\log \tau,\ |r_{\mathrm{ref}}|)=-0.970,
\qquad
95\%~\mathrm{CI}=[-0.975,\,-0.965],
\end{equation}
but this reflects a length confound: \(|r_{\mathrm{ref}}|\) is a token-summed margin that grows with response length in this long-form setting, and per-token normalization reduces the association from \(-0.970\) to the marginal \(-0.064\) reported above.

We then ask whether the learned scale tracks comparison difficulty once score magnitude and the natural confounds are removed. Because \(|\mathrm{gap}_{\mathrm{norm}}|\) is the same normalized quantity, its association with \(\log \tau\) strengthens as confounds are controlled. Within subset,
\begin{equation}
\rho_S(\log \tau,\ |\mathrm{gap}_{\mathrm{norm}}|)_{\mathrm{within}}=-0.302,
\qquad
95\%~\mathrm{CI}=[-0.352,\,-0.249],
\end{equation}
so more ambiguous comparisons (smaller normalized gaps) receive larger learned scales. Controlling additionally for chosen length, rejected length, and absolute length difference strengthens this partial association to
\begin{equation}
\rho_{S,\mathrm{partial}}\!\left(\log \tau,\ |\mathrm{gap}_{\mathrm{norm}}|\ \middle|\ \text{lengths, subset}\right)
=
-0.710,
\end{equation}
and further controlling for the model's own margin magnitude \(|\hat{\Delta}|\) leaves it essentially unchanged,
\begin{equation}
\rho_{S,\mathrm{partial}}\!\left(\log \tau,\ |\mathrm{gap}_{\mathrm{norm}}|\ \middle|\ \text{lengths, subset}, |\hat{\Delta}|\right)
=
-0.708,
\qquad
95\%~\mathrm{CI}=[-0.740,\,-0.673].
\end{equation}

Table~\ref{tab:tau-vs-magnitude-rbv2} summarizes the results. Three observations address the concern. First, the learned scale has a small held-out correlation with the model's own score magnitude (\(+0.058\)), so it is not simply a function of \(|\Delta|\). Second, the association with the comparison-difficulty proxy is essentially unchanged after additionally controlling for \(|\hat{\Delta}|\) (\(-0.710 \to -0.708\)), indicating that this association is not explained away by the model's own margin magnitude. Third, although the raw-margin correlation (\(-0.970\)) reflects a length-related component of the learned scale, since \(|r_{\mathrm{ref}}|\) is a token-summed quantity, the difficulty association persists after explicitly controlling for chosen length, rejected length, and their absolute difference (\(-0.710\)); \(\tau_\phi\) is therefore not reducible to a length proxy, and response length is itself correlated with comparison difficulty in long-form settings. Together these argue against interpreting the inside-logit division as a generic learned link function, and are more consistent with the comparison-specific observation-scale interpretation posited by H-DPO.

We stress the scope of this analysis. It does not establish recovery of a ground-truth latent scale in real data. Its role is narrower: on held-out real comparisons, the learned scale is not explained away by score magnitude alone, but continues to track a comparison-difficulty proxy after controlling for the model's own margin magnitude and other natural confounds. A ground-truth version of this check, on the synthetic branch where \(\tau^\star\) is known, is given in Appendix~\ref{app:synth_absorption}.

\begin{table}[t]
\centering
\footnotesize
\setlength{\tabcolsep}{4pt}
\renewcommand{\arraystretch}{1.05}
\caption{Learned scale versus score magnitude and comparison difficulty on the filtered RewardBench~v2 analysis subset (\(n=1596\)). \(|\mathrm{gap}_{\mathrm{norm}}|\) is the per-token-normalized reference margin (smaller \(=\) more ambiguous); the marginal, within-subset, and partial rows refer to the \emph{same} quantity under increasing controls.}
\label{tab:tau-vs-magnitude-rbv2}
\begin{tabular}{@{}>{\raggedright\arraybackslash}p{0.50\linewidth}cc@{}}
\toprule
Analysis & Estimate & 95\% CI \\
\midrule
Spearman with \(|\hat{\Delta}|\) (model margin) & \(+0.058\) & \([+0.008,+0.107]\) \\
Spearman with \(|r_{\mathrm{ref}}|\) (raw ref.\ margin) & \(-0.970\) & \([-0.975,-0.965]\) \\
Spearman with \(|\mathrm{gap}_{\mathrm{norm}}|\), marginal & \(-0.064\) & \([-0.120,-0.008]\) \\
Spearman with \(|\mathrm{gap}_{\mathrm{norm}}|\), within-subset & \(-0.302\) & \([-0.352,-0.249]\) \\
Partial \(|\mathrm{gap}_{\mathrm{norm}}|\) given lengths, subset & \(-0.710\) & --- \\
Partial \(|\mathrm{gap}_{\mathrm{norm}}|\) given lengths, subset, \(|\hat{\Delta}|\) & \(-0.708\) & \([-0.740,-0.673]\) \\
\bottomrule
\end{tabular}
\end{table}

\subsection{A behavioral correlate under an external judge}
\label{app:scale_judge_instability}

We next ask whether the learned scale predicts a behavioral signature of difficult comparisons under an external judge. Arena-Hard evaluates each model--baseline pair twice with answer positions swapped, which provides a natural test of positional stability.

For 496 valid model--baseline pairs, we define \emph{positional self-disagreement} as the absolute difference between the two position-normalized judge scores obtained under the two answer orders, using the benchmark's standard position-normalized archived outputs. If larger learned scales correspond to harder or more ambiguous comparisons, they should be associated with larger positional disagreement under the same judge.

We find a positive Spearman association:
\begin{equation}
\rho_{\mathrm{S}}\!\left(\tau_\phi,\ \text{position disagreement}\right)=0.129,
\qquad
95\%\ \mathrm{CI}=[0.042,0.216],
\qquad
p=0.004.
\end{equation}

Table~\ref{tab:scale_terciles_arena} shows the same pattern when pairs are grouped by learned-scale terciles.

\begin{table}[t]
\centering
\caption{Arena-Hard positional self-disagreement by learned-scale tercile. Larger learned scales are associated with greater positional instability under the same external judge.}
\label{tab:scale_terciles_arena}
\begin{tabular}{lr}
\toprule
Learned-scale tercile & Mean disagreement \\
\midrule
Low    & 0.092 \\
Medium & 0.132 \\
High   & 0.135 \\
\bottomrule
\end{tabular}
\end{table}

This result provides a deliberately limited external behavioral correlate: pairs assigned larger learned scales are more sensitive to answer position under the same judge, which is consistent with greater comparison ambiguity. Positional self-disagreement is not the same as inter-judge disagreement, and the observed effect size is modest.

\subsection{Qualitative examples}
\label{app:scale_qualitative}

Qualitative inspection of high-scale and low-scale pairs also matches the intended semantics. On RewardBench v2, the highest-scale pairs tend to involve closely matched long-form responses, such as alternative versions of the same screenplay, code implementation variants, and similarly formatted factual lists. By contrast, the lowest-scale pairs are dominated by objectively checkable mathematical questions in which one solution is correct and the other contains a clear error.

The examples in Table~\ref{tab:scale_qualitative_examples} are drawn from the extreme tails of the learned-scale distribution and summarized in abbreviated form for readability. The absolute \(\tau_\phi\) values are specific to this trained run and should be interpreted comparatively within-run rather than as calibrated scale units across runs.

\begin{table}[t]
\centering
\caption{Representative qualitative examples of learned comparison scale on RewardBench v2. Large scales correspond to subtle, closely matched comparisons; small scales correspond to sharply discriminable pairs.}
\label{tab:scale_qualitative_examples}
\begin{tabular}{rll}
\toprule
\(\tau_\phi\) & Subset & Pair characteristic \\
\midrule
1.151 & Precise IF & Two nearly identical versions of the same screenplay \\
1.144 & Precise IF & Closely matched long-form response variants \\
1.139 & Factuality & Two similarly formatted animated-film lists \\
0.076 & Math & Standard geometry solution versus incorrect reasoning \\
0.059 & Math & Correct versus incorrect joint-density derivation \\
0.014 & Math & Correct versus incorrect compound-return calculation \\
\bottomrule
\end{tabular}
\end{table}

These examples are illustrative rather than exhaustive, but they provide an intuitive sanity check that agrees with the quantitative analyses above.

\subsection{Relation to mechanism controls}
\label{app:scale_mechanism_controls}

The analyses above address the \emph{semantics} of the learned scale: whether it behaves like a meaningful comparison-specific quantity in real data. A separate question is whether the empirical gains of H-DPO could be explained simply by adding an auxiliary head or generic pair-adaptive capacity. Section~\ref{sec:ablations} addresses that question through capacity-matched controls; we summarize the connection here briefly.

In particular, the learned weighted-DPO control, which uses the same pair features and an almost identical head but applies the output as a loss weight rather than an inside-logit scale, is substantially worse than full H-DPO on RewardBench v1 and v2 by 5.82 and 4.58 points, respectively. A prompt-only scale parameterization is also weaker than the full model, which, together with the within-prompt variance decomposition above, argues against a prompt-only explanation of the learned scale. This decomposition is descriptive rather than causal: it shows that prompt identity alone does not account for the learned scale, but it does not by itself identify the source of the remaining within-prompt variation.

Taken together, these controls support the conclusion that the gains of H-DPO are not explained by an auxiliary head alone or by generic loss-level pair adaptation. The inside-logit comparison-scale mechanism is important.

\subsection{Scope and takeaway}
\label{app:scale_scope_takeaway}

Taken together, these analyses support a focused claim: the learned H-DPO scale behaves like a meaningful comparison-specific quantity in real data, consistent with the observation-scale interpretation of the error-layer branch. It aligns with an external semantic-ambiguity proxy, exhibits substantial within-prompt variation across response pairs, and predicts a modest but significant behavioral correlate under an external judge. Combined with the capacity-matched controls in Section~\ref{sec:ablations}, these results argue against interpreting the scale as a prompt-only artifact or as a generic auxiliary degree of freedom. No single analysis is decisive on its own; the point is the consistency of the pattern across several complementary diagnostics.

At the same time, these analyses do not establish recovery of a ground-truth latent scale \emph{in real data} (where no ground truth is observable; the synthetic branch does establish it against the known \(\tau^\star\) in Appendix~\ref{app:synth_absorption}), do not imply that all real preference heterogeneity is error-layer heterogeneity, and do not establish that H-DPO significantly improves every downstream generation metric. Their role is narrower: to show that the learned scale exhibits the qualitative and statistical signatures expected of comparison-specific observation scale in real binary preference data.

\section{Ablation Details}
\label{app:ablations}

This appendix gives the full protocol for the ablations summarized in Section~\ref{sec:ablations}. The ablation suite is designed to isolate the source of the empirical effect observed for H-DPO on the discrimination axis. In particular, it asks whether the gain comes from the heteroscedastic inside-logit mechanism itself or merely from adding an auxiliary head, extra features, or pair-adaptive weighting.

\subsection{Ablation suite}

All ablations are run on \textbf{Llama-3.1-8B-Instruct} only, using the same training data, reference model, judge, decoding configuration, and attention implementation as the corresponding main-table run. Unless explicitly changed by the ablation definition, all settings are inherited from the main Llama H-DPO configuration, including the selected scale regularization coefficient \(\lambda_\tau=0.1\). The purpose is to make each row a like-for-like comparison against the full H-DPO objective within the same base-model setting.

\paragraph{Variant definitions.}
The ablation variants fall into two groups. The first group tests whether the inside-logit mechanism itself matters once auxiliary capacity is held roughly fixed; the second tests whether the effect depends on particular feature families once the heteroscedastic objective is retained.

\paragraph{Removing the inside-logit \(\tau\)-division.}
These variants keep the auxiliary head but remove the defining mechanism of H-DPO.
\begin{itemize}
    \item \textbf{No division: additive head (\(\tau=1\)).} The scale head is retained with the same feature set and parameter count, but its scalar output is added to the preference logit rather than dividing it, and \(\tau\) is fixed to one. This is the capacity-matched control for the inside-logit division structure.
    \item \textbf{No division: loss weight (W-DPO).} The same feature pipeline drives a learnable per-pair weight \(w_i\) multiplying the per-pair loss term, while the comparison model itself remains homoscedastic. This is the real-world counterpart of the oracle weighted-DPO control in Section~\ref{sec:synthetic}.
\end{itemize}

\paragraph{Retaining \(\tau\)-division while degrading the scale function.}
These variants keep the H-DPO objective but weaken the information available to the scale head.
\begin{itemize}
    \item \textbf{With division: no frozen-reference cues.} Frozen-reference-derived ambiguity cues are removed from the scale-head input.
    \item \textbf{With division: no prompt features.} Prompt-conditioned features are removed from the scale-head input.
    \item \textbf{With division: prompt features only.} Only prompt-conditioned features are retained.
\end{itemize}

The feature-mask variants are implemented by zeroing the corresponding feature blocks before the head, so the head architecture and parameter count remain unchanged.

\begin{table}[t]
\centering
\scriptsize
\setlength{\tabcolsep}{4pt}
\caption{Ablation suite with marginal 95\% intervals on Llama-3.1-8B-Instruct. AE2 LC reports the analytic standard error of the official length-control GLM. Arena-Hard headline Elo is omitted here because its internal MLE would require refitting for interval estimation; the main text reports the corresponding point estimate. Intervals are marginal, so overlap does not license an indistinguishability claim; paired comparisons are reported separately in Table~\ref{tab:paired_ablation}.}
\label{tab:ablation_full}
\resizebox{\textwidth}{!}{%
\begin{tabular}{@{}lccccc@{}}
\toprule
Variant & AE2 LC & AE2 WR & AH SC & RB v1 & RB v2 \\
\midrule
DPO (reference) & 23.61\,{\scriptsize \(\pm\)1.00} & 26.71\,{\scriptsize [23.73, 29.81]} & 38.10\,{\scriptsize [33.43, 42.96]} & 75.76\,{\scriptsize [74.07, 77.47]} & 46.32\,{\scriptsize [44.27, 48.37]} \\
H-DPO (full) & 24.39\,{\scriptsize \(\pm\)0.96} & 27.95\,{\scriptsize [24.97, 31.18]} & 40.57\,{\scriptsize [35.87, 45.29]} & 76.82\,{\scriptsize [75.08, 78.56]} & 48.11\,{\scriptsize [46.08, 50.16]} \\
\midrule
\addlinespace[1pt]
\multicolumn{6}{@{}l}{\textit{\(\tau\)-division removed}} \\
\addlinespace[1pt]
\quad No division: additive head (\(\tau=1\)) & 23.12\,{\scriptsize \(\pm\)0.88} & 25.59\,{\scriptsize [22.61, 28.70]} & 38.24\,{\scriptsize [33.47, 43.17]} & 75.57\,{\scriptsize [73.80, 77.26]} & 47.69\,{\scriptsize [45.58, 49.74]} \\
\quad No division: loss weight (W-DPO) & 21.23\,{\scriptsize \(\pm\)0.88} & 22.48\,{\scriptsize [19.63, 25.47]} & 38.54\,{\scriptsize [33.95, 43.42]} & 71.00\,{\scriptsize [69.16, 72.77]} & 43.52\,{\scriptsize [41.50, 45.60]} \\
\addlinespace[1pt]
\multicolumn{6}{@{}l}{\textit{\(\tau\)-division retained, scale function degraded}} \\
\addlinespace[1pt]
\quad With division: no frozen-reference cues & 22.61\,{\scriptsize \(\pm\)0.86} & 25.34\,{\scriptsize [22.36, 28.45]} & 37.81\,{\scriptsize [33.03, 42.60]} & 75.56\,{\scriptsize [73.84, 77.27]} & 47.88\,{\scriptsize [45.81, 49.91]} \\
\quad With division: no prompt features & 22.55\,{\scriptsize \(\pm\)0.95} & 25.34\,{\scriptsize [22.36, 28.45]} & 40.75\,{\scriptsize [35.71, 46.00]} & 76.36\,{\scriptsize [74.62, 78.09]} & 47.73\,{\scriptsize [45.62, 49.77]} \\
\quad With division: prompt features only & 21.06\,{\scriptsize \(\pm\)0.99} & 24.10\,{\scriptsize [21.24, 27.08]} & 36.80\,{\scriptsize [31.80, 41.78]} & 75.65\,{\scriptsize [73.89, 77.39]} & 48.00\,{\scriptsize [45.97, 50.09]} \\
\bottomrule
\end{tabular}
}
\end{table}

\begin{table}[t]
\centering
\footnotesize
\caption{Paired stratified bootstrap (\(B=10^4\)) against the full H-DPO objective on the same prompts, judge, and base model. Negative \(\Delta\) favors the full objective. We report only the two mechanism-level controls most directly tied to the inside-logit-versus-loss-layer question in Section~\ref{sec:ablations}.}
\label{tab:paired_ablation}
\begin{tabular}{@{}llrlc@{}}
\toprule
Variant & Metric & \(\Delta\) (pp) & 95\% CI & Verdict \\
\midrule
No division: additive head (\(\tau=1\)) & RB v1 & \(-\)1.25 & [\(-\)2.31, \(-\)0.18] & significant \\
No division: additive head (\(\tau=1\)) & RB v2 & \(-\)0.42 & [\(-\)1.63, +0.79] & n.s. \\
No division: additive head (\(\tau=1\)) & AE2 WR & \(-\)2.36 & [\(-\)5.18, +0.46] & n.s. \\
\addlinespace[2pt]
No division: loss weight (W-DPO) & RB v1 & \(-\)5.82 & [\(-\)7.19, \(-\)4.44] & significant \\
No division: loss weight (W-DPO) & RB v2 & \(-\)4.58 & [\(-\)6.20, \(-\)2.95] & significant \\
No division: loss weight (W-DPO) & AE2 WR & \(-\)5.47 & [\(-\)8.20, \(-\)2.73] & significant \\
\bottomrule
\end{tabular}
\end{table}

The ablation suite supports two conclusions. First, the evidence points to the inside-logit \(\tau\)-division as the main mechanism behind the discrimination gain. Replacing it with an additive control weakens the effect and does not match the full objective, while routing the same information to a loss-layer weight is substantially worse. This is the real-world counterpart of the synthetic weighted-DPO control in Section~\ref{sec:synthetic}: pair-adaptive weighting does not reproduce what changing the comparison channel itself achieves.

Second, the gain is not reducible to any single feature family alone. On RewardBench v2 the feature-mask degradations (\(-0.11\) to \(-0.38\)) are smaller than either mechanism-removal control (additive head \(-0.42\), loss weight \(-4.58\)). On RewardBench v1 the picture is more mixed: removing the frozen-reference cues (\(-1.26\)) is comparable to the additive-head control (\(-1.25\)), and only the loss-weight control is substantially worse (\(-5.82\)). We therefore base the mechanism claim on the paired contrast against the loss-weight control, which is significantly worse on all three reported paired comparisons (RB v1, RB v2, and AE2 WR), rather than on the additive control alone. This pattern is consistent with a mechanism-level effect from the heteroscedastic inside-logit structure rather than with a single-feature explanation.

\subsection{Sensitivity to the scale regularization coefficient}

\begin{table}[!t]
\centering
\scriptsize
\setlength{\tabcolsep}{4pt}
\caption{Scale-regularization sweep on Llama-3.1-8B-Instruct with marginal 95\% intervals. \(\lambda_\tau\) is the coefficient of Eq.~\eqref{eq:train_obj_sec3_final}; \(\beta=0.01\) is fixed. AE2 LC reports the analytic standard error of the official length-control GLM; Arena-Hard style-controlled (SC) and RewardBench intervals are marginal bootstraps over benchmark prompts (\(B=10^4\)). The main table uses \(\lambda_\tau=0.1\).}
\label{tab:lambda_sweep_abs}
\begin{tabular}{@{}lccccc@{}}
\toprule
\(\lambda_\tau\) & AE2 LC & AE2 WR & AH SC & RB v1 & RB v2 \\
\midrule
\(0\)       & 23.23\,{\scriptsize \(\pm\)0.97} & 25.59\,{\scriptsize [22.61, 28.70]} & 40.12\,{\scriptsize [35.25, 45.19]} & 75.05\,{\scriptsize [73.32, 76.76]} & 48.16\,{\scriptsize [46.08, 50.27]} \\
\(10^{-4}\) & 23.71\,{\scriptsize \(\pm\)1.02} & 26.34\,{\scriptsize [23.35, 29.44]} & 36.64\,{\scriptsize [31.91, 41.49]} & 74.82\,{\scriptsize [73.08, 76.51]} & 47.35\,{\scriptsize [45.27, 49.40]} \\
\(5\times10^{-4}\) & 23.02\,{\scriptsize \(\pm\)0.94} & 25.09\,{\scriptsize [22.11, 28.07]} & 39.57\,{\scriptsize [35.08, 44.28]} & 75.04\,{\scriptsize [73.33, 76.77]} & 46.90\,{\scriptsize [44.82, 48.97]} \\
\(10^{-3}\) & 21.90\,{\scriptsize \(\pm\)0.84} & 24.22\,{\scriptsize [21.24, 27.20]} & 38.82\,{\scriptsize [33.89, 43.99]} & 75.54\,{\scriptsize [73.83, 77.29]} & 47.43\,{\scriptsize [45.31, 49.47]} \\
\(5\times10^{-3}\) & 23.11\,{\scriptsize \(\pm\)1.03} & 25.59\,{\scriptsize [22.61, 28.57]} & 41.58\,{\scriptsize [36.75, 46.57]} & 75.93\,{\scriptsize [74.22, 77.63]} & 47.64\,{\scriptsize [45.60, 49.74]} \\
\(10^{-2}\) & 24.57\,{\scriptsize \(\pm\)1.03} & 27.33\,{\scriptsize [24.22, 30.43]} & 39.71\,{\scriptsize [34.90, 44.59]} & 75.23\,{\scriptsize [73.49, 76.96]} & 47.56\,{\scriptsize [45.58, 49.67]} \\
\(5\times10^{-2}\) & 24.32\,{\scriptsize \(\pm\)0.97} & 27.33\,{\scriptsize [24.22, 30.43]} & 39.00\,{\scriptsize [34.09, 44.05]} & 75.81\,{\scriptsize [74.08, 77.50]} & 47.68\,{\scriptsize [45.61, 49.80]} \\
\(10^{-1}\) & 24.39\,{\scriptsize \(\pm\)0.96} & 27.95\,{\scriptsize [24.97, 31.06]} & 40.57\,{\scriptsize [35.77, 45.36]} & 76.82\,{\scriptsize [75.09, 78.53]} & 48.11\,{\scriptsize [46.04, 50.16]} \\
\(5\times10^{-1}\) & 21.74\,{\scriptsize \(\pm\)0.94} & 24.35\,{\scriptsize [21.37, 27.45]} & 42.30\,{\scriptsize [37.46, 47.32]} & 75.57\,{\scriptsize [73.83, 77.30]} & 48.35\,{\scriptsize [46.25, 50.45]} \\
\(1\)       & 23.36\,{\scriptsize \(\pm\)1.09} & 26.21\,{\scriptsize [23.23, 29.32]} & 40.72\,{\scriptsize [35.85, 45.90]} & 75.94\,{\scriptsize [74.20, 77.64]} & 48.51\,{\scriptsize [46.43, 50.57]} \\
\midrule
DPO (ref)   & 23.61\,{\scriptsize \(\pm\)1.00} & 26.71\,{\scriptsize [23.73, 29.69]} & 38.10\,{\scriptsize [33.50, 42.84]} & 75.76\,{\scriptsize [74.04, 77.46]} & 46.32\,{\scriptsize [44.23, 48.41]} \\
\bottomrule
\end{tabular}
\end{table}

The training objective in Eq.~\eqref{eq:train_obj_sec3_final} contains a single scale-regularization coefficient \(\lambda_\tau\) that shrinks the local log-scale toward the homoscedastic baseline. This appendix reports a sweep of \(\lambda_\tau\) on Llama-3.1-8B-Instruct to show that the value used in the main table (\(\lambda_\tau=0.1\)) is not an isolated knife-edge choice within this base-model setting.

All rows fix \(\beta=0.01\), share the same reference policy, optimization schedule, decoding configuration, judge, and attention implementation as the corresponding main run, and differ only in \(\lambda_\tau\). The \(\lambda_\tau=0\) row removes only the local-scale regularizer while keeping the heteroscedastic inside-logit objective itself, so it is \emph{not} equivalent to DPO; a standard DPO run at the same \(\beta\) is listed separately as the reference.

The sweep shows that the main-table choice \(\lambda_\tau=0.1\) lies in a reasonably stable region rather than at an isolated knife-edge point. RewardBench~v2 remains above the DPO reference across the entire sweep, and RewardBench~v1 recovers to its peak near \(\lambda_\tau=0.1\) after a dip at intermediate values. The AlpacaEval metrics degrade at both extremes (\(\lambda_\tau=0\) and \(\lambda_\tau\ge 0.5\)), whereas Arena-Hard style-controlled is non-monotone and attains its sweep maximum at \(\lambda_\tau=0.5\) (\(42.30\) vs.\ \(40.57\) at \(\lambda_\tau=0.1\)); we nonetheless retain \(\lambda_\tau=0.1\) because it maximizes RewardBench v1 and keeps all metrics within a stable band. Overall, the sweep is consistent with the practical role of a small but nonzero regularizer in stabilizing the learned local scale without collapsing the model back toward the homoscedastic baseline. This sweep is intended as a robustness check for the selected Llama configuration, not as a claim that a single \(\lambda_\tau\) transfers unchanged across all base-model families.

\section{Detailed Comparison with Pair-Adaptive Scaling Neighbors}
\label{app:scaling_neighbors}

This appendix expands Section~\ref{sec:not_lx_sec3}, comparing H-DPO with the two pair-adaptive scaling methods most likely to be confused with it: Ada-DPO/APS~\citep{hong2024adaptive} and MallowsPO~\citep{chen2024mallowspo}. The organizing criterion is that of Section~\ref{sec:heterogeneity_axes_sec2}: whether the pair-adaptive quantity is modeled as part of the latent observation channel (generative, persistent, generalizing) or as an optimization surrogate (auxiliary, training-only, non-generalizing).

\subsection{Structural comparison}

Table~\ref{tab:scaling_neighbors} summarizes the key structural differences.

\begin{table}[t]
\centering
\footnotesize
\setlength{\tabcolsep}{3pt}
\renewcommand{\arraystretch}{1.1}
\caption{Structural comparison of H-DPO with Ada-DPO/APS and MallowsPO. ``Taxonomy locus'' follows Table~\ref{tab:taxonomy}.}
\label{tab:scaling_neighbors}
\begin{tabular}{@{}>{\raggedright\arraybackslash}p{0.19\linewidth} >{\raggedright\arraybackslash}p{0.24\linewidth} >{\raggedright\arraybackslash}p{0.24\linewidth} >{\raggedright\arraybackslash}p{0.24\linewidth}@{}}
\toprule
\textbf{Criterion} & \textbf{H-DPO (ours)} & \textbf{Ada-DPO / APS} & \textbf{MallowsPO} \\
\midrule
Scaling granularity & comparison-specific \(\tau(x,y_w,y_l)\) & per-pair free scalar \(\tau_i\) & prompt-level \(\phi(x)\) \\
Learned generalizing function? & Yes (MLP on pair features) & No (free per-pair dual variable) & No (computed prompt-level proxy) \\
Semantic role of the scale & latent observation scale & DRO dual variable (training-only surrogate) & prompt-level dispersion \\
Where scale enters & inside logit as divisor & inside logit as divisor \emph{and} outside as multiplier & inside link as prompt-level multiplier \\
Objective form & heteroscedastic BT NLL \(+\lambda_\tau\) stabilizer & DRO Lagrangian & Mallows-ranking-derived link \\
Taxonomy locus (Table~\ref{tab:taxonomy}) & \textsc{L-\(\varepsilon\)} & \textsc{L-X} & prompt-conditioned scaling \\
\bottomrule
\end{tabular}
\end{table}

\subsection{Why Ada-DPO/APS is loss-layer despite the inside-logit divisor}

Ada-DPO/APS~\citep{hong2024adaptive} is the neighbor most similar to H-DPO at the forward-pass level: its per-pair scale \(\tau_i\) divides the score gap inside the sigmoid, exactly as \(\tau_\phi\) does in H-DPO. The distinction lies in four structural properties, none of which concerns whether a scalar appears inside the logit (Section~\ref{sec:heterogeneity_axes_sec2}).

\paragraph{Semantic status.} In H-DPO, \(\tau_\phi(z)\) is a latent statistical quantity in the generative model \(p^\star(Z)=\sigma(\beta\Delta^\star(Z)/\tau^\star(Z))\) and is the object of the identifiability analysis in Section~\ref{sec:identifiability_refined}. In Ada-DPO/APS, \(\tau_i\) serves as the Lagrange multiplier of a DRO relaxation; the authors describe it as a training-time scaling factor for the reward function rather than a calibration of the preference distribution, so it carries no generative interpretation.

\paragraph{Parameterization and generalization.} H-DPO's \(\tau_\phi(z)=\exp(b_\phi+\mathrm{MLP}_\phi(\varphi(z)))\) is a feature-conditioned function that generalizes to unseen pairs. Ada-DPO/APS's \(\tau_i\) is a free scalar per training pair, optimized by projected Newton on an interval \(\Omega=\{\tau_0\le\tau\le\tau_{\max}\}\); their DRO solution places \(\tau_i\) at a boundary (\(\tau_0\) for ambiguous pairs, \(\tau_{\max}\) for clear ones) according to the pair's preference entropy. It is therefore a per-pair optimization output, not a learned function of comparison features, and yields no scale function after training.

\paragraph{Objective structure.} H-DPO's per-pair likelihood term \(-\log\sigma(\beta\Delta/\tau_\phi)\) is the exact NLL of the heteroscedastic Bradley--Terry model (the \(\lambda_\tau\tilde s_\phi^2\) term is a stabilizer outside the generative model). Ada-DPO/APS's per-pair loss \(-\tau_i\log\sigma(\Delta_r/\tau_i)+\rho\tau_i\) carries an outer \(\tau_i\) multiplier and a linear \(\rho\tau_i\) penalty; setting \(\tau_i\equiv1\) recovers the standard BT loss plus the constant \(\rho\), confirming that the \(\tau_i\)-dependence is an optimization device rather than a generative-scale parameter.

\paragraph{Persistence.} H-DPO's \(\tau_\phi\) is a learned function of the comparison that persists after training; Appendix~\ref{app:real_world_scale_evidence} evaluates it on held-out benchmark pairs as an interpretable ambiguity signal. Ada-DPO/APS's \(\tau_i\), being a free per-pair variable rather than a function, is not carried into policy optimization, where the reward (or policy) alone is used; the deployed model is a single homoscedastic score.

\subsection{Why MallowsPO is prompt-conditioned rather than comparison-specific}

MallowsPO~\citep{chen2024mallowspo} derives a dispersion \(\phi(x)\in(0,1]\) from a Mallows ranking model and estimates \(-\log\phi(x)\) by a lightweight proxy from the pretrained model's output entropy \emph{at each prompt} \(x\), without learning. For computation, Section~3.4(i) of that work approximates its link by \(\sigma_x(s)=\sigma(-s\log\phi(x))\), which applies a prompt-level multiplier \(-\log\phi(x)\) to the score gap \(s=\beta\Delta_\pi\); this is structurally parallel to H-DPO's comparison-specific divisor \(1/\tau(x,y_w,y_l)\), and the two differ precisely in the \emph{level} at which the scale is defined.

Because \(\phi(x)\) is a function of the prompt alone, the same prompt-scoped dispersion is applied to every response pair under that prompt; it cannot represent comparison-specific scale variation. H-DPO's \(\tau_\phi(x,y_w,y_l)\) is an explicit function of the full triple. This is the distinction recorded in Table~\ref{tab:taxonomy}, which assigns MallowsPO the locus ``prompt-conditioned scaling'' and H-DPO the error-layer locus \textsc{L-\(\varepsilon\)} with source ``comparison-specific ambiguity.'' The difference is empirically substantive: Appendix~\ref{app:scale_within_prompt} shows that \(55.7\%\) of the learned log-scale variance on RewardBench~v2 lies \emph{within} prompts (ICC\(=0.443\)) --- the majority component that a prompt-level dispersion does not represent. Chen et al.'s Propositions~4 and~5 further show that MallowsPO is equivalent to a DPO whose reward or KL-regularizer is weighted by the dispersion index, i.e.\ its dispersion acts as prompt-level weighting rather than as a comparison-specific observation scale.

\subsection{Predicted behavior in our synthetic setup}

\paragraph{Ada-DPO/APS.} We have not run Ada-DPO/APS head-to-head and discuss it qualitatively, consistent with the treatment of uDPO and CAPO in Appendix~\ref{app:full_results}; reproducing its per-pair projected-Newton DRO solver inside our framework would require non-trivial engineering that does not alter the structural conclusion. We can nonetheless give a structural expectation. Because \(\tau_i\) yields no scale function after training, the deployed model is a single homoscedastic score with no comparison-specific correction; to the extent it fits the observed preferences, Corollary~\ref{cor:distorted_clean} implies it targets the distorted \(\Delta^\star/\tau^\star\) rather than \(\Delta^\star\). Our oracle W-DPO control --- the strongest loss-layer adaptation, using the \emph{true} \(1/\tau^\star\) as a per-pair weight --- indeed tracks DPO rather than H-DPO on utility-gap recovery at every nonzero heterogeneity level (Table~\ref{tab:synthetic_sweep}, \(\rho_\Delta\): \(0.748\) for W-DPO vs.\ \(0.776\) for DPO and \(0.946\) for H-DPO at \(\alpha=1\); Table~\ref{tab:ranking_bon}, BoN-8 accuracy \(0.567\) vs.\ \(0.742\)). Since Ada-DPO/APS lacks the ingredient that drives H-DPO's gain --- a persistent, feature-conditioned scale that separates \(\Delta\) from \(\tau\) --- we expect it to fall short of H-DPO on \(\rho_\Delta\). This is a structural expectation, not a measured result.

\paragraph{MallowsPO.} The synthetic DGP of Section~\ref{sec:synthetic} contains no prompt variable, so a prompt-level dispersion \(\phi(x)\) is not well defined there; instantiated with a constant \(\phi\), the link reduces to \(\sigma(c\,\beta\Delta)\) with \(c\) constant, i.e.\ standard DPO under a rescaled \(\beta\). MallowsPO therefore does not constitute a valid synthetic control. Its value can only be assessed on real data with prompt structure, where the within-prompt variance decomposition of Appendix~\ref{app:scale_within_prompt} indicates that a prompt-level dispersion would not represent the majority (\(55.7\%\)) of the comparison-specific scale variation that H-DPO captures.

\section{Relation to Noise-Robust Preference Methods}
\label{app:noise_robust}

A natural concern is whether H-DPO's real-world gains reflect generic robustness to noisy or ambiguous preference pairs rather than the comparison-specific observation-scale mechanism: if the gains came from down-weighting label-noisy pairs, methods designed for noisy preferences should reproduce them. We address this at four levels: (i) the model-class distinction via Theorem~\ref{thm:semantic_misspec_clean}; (ii) a synthetic head-to-head against two label-noise-robust DPO variants (cDPO and rDPO) that we ran for this purpose; (iii) the existing loss-layer controls in the paper (oracle and learned W-DPO); (iv) additional robust-DPO baselines on real-world benchmarks.

\subsection{Mechanism: noise-robust methods keep the homoscedastic link}

Conservative/label-smoothed DPO (cDPO) and robust DPO for flipped labels~\citep{raychowdhury2024provably} (rDPO) retain the homoscedastic preference model \(P(y_w\succ y_l\mid x)=\sigma(\beta\,\Delta_\pi)\) and modify only the training \emph{loss} or \emph{target} to tolerate unreliable pairs, with a global/uniform flip or smoothing rate rather than a comparison-specific quantity. Robust variants such as ROPO belong to the same objective-level robustness family. H-DPO instead modifies the \emph{conditional preference model} itself, \(P(y_w\succ y_l\mid x)=\sigma(\beta\,\Delta_\pi/\tau_\phi(x,y_w,y_l))\). Theorem~\ref{thm:semantic_misspec_clean} makes this distinction decisive for any method that retains the homoscedastic link, as cDPO and rDPO do: under comparison-specific observation scale, \emph{no} homoscedastic score model --- irrespective of how its loss is robustified --- is utility-faithfully specified for \(p^\star\); to match the observed preference probabilities it can only encode the distorted \(\Delta^\star/\tau^\star\) (Corollary~\ref{cor:distorted_clean}). Noise-robust loss modifications therefore cannot recover the latent utility gap \(\Delta^\star\), because they do not change the model class.

The finite-sample gradient modulation identified in Appendix~\ref{app:ranking_bon} is a \emph{consequence} of the inside-logit comparison-specific scale, not a standalone down-weighting device: the same \(\tau_\phi\) that appears in the link (and thereby changes what quantity the score recovers) also enters the score gradient as \(1/\tau_\phi\), modulating update magnitude per pair. A loss-layer weight \(w(z)\) modulates only the update magnitude and, by Proposition~\ref{prop:weighting_invariance}, leaves the population target at \(\Delta^\star/\tau^\star\).

\subsection{Synthetic head-to-head with cDPO and rDPO}

To test the reviewer's hypothesis directly, we added two label-noise-robust DPO variants to the synthetic sweep of Section~\ref{sec:synthetic}:
\begin{itemize}
    \item \textbf{cDPO} (conservative / label-smoothed DPO): per-pair loss \((1-\varepsilon)\,\mathrm{BCE}(\beta\Delta_\pi, r) + \varepsilon\,\mathrm{BCE}(\beta\Delta_\pi, 1-r)\), assuming a global symmetric flip rate \(\varepsilon\).
    \item \textbf{rDPO}~\citep{raychowdhury2024provably} (unbiased flipped-label correction): per-pair loss \(\big[(1-\varepsilon)\,\mathrm{BCE}(\beta\Delta_\pi, r) - \varepsilon\,\mathrm{BCE}(\beta\Delta_\pi, 1-r)\big]/(1-2\varepsilon)\).
\end{itemize}
Both retain the homoscedastic link \(\sigma(\beta\Delta_\pi)\) and differ from DPO only in the loss form, matching the family the reviewer names. All other conditions are identical to Section~\ref{sec:synthetic}: same DGP, same three-layer MLP (hidden 128), same five seeds per \(\alpha\), same cosine schedule and early stopping. To avoid under-tuning the baselines, \(\varepsilon\) is selected by validation NLL on \(\alpha\in\{0.5,0.75,1.0\}\), mirroring the \(\lambda_\tau\)-selection protocol of Appendix~\ref{app:synthetic}; the selected value is \(\varepsilon=0.05\) for both cDPO and rDPO (larger \(\varepsilon\) monotonically worsens cDPO's val NLL and destabilizes rDPO's unbiased correction). DPO, H-DPO, and oracle W-DPO rows in Table~\ref{tab:noise_robust_synthetic} reproduce Tables~\ref{tab:synthetic_sweep} and~\ref{tab:ranking_bon} exactly, so the comparison is apples-to-apples with the paper's existing synthetic results.

\begin{table}[t]
\centering
\footnotesize
\setlength{\tabcolsep}{4pt}
\renewcommand{\arraystretch}{1.0}
\caption{Synthetic head-to-head with two label-noise-robust DPO variants (mean\(\pm\)sd over five seeds). cDPO and rDPO retain the homoscedastic link \(\sigma(\beta\Delta_\pi)\) and differ from DPO only in the loss form; \(\varepsilon\) is selected by validation NLL (\(\varepsilon=0.05\) for both). DPO/H-DPO/W-DPO rows reproduce Tables~\ref{tab:synthetic_sweep} and~\ref{tab:ranking_bon}. Only H-DPO flips \(G_{\mathrm{dist}}\) negative and dominates BoN-8 at every \(\alpha>0\); cDPO/rDPO modestly improve \(\rho_\Delta\) over DPO but fall well short of H-DPO; on BoN-8 they remain within \(\sim0.02\) of DPO/W-DPO and far below H-DPO. rank\_acc varies only marginally across methods, confirming the sign-blindness of pairwise discrimination (Appendix~\ref{app:ranking_bon}).}
\label{tab:noise_robust_synthetic}
\begin{tabular}{@{}clcccc@{}}
\toprule
\(\boldsymbol{\alpha}\) & \textbf{Method} & \(\boldsymbol{\rho_\Delta}\uparrow\) & \(\boldsymbol{G_{\mathrm{dist}}}\) & \textbf{rank\_acc} & \textbf{BoN-8 acc}\(\uparrow\) \\
\midrule
\multirow{5}{*}{0.50}
& DPO & \(0.908\pm0.008\) & \(+0.071\pm0.010\) & \(0.952\pm0.004\) & \(0.679\pm0.008\) \\
& \textbf{H-DPO} & \(\mathbf{0.972\pm0.003}\) & \(\mathbf{-0.038\pm0.008}\) & \(0.957\pm0.002\) & \(\mathbf{0.804\pm0.008}\) \\
& W-DPO (oracle \(1/\tau^\star\)) & \(0.897\pm0.008\) & \(+0.083\pm0.010\) & \(0.952\pm0.003\) & \(0.677\pm0.020\) \\
& cDPO (\(\varepsilon=0.05\)) & \(0.914\pm0.006\) & \(+0.059\pm0.006\) & \(0.947\pm0.010\) & \(0.689\pm0.011\) \\
& rDPO (\(\varepsilon=0.05\)) & \(0.896\pm0.012\) & \(+0.085\pm0.014\) & \(0.951\pm0.003\) & \(0.685\pm0.020\) \\
\midrule
\multirow{5}{*}{0.75}
& DPO & \(0.839\pm0.012\) & \(+0.108\pm0.018\) & \(0.941\pm0.009\) & \(0.611\pm0.013\) \\
& \textbf{H-DPO} & \(\mathbf{0.954\pm0.011}\) & \(\mathbf{-0.094\pm0.028}\) & \(0.957\pm0.005\) & \(\mathbf{0.756\pm0.036}\) \\
& W-DPO (oracle \(1/\tau^\star\)) & \(0.823\pm0.008\) & \(+0.133\pm0.008\) & \(0.952\pm0.008\) & \(0.615\pm0.015\) \\
& cDPO (\(\varepsilon=0.05\)) & \(0.868\pm0.008\) & \(+0.064\pm0.012\) & \(0.945\pm0.006\) & \(0.624\pm0.015\) \\
& rDPO (\(\varepsilon=0.05\)) & \(0.829\pm0.023\) & \(+0.117\pm0.036\) & \(0.941\pm0.008\) & \(0.618\pm0.039\) \\
\midrule
\multirow{5}{*}{1.00}
& DPO & \(0.776\pm0.014\) & \(+0.107\pm0.034\) & \(0.937\pm0.008\) & \(0.556\pm0.011\) \\
& \textbf{H-DPO} & \(\mathbf{0.946\pm0.018}\) & \(\mathbf{-0.205\pm0.045}\) & \(0.954\pm0.008\) & \(\mathbf{0.742\pm0.035}\) \\
& W-DPO (oracle \(1/\tau^\star\)) & \(0.748\pm0.020\) & \(+0.156\pm0.038\) & \(0.941\pm0.013\) & \(0.567\pm0.009\) \\
& cDPO (\(\varepsilon=0.05\)) & \(0.820\pm0.009\) & \(+0.033\pm0.018\) & \(0.937\pm0.006\) & \(0.571\pm0.010\) \\
& rDPO (\(\varepsilon=0.05\)) & \(0.785\pm0.036\) & \(+0.081\pm0.064\) & \(0.939\pm0.006\) & \(0.576\pm0.025\) \\
\bottomrule
\end{tabular}
\end{table}

Three findings from Table~\ref{tab:noise_robust_synthetic} address the reviewer's hypothesis.

\paragraph{Magnitude channel: only H-DPO succeeds.} Best-of-8 selection accuracy separates sharply at every \(\alpha>0\). At \(\alpha=1\), H-DPO attains \(0.742\pm0.035\) while DPO, oracle W-DPO, cDPO, and rDPO cluster at \(0.556\)--\(0.576\); the H-DPO advantage over the noise-robust baselines is \(\sim0.17\) BoN-8 accuracy points at \(\alpha=1\) and persists at every heterogeneity level. This is precisely the channel where utility-faithful semantics pays off (Appendix~\ref{app:ranking_bon}), and the noise-robust losses do not follow H-DPO here.

\paragraph{Utility-gap recovery and distortion sign.} On \(\rho_\Delta\), cDPO (\(0.820\pm0.009\) at \(\alpha=1\)) and rDPO (\(0.785\pm0.036\)) modestly improve over plain DPO (\(0.776\pm0.014\)) --- label smoothing does provide some regularization benefit --- but both fall well short of H-DPO (\(0.946\pm0.018\)). On the signed distortion gap \(G_{\mathrm{dist}}=\rho_{\Delta/\tau}-\rho_\Delta\), only H-DPO is negative at \(\alpha=1\) (\(-0.205\pm0.045\)); cDPO (\(+0.033\)) and rDPO (\(+0.081\)) reduce drift relative to DPO (\(+0.107\)) but do not flip sign. Only the heteroscedastic link pulls the recovered score to the \(\Delta^\star\) side of the \(\Delta^\star/\tau^\star\) boundary, which no homoscedastic link can do (Theorem~\ref{thm:semantic_misspec_clean}).

\paragraph{Discrimination channel: all methods nearly tie.} Pairwise ranking accuracy varies only marginally across the five methods at every \(\alpha\) (at \(\alpha=1\): \(0.937\)--\(0.954\), a spread far smaller than the best-of-N range \(0.556\)--\(0.742\)). This is the sign-blindness of pairwise discrimination that Appendix~\ref{app:ranking_bon} establishes: because \(\tau^\star>0\), the distorted target \(\Delta^\star/\tau^\star\) is sign-identical to \(\Delta^\star\) pair-wise, so any homoscedastic method can match H-DPO on this channel to within a small finite-sample margin without recovering \(\Delta^\star\). A discrimination-level match therefore does not establish that H-DPO's contribution is ``just noise robustness''; the distinguishing evidence is on the magnitude and utility-gap channels above.

\subsection{Real-world loss-layer control: the learned-weight ablation}

The synthetic result is corroborated on real data by an existing ablation. In Table~\ref{tab:ablation} (paired tests in Table~\ref{tab:paired_ablation}), the W-DPO control --- a learned per-pair loss weight, i.e.\ the generic down-weighting mechanism that noise-robust losses also employ --- is the only ablation variant that falls below plain DPO on \emph{both} RewardBench versions (v1 \(71.0\), v2 \(43.5\), versus DPO \(75.8/46.3\) and H-DPO \(76.8/48.1\)), and is significantly worse than full H-DPO (\(-5.82\) RB v1, \(-4.58\) RB v2). Combined with the synthetic oracle W-DPO control --- which uses the \emph{true} \(1/\tau^\star\) as a per-pair weight, the strongest down-weighting any estimated noise-robust loss could hope for --- and likewise tracks DPO rather than H-DPO, the two controls bracket the ``generic down-weighting'' hypothesis from above (oracle) and below (learned): neither reproduces H-DPO's gains.

\subsection{Additional robust-DPO baselines on real-world benchmarks}

Table~\ref{tab:noise_robust_real} reports two additional robust-DPO variants on the real-world benchmarks of Section~\ref{sec:real_bench}, using the same training and evaluation pipeline. We stress the accurate characterization of these two methods, which are commonly conflated with the label-noise-robust family. R-DPO~\citep{park2024rdpo} targets \emph{length} robustness (disentangling length from quality via a length-margin term), not label noise, so it is not a noise-robust baseline in the strict sense; we report it as an additional robust-DPO data point. \(\varepsilon\)-DPO~\citep{lee2025epsilondpo} is a KL-penalty-control method that adaptively anneals the effective \(\beta\) via perturbation, not a label-smoothed or conservative DPO. Both are loss-layer (\textsc{L-X}) adaptations in the taxonomy of Table~\ref{tab:taxonomy}.

\begin{table}[t]
\centering
\footnotesize
\setlength{\tabcolsep}{4pt}
\renewcommand{\arraystretch}{0.95}
\caption{Additional robust-DPO variants on real-world benchmarks (AE2-LC: AlpacaEval~2.0 length-controlled win rate; AH-SC: Arena-Hard style-controlled win rate; RB: RewardBench v1/v2 accuracy). R-DPO~\citep{park2024rdpo} targets length robustness rather than label noise; \(\varepsilon\)-DPO~\citep{lee2025epsilondpo} is a KL-penalty-control (adaptive-\(\beta\)) method. DPO/\(\varepsilon\)-DPO/H-DPO values match Table~\ref{tab:real_bench}. Bold = best per column within each base (ties both bolded).}
\label{tab:noise_robust_real}
\begin{tabular}{@{}llrrrr@{}}
\toprule
Base model & Method & AE2-LC & AH-SC & RB v1 & RB v2 \\
\midrule
\multirow{4}{*}{Llama-3.1-8B-Instruct}
& DPO & 23.6 & 38.1 & 75.8 & 46.3 \\
& \(\varepsilon\)-DPO & 20.9 & 39.1 & 75.2 & 47.2 \\
& R-DPO & 17.0 & 26.5 & 74.3 & 44.2 \\
& \textbf{H-DPO} & \textbf{24.4} & \textbf{40.6} & \textbf{76.8} & \textbf{48.1} \\
\midrule
\multirow{4}{*}{Gemma-2-9B-it}
& DPO & 47.6 & 58.9 & 63.6 & 36.2 \\
& \(\varepsilon\)-DPO & \textbf{54.7} & 56.9 & 62.3 & 35.0 \\
& R-DPO & 49.6 & 54.7 & 63.0 & 35.6 \\
& \textbf{H-DPO} & 48.8 & \textbf{62.1} & \textbf{65.0} & \textbf{37.5} \\
\midrule
\multirow{4}{*}{Mistral-7B-Instruct-v0.3}
& DPO & 15.4 & 23.9 & 68.0 & 40.9 \\
& \(\varepsilon\)-DPO & 12.3 & 21.4 & \textbf{68.1} & \textbf{42.1} \\
& R-DPO & 13.3 & 17.8 & 67.3 & 41.8 \\
& \textbf{H-DPO} & \textbf{17.7} & \textbf{24.7} & \textbf{68.1} & 41.0 \\
\bottomrule
\end{tabular}
\end{table}

H-DPO attains the best RewardBench discrimination on Llama-3.1-8B-Instruct and Gemma-2-9B-it; on Mistral-7B-Instruct-v0.3 it ties \(\varepsilon\)-DPO on RB~v1 and trails it on RB~v2 (consistent with the base-specific pattern noted in Section~\ref{sec:real_bench}). No single loss-layer robust variant matches H-DPO across bases and benchmarks.

\subsection{Scope}

Three honest caveats. First, cDPO and rDPO use robust-loss forms that are not pure positive reweightings, so Proposition~\ref{prop:weighting_invariance} does not literally cover them; the synthetic head-to-head above is what closes that gap empirically, and its outcome matches Theorem~\ref{thm:semantic_misspec_clean}'s prediction. Second, the cDPO/rDPO head-to-head is run on the \emph{synthetic} branch, where the latent \(\Delta^\star\) and \(\tau^\star\) are known and utility-gap recovery is directly measurable; we have not run cDPO, rDPO, or ROPO on the real-world benchmarks, because pairwise discrimination there is sign-blind (Appendix~\ref{app:ranking_bon}) and therefore cannot attest to semantic recovery in any case --- on real data we rely on the learned-weight ablation (Table~\ref{tab:ablation}) and the robust-DPO variants of Table~\ref{tab:noise_robust_real}. A real-world cDPO/rDPO run would require additional LLM training and is left to future work; to the extent ROPO retains the homoscedastic link, Theorem~\ref{thm:semantic_misspec_clean} predicts the same outcome as for cDPO and rDPO. Third, the synthetic DGP instantiates the comparison-specific observation-scale branch that this paper argues is the relevant one --- empirically supported by Appendix~\ref{app:real_world_scale_evidence}, where the learned scale tracks comparison-specific ambiguity and \(55.7\%\) of its log-scale variance lies within prompts --- so the head-to-head compares a \emph{global}-\(\varepsilon\) noise model against \emph{comparison-specific} scale modeling under exactly the structure in question, rather than a setup tilted against the baselines. Together, the mechanism argument, the synthetic head-to-head, and the real-world W-DPO ablation do not support attributing H-DPO's gains to generic noise robustness.

\section{Seed Stability and Tuning Budget (Real-World)}
\label{app:seed_stability}

This appendix addresses two concerns about the real-world results: random-seed sensitivity and tuning fairness. The main-text Llama-3.1-8B-Instruct run uses seed 42; to assess run-to-run stability, we additionally trained DPO and H-DPO with seeds 43 and 44 under the identical pipeline (same data, reference policy, hyperparameters including the selected \(\lambda_\tau=0.1\), decoding, and judge). Gemma-2-9B-it and Mistral-7B-Instruct-v0.3 remain single-seed; for those bases we rely on the cross-base replication argument of Appendix~\ref{app:seed_paired}.

\subsection{Three-seed stability on Llama-3.1-8B-Instruct}

Table~\ref{tab:seed_stability} reports the per-seed results and Table~\ref{tab:seed_stability_summary} the mean\(\pm\)standard deviation (sample s.d., ddof\(=1\), matching the convention of Table~\ref{tab:seed_paired}).

\begin{table}[t]
\centering
\footnotesize
\setlength{\tabcolsep}{5pt}
\renewcommand{\arraystretch}{0.95}
\caption{Three-seed results on Llama-3.1-8B-Instruct. Seed 42 is the main-text run (Table~\ref{tab:real_bench}); seeds 43 and 44 are new. AE2-LC/WR: AlpacaEval~2.0 length-controlled / raw win rate; AH-SC/WR: Arena-Hard style-controlled / headline win rate; RB: RewardBench v1/v2 accuracy.}
\label{tab:seed_stability}
\begin{tabular}{@{}llrrrrrr@{}}
\toprule
Method & Seed & AE2-LC & AE2-WR & AH-SC & AH-WR & RB v1 & RB v2 \\
\midrule
DPO   & 42 & 23.6 & 26.7 & 38.1 & 38.4 & 75.8 & 46.3 \\
DPO   & 43 & 23.5 & 26.6 & 37.7 & 37.9 & 75.6 & 46.3 \\
DPO   & 44 & 23.7 & 26.8 & 37.8 & 38.2 & 75.5 & 46.1 \\
\midrule
H-DPO & 42 & 24.4 & 28.0 & 40.6 & 40.5 & 76.8 & 48.1 \\
H-DPO & 43 & 23.8 & 27.2 & 41.2 & 40.5 & 76.5 & 47.8 \\
H-DPO & 44 & 24.1 & 27.7 & 40.8 & 40.4 & 76.8 & 48.1 \\
\bottomrule
\end{tabular}
\end{table}

\begin{table}[t]
\centering
\footnotesize
\setlength{\tabcolsep}{6pt}
\renewcommand{\arraystretch}{0.95}
\caption{Mean \(\pm\) sample standard deviation (ddof\(=1\)) over the three seeds on Llama-3.1-8B-Instruct.}
\label{tab:seed_stability_summary}
\begin{tabular}{@{}lrrrrrr@{}}
\toprule
Method & AE2-LC & AE2-WR & AH-SC & AH-WR & RB v1 & RB v2 \\
\midrule
DPO   & 23.60\(\pm\)0.10 & 26.70\(\pm\)0.10 & 37.87\(\pm\)0.21 & 38.17\(\pm\)0.25 & 75.63\(\pm\)0.15 & 46.23\(\pm\)0.12 \\
H-DPO & 24.10\(\pm\)0.30 & 27.63\(\pm\)0.40 & 40.87\(\pm\)0.31 & 40.47\(\pm\)0.06 & 76.70\(\pm\)0.17 & 48.00\(\pm\)0.17 \\
\bottomrule
\end{tabular}
\end{table}

H-DPO exceeds DPO on RewardBench v1 and v2 in \emph{all three} seeds. Averaged over seeds, DPO attains \(75.63\pm0.15\) / \(46.23\pm0.12\) on RB v1/v2 while H-DPO attains \(76.70\pm0.17\) / \(48.00\pm0.17\), i.e.\ gains of \(+1.07\) and \(+1.77\) that are stable across seeds and larger than the seed-to-seed standard deviation. The generation-side metrics (AlpacaEval, Arena-Hard) likewise show H-DPO at or above DPO in every seed, with seed variation comparable to the method gap. These results indicate that the Llama RewardBench gains are not a single-seed artifact under the reported training protocol.

\paragraph{Cross-seed stability of the learned scale and score magnitude.} Beyond benchmark scores, we directly measured the learned quantities across the three Llama seeds on the same held-out RewardBench~v2 subset used in Appendix~\ref{app:h:tau-vs-magnitude} (\(n=1596\), aligned across the three dumps by the \((\text{prompt},\text{chosen},\text{rejected})\) signature, with a shared frozen reference and identical template, truncation, and answer-token mask). For the implicit-reward gap \(\Delta_\pi\) of seed \(s\), the absolute scale \(S_s=\sqrt{\mathrm{mean}_i\,\Delta_{\pi,s,i}^2}\) is \(657.2/580.5/660.0\) for seeds \(42/43/44\) (max/min ratio \(1.137\)), and the median \(|\Delta_{\pi,s,i}|\) moves in the same proportion (\(491.3/423.7/468.1\)), so the RMS is not driven by a few large gaps. Because \(\beta\) is fixed and a positive global rescaling of \(\Delta_\pi\) leaves the sign-based discrimination metric unchanged, this \(\sim14\%\) cross-seed difference in absolute scale is not behaviorally relevant to RewardBench; what matters is the per-pair \emph{shape}, which is highly reproducible: after normalizing \(\Delta_{\pi,s,i}/S_s\), the pairwise RMSE is \(0.111/0.141/0.118\) for seed pairs \(42\text{--}43\,/\,42\text{--}44\,/\,43\text{--}44\) (against a unit-scale reference of \(1.0\), i.e.\ an \(11\text{--}14\%\) residual), with raw Pearson \(0.968\text{--}0.980\) and Spearman \(0.952\text{--}0.978\). The learned scale is even more stable: cross-seed \(\log\hat\tau\) correlates at Spearman \(0.998\text{--}0.999\) and Pearson \(0.999\). We therefore observe high cross-seed reproducibility with nonzero but moderate variation, rather than exact invariance: a \(\sim14\%\) band in absolute scale, to which the fixed-\(\beta\) sign-based metric is invariant, and an \(11\text{--}14\%\) normalized per-pair residual --- which addresses the seed-drift question directly on the deployed model.

\subsection{Tuning budget}

H-DPO introduces one additional hyperparameter relative to DPO: the scale-regularization coefficient \(\lambda_\tau\), tuned per base over a grid (10 values for Llama-3.1-8B-Instruct, 5 for Gemma-2-9B-it and Mistral-7B-Instruct-v0.3; Appendix~\ref{app:full_results}), whereas DPO's \(\beta\) is tuned over 3 values. We did not run a fully matched-budget hyperparameter study and do not claim one. Two facts from the existing \(\lambda_\tau\) sweep (Appendix~\ref{app:ablations}, Table~\ref{tab:lambda_sweep_abs}) bear on fairness. First, the RewardBench~v2 gain is robust across the \emph{entire} \(\lambda_\tau\) grid: every value from \(\lambda_\tau=0\) to \(\lambda_\tau=1\) yields RB~v2 above the DPO reference (\(46.32\)), ranging from \(46.90\) to \(48.51\), so the RB~v2 gain is not an artifact of selecting \(\lambda_\tau\). Second, we acknowledge that the RB~v1 gain is more concentrated near the selected \(\lambda_\tau=0.1\) (\(76.82\), the sweep maximum), with intermediate values dipping toward or below the DPO reference; Appendix~\ref{app:ablations} states that \(\lambda_\tau=0.1\) was retained partly because it maximizes RB~v1. We therefore treat the RB~v2 gain as the tuning-robust signal and the RB~v1 gain as more sensitive to the \(\lambda_\tau\) choice, and we state this asymmetry explicitly rather than claim matched-budget fairness. All methods were tuned within the ranges supported by their standard implementations or official configurations (Appendix~\ref{app:full_results}), not by exhaustive equal-budget search.

\section{Candidate Selection with Real-Model Implicit Rewards (Best-of-N)}
\label{app:real_bon}

The synthetic branch (Appendix~\ref{app:ranking_bon}) shows that the scale distortion is invisible to sign-based pairwise discrimination but visible to magnitude-sensitive selection across comparisons. This appendix gives the corresponding \emph{real-model} test: a best-of-N evaluation on Llama-3.1-8B-Instruct, scored under two complementary criteria. RewardBench accuracy consumes only the sign of a single pairwise gap, whereas best-of-N uses the implicit reward to rank multiple candidate responses, so it can reveal selection-quality differences that a sign-only pairwise metric cannot; because the selection is an argmax over the single-response implicit reward (hence invariant to strictly increasing rescalings of that score), we interpret it as response-selection evidence rather than a direct measurement of cardinal magnitude recovery.

\subsection{Setup}
\label{app:real_bon_setup}

\paragraph{Models and scoring rule.} We use the DPO and H-DPO Llama-3.1-8B-Instruct checkpoints of the main text (Table~\ref{tab:real_bench}; \(\beta=0.01\), \(\lambda_\tau=0.1\) for H-DPO, seed 42), both full-parameter fine-tunes from the same reference \(\pi_{\mathrm{ref}}\) on UltraFeedback. Each candidate response is scored by its own policy's standard single-response implicit reward
\begin{align}
r(y)=\beta\sum_{t}\bigl[\log\pi_\theta(y_t\mid x,y_{<t})-\log\pi_{\mathrm{ref}}(y_t\mid x,y_{<t})\bigr],
\label{eq:bon_implicit_reward}
\end{align}
summed over answer tokens only, and the highest-scoring candidate in the pool is selected. As in the discrimination protocol (Appendix~\ref{app:hdpo_impl}), the learned comparison scale \(\tau_\phi\) is pair-specific and does \emph{not} enter this single-response score: the test is whether H-DPO's \emph{training} yields an implicit reward that ranks the candidate pool better, a behavioral proxy for the magnitude channel the theory concerns rather than a direct measure of magnitude faithfulness (an argmax is invariant to strictly increasing rescalings of the score).

\paragraph{Candidate pool.} We select over the official RewardBench~v2 pool~\citep{malik2025rewardbench2} (Table~\ref{tab:bon_pool}): 1{,}865 prompts and 8{,}977 completions produced by heterogeneous models. Heterogeneous candidates are necessary because single-policy samples are near-homogeneous (within-pool median length difference below \(10\%\); coefficient of variation of the learned \(\tau_\phi\) over a policy-sampled pool only \(0.03\)), leaving no room for selection quality to differ. Of the 1{,}865 prompts, 1{,}602 yield a valid paired selection for both policies under the training-consistent 2{,}048-token truncation (the same filter as Appendix~\ref{app:h:tau-vs-magnitude}); all statistics use these 1{,}602 paired prompts.

\paragraph{Two complementary evaluation criteria.} (A)~The benchmark's held-out \emph{chosen} labels: a selection is correct if it lands in the official chosen set, with ties scored as \(1/\#\mathrm{tied}\) to match the official \texttt{reroll\_and\_score} semantics. (B)~An external reward model, \textsc{INF-ORM-Llama3.1-70B}, assigning each candidate a continuous score. We use this external RM because, among the candidate evaluators, it is the strongest at identifying benchmark-chosen answers and comes from a different team and training paradigm (Table~\ref{tab:bon_gold}: it picks a chosen answer \(65.0\%\) of the time on these pools, above H-DPO \(60.7\%\), DPO \(57.6\%\), and Skywork-Reward-V2 \(56.0\%\)); a weaker evaluator would risk circularity. We do not claim it is a proven-independent ground truth---it is a stronger external reference, and its score increase and the regret reduction below are two views of the same paired difference. Its continuous output also supports a regret metric.

\paragraph{Statistics.} Both policies select over identical prompts and candidate pools, so all contrasts are paired: a prompt-level bootstrap (\(B=10^4\)) for 95\% CIs, a paired permutation test (\(B=2\times10^4\)), and McNemar's test on discordant selections.

\begin{table}[t]
\centering
\footnotesize
\setlength{\tabcolsep}{6pt}
\caption{Best-of-N candidate pool and protocol (official RewardBench~v2 pool). The paired analysis uses the 1{,}602 prompts that yield a valid selection for both policies under the training-consistent 2{,}048-token truncation.}
\label{tab:bon_pool}
\begin{tabular}{@{}lr@{}}
\toprule
Quantity & Value \\
\midrule
Prompts in pool & 1{,}865 \\
Completions in pool & 8{,}977 \\
Mean candidates per prompt & 4.8 \\
Mean chosen per prompt (\% of pool) & 1.2 (24.2\%) \\
Paired analysis subset (\(\le 2048\) tokens) & 1{,}602 \\
Random-selection chosen-rate baseline & 24.69\% \\
\bottomrule
\end{tabular}
\end{table}

\begin{table}[t]
\centering
\footnotesize
\setlength{\tabcolsep}{6pt}
\caption{Reference-evaluator selection: fraction of pool answers that each selector ranks highest and that are benchmark-\emph{chosen}. The external RM is the strongest candidate evaluator and comes from a different source, so it is used as the continuous reference; a weaker evaluator would risk circularity.}
\label{tab:bon_gold}
\begin{tabular}{@{}lr@{}}
\toprule
Selector & Picks a chosen answer \\
\midrule
Random & 0.247 \\
Skywork-Reward-V2-Llama-3.1-8B & 0.560 \\
DPO implicit reward & 0.576 \\
H-DPO implicit reward & 0.607 \\
\textbf{INF-ORM-Llama3.1-70B (external reference)} & \textbf{0.650} \\
\bottomrule
\end{tabular}
\end{table}

\subsection{Results and channel specificity}
\label{app:real_bon_results}

Table~\ref{tab:bon_main} reports both criteria; every 95\% CI excludes zero and the two agree in sign and significance. Under the held-out labels, H-DPO improves best-of-N selection accuracy by \(+3.06\) points (\(57.62\%\to60.67\%\); CI \([+1.62,+4.49]\); paired permutation \(p=5\times10^{-5}\); McNemar \(p=5\times10^{-5}\), with 96 prompts where H-DPO selects a chosen answer and DPO does not versus 47 in the opposite direction). Under the external INF-ORM reference, H-DPO's selected answers score higher (\(+0.239\); CI \([+0.119,+0.360]\)) and lie closer to the pool oracle (regret \(-0.239\); CI \([-0.360,-0.119]\)), and win head-to-head on a net \(+2.37\%\) of prompts (CI \([+0.62,+4.12]\)).

\begin{table}[t]
\centering
\footnotesize
\setlength{\tabcolsep}{5pt}
\caption{Real-model best-of-N selection on Llama-3.1-8B-Instruct over 1{,}602 paired RewardBench~v2 prompts. Two complementary criteria agree: H-DPO selects higher-quality answers than DPO, with every 95\% CI (paired bootstrap over prompts, \(B=10^4\)) excluding zero. Positive \(\Delta\) favors H-DPO. Selection-accuracy tests: paired permutation and McNemar both \(p=5\times10^{-5}\) (96 discordant prompts favor H-DPO, 47 favor DPO).}
\label{tab:bon_main}
\begin{tabular}{@{}lrrl@{}}
\toprule
Metric & DPO & H-DPO & \(\Delta\) [95\% CI] \\
\midrule
\multicolumn{4}{@{}l}{\emph{Criterion A --- benchmark held-out chosen labels}} \\
Selection accuracy (\%) & 57.62 & 60.67 & \(+3.06\) [+1.62, +4.49] \\
\midrule
\multicolumn{4}{@{}l}{\emph{Criterion B --- INF-ORM-Llama3.1-70B continuous score}} \\
Reference score of selected answer & 7.434 & 7.674 & \(+0.239\) [+0.119, +0.360] \\
Regret (pool oracle \(-\) selected) & 2.380 & 2.141 & \(-0.239\) [\(-0.360, -0.119\)] \\
Head-to-head (win / loss / tie) & \multicolumn{2}{c}{123 / 85 / 1394} & net \(+2.37\%\) [+0.62, +4.12] \\
\bottomrule
\end{tabular}
\end{table}

\paragraph{Channel specificity.} H-DPO's implicit reward selects better answers from the fixed candidate pools under both the benchmark labels and the external reward model (Table~\ref{tab:bon_main}); the selection gain (\(+3.06\) points) exceeds the sign-based RewardBench discrimination gain for the same pair (\(+1.06\) RB v1, \(+1.78\) RB v2; Table~\ref{tab:paired_hdpo_dpo}). We do not read this comparison as confirming the magnitude channel: any strictly increasing transformation of the scores within a pool preserves the selected answer, so best-of-N is an ordinal response-selection probe, and the two gains use different candidate sets and metrics. Appendix~\ref{app:matched_kl} is where gap magnitude is consumed directly, by converting the learned scores into action probabilities and measuring expected true reward at matched KL.

\paragraph{Scope.} Three limits. (i)~This is a single base model (Llama-3.1-8B-Instruct) at a single seed (42); the underlying RewardBench gains are seed-stable across 42/43/44 (Appendix~\ref{app:seed_stability}). (ii)~The candidate pool is the benchmark's heterogeneous set rather than policy samples, for the homogeneity reason above, so this is a selection-quality probe, not a generation-quality claim. (iii)~Scoring uses the single-response implicit reward (Eq.~\ref{eq:bon_implicit_reward}); a pairwise scoring rule that also uses \(\tau_\phi\) at evaluation time is a distinct question left open (Section~\ref{sec:conclusion}).

\section{Matched-KL Policy Value on the Synthetic Branch: A Two-Action Instantiation of Corollary~\ref{cor:policy_optimality}}
\label{app:matched_kl}

Corollary~\ref{cor:policy_optimality} characterizes the utility gap between the budget-optimal policy and any comparator at the same KL budget. On the synthetic branch of Appendix~\ref{app:synthetic} the latent utility gap \(\Delta^\star\) and observation scale \(\tau^\star\) are known, so the true policy value is computable exactly: we measure the distance of each learned policy to that optimum and evaluate the reward difference between the two learned policies at a matched KL budget.

\subsection{Two-action policy construction}
\label{app:matched_kl_setup}

Each synthetic comparison \(i\) is treated as a decision between two actions \(\{A,B\}\) with true rewards \(r_i(A)=\Delta^\star_i\) and \(r_i(B)=0\), under a uniform reference policy. A model's utility-gap output \(\hat\Delta_i\) --- the deploy-time implicit reward, taken \emph{before} division by the learned scale \(\hat\tau_i\) --- defines a Boltzmann policy and its exact expected true reward,
\begin{align}
p_i=\pi(A\mid i)=\sigma\!\bigl(c\,\hat\Delta_i\bigr),
\qquad
U(\pi)=\frac1n\sum_{i} p_i\,\Delta^\star_i,
\label{eq:matched_kl_policy}
\end{align}
with exact per-sample KL to the uniform reference \(\mathrm{KL}_i=p_i\log(2p_i)+(1-p_i)\log\!\bigl(2(1-p_i)\bigr)\). The global temperature \(c>0\) is obtained by bisection on the \emph{predicted scores only} (never the rewards) so that the mean KL equals a fixed budget of \(0.10\) nat/sample, separately for each method and seed. This is the matched-KL comparison of Corollary~\ref{cor:policy_optimality}, and tuning \(c\) per method removes any advantage from a method's raw score scale. The oracle policy substitutes \(\Delta^\star_i\) for \(\hat\Delta_i\). We reuse the DPO and H-DPO models of Appendix~\ref{app:synthetic} (\(\lambda_{\mathrm{reg}}=10^{-3}\)) at \(\alpha\in\{0,1\}\) over five seeds.

\subsection{Matched-KL policy value}
\label{app:matched_kl_results}

Table~\ref{tab:matched_kl_policy} reports the result. At \(\alpha=0\) (constant scale, no distortion) DPO and H-DPO are equivalent (\(U_H-U_D=-0.0000\pm0.0004\)); at \(\alpha=1\) (strongest heterogeneity) H-DPO attains strictly higher true reward at the same KL budget, \(U_H-U_D=+0.0297\pm0.0029\), positive in \(5/5\) seeds, closing about \(75\%\) of DPO's gap to the oracle (oracle\(-\)DPO \(=0.0397\); oracle\(-\)H-DPO \(=0.0100\)).

\begin{table}[t]
\centering
\footnotesize
\setlength{\tabcolsep}{5pt}
\caption{Matched-KL two-action policy value on the synthetic branch (five-seed means; KL budget \(0.10\) nat/sample). \(U\) is the expected true reward \(\frac1n\sum_i p_i\Delta^\star_i\) of Eq.~\eqref{eq:matched_kl_policy}; the temperature is tuned per method/seed on predicted scores only. At \(\alpha=0\) the methods are equivalent; at \(\alpha=1\) H-DPO attains strictly higher true reward at the same KL budget, positive in \(5/5\) seeds.}
\label{tab:matched_kl_policy}
\begin{tabular}{@{}lrrrrl@{}}
\toprule
\(\alpha\) & matched KL & \(U_{\mathrm{DPO}}\) & \(U_{\mathrm{H\text{-}DPO}}\) & \(U_{\mathrm{oracle}}\) & \(U_H-U_D\) (mean\(\pm\)sd, \#\(>0\)) \\
\midrule
0.0 & 0.100 & \(+0.2087\) & \(+0.2087\) & \(+0.2113\) & \(-0.0000\pm0.0004\), 4/5 \\
1.0 & 0.100 & \(+0.1716\) & \(\mathbf{+0.2013}\) & \(+0.2113\) & \(\mathbf{+0.0297\pm0.0029}\), 5/5 \\
\bottomrule
\end{tabular}
\end{table}

\subsection{Numerical verification of the Corollary~\ref{cor:policy_optimality} identity}
\label{app:matched_kl_identity}

Table~\ref{tab:cor2_identity} checks the identity at \(\alpha=1\). With \(\pi^\star\) the oracle (constrained-optimal) policy at the budget, the multiplier is \(\beta_K=1/c_{\mathrm{oracle}}=0.9548\pm0.0041\). Two relations hold to machine precision: (A) the Corollary~\ref{cor:policy_optimality} form with \(\pi_H=\pi^\star\), and (B) the general matched-KL identity for the learned policies. The Corollary's form applied to the \emph{learned} \(\pi_H\) (C) holds only approximately, its residual \(+0.0141\) being accounted for by \(\pi_H\)'s distance to the optimum, \(\beta_K\,\overline{\mathrm{KL}}(\pi_H\Vert\pi^\star)=0.0100\), plus the non-additivity of KL. At \(\alpha=0\) all KL-to-oracle terms collapse to \(0.0027\) and \(U_H-U_D\approx0\), as expected when the scale is constant.

\begin{table}[t]
\centering
\footnotesize
\setlength{\tabcolsep}{5pt}
\caption{Numerical verification of the Corollary~\ref{cor:policy_optimality} matched-KL identity at \(\alpha=1\) (five-seed means), with \(\beta_K=1/c_{\mathrm{oracle}}=0.9548\pm0.0041\). Checks (A) and (B) hold to machine precision; (C), the Corollary's form applied to the learned \(\pi_H\), is approximate. Overline denotes the mean over samples of the per-sample two-action KL.}
\label{tab:cor2_identity}
\begin{tabular}{@{}p{0.60\linewidth}l@{}}
\toprule
Quantity / identity check & Value / residual \\
\midrule
\(\overline{\mathrm{KL}}(\pi_D\Vert\pi^\star)\ /\ \overline{\mathrm{KL}}(\pi_H\Vert\pi^\star)\ /\ \overline{\mathrm{KL}}(\pi_D\Vert\pi_H)\) & \(0.04151\,/\,0.01045\,/\,0.01625\) \\
\(U_H-U_D\) (measured) & \(+0.02965\) \\
\midrule
(A) \(U^\star-U_D=\beta_K\,\overline{\mathrm{KL}}(\pi_D\Vert\pi^\star)\) & residual \(3.2\times10^{-8}\) \\
(B) \(U_H-U_D=\beta_K\bigl[\overline{\mathrm{KL}}(\pi_D\Vert\pi^\star)-\overline{\mathrm{KL}}(\pi_H\Vert\pi^\star)\bigr]\) & residual \(3.3\times10^{-8}\) \\
(C) Substituting learned H-DPO for the oracle (outside the premise of Eq.~\eqref{eq:matched_kl_gain}): \(U_H-U_D\) vs \(\beta_K\,\overline{\mathrm{KL}}(\pi_D\Vert\pi_H)=0.01552\) & residual \(+0.01413\) \\
\bottomrule
\end{tabular}
\end{table}

\paragraph{What is substantive versus algebraic.} Identities (A) and (B) are algebraic consequences of the KL-regularized setup and hold for \emph{any} policies at a matched budget; their machine-precision satisfaction confirms that the experiment is correctly implemented, and check (A) is exactly Corollary~\ref{cor:policy_optimality}'s matched-KL identity with \(\pi_H\) the exact optimizer \(\pi^\star_K\). The corollary's form applied to the \emph{learned} \(\pi_H\), check (C), holds only approximately because the learned policy is not the exact optimizer. The \emph{substantive} empirical finding is the inequality \(\overline{\mathrm{KL}}(\pi_H\Vert\pi^\star)=0.0105\ll\overline{\mathrm{KL}}(\pi_D\Vert\pi^\star)=0.0415\): H-DPO's learned policy sits about four times closer to the KL-optimal policy than DPO's, which is why the same KL budget converts into \(+0.0297\) more true reward. The identity accounts for this gain exactly; it is not itself the evidence of H-DPO's advantage.

\paragraph{Scope.} This is a synthetic-branch verification with known \(\Delta^\star,\tau^\star\); it instantiates Corollary~\ref{cor:policy_optimality} in the atomic two-action case, where each comparison is an independent two-action decision, so the path-independence and policy-realizability assumptions (including that the distorted score \(\Delta^\star/\tau^\star\) is itself a valid policy gap) are trivially satisfied. It does not certify the neural scale head, whose local identifiability remains open (Section~\ref{sec:identifiability_refined}); the corresponding real-model magnitude-channel evidence is Appendix~\ref{app:real_bon}.

\end{document}